\documentclass[11pt,letterpaper]{article}

\usepackage[T1]{fontenc}
\usepackage{geometry}
\usepackage{microtype}
\usepackage{titlesec}
\titleformat{\section}{\large\bfseries}{\thesection}{0.65em}{}
\titleformat{\subsection}{\normalsize\bfseries}{\thesubsection}{0.5em}{}
\titleformat{\subsubsection}{\normalsize\itshape}{\thesubsubsection}{0.5em}{}
\titlespacing*{\section}{0pt}{1.05em plus 0.2em minus 0.15em}{0.4em}
\titlespacing*{\subsection}{0pt}{0.85em plus 0.15em minus 0.1em}{0.25em}
\titlespacing*{\subsubsection}{0pt}{0.7em plus 0.1em minus 0.1em}{0.2em}

\usepackage[style=chem-acs,natbib=true,maxcitenames=1,maxbibnames=15,uniquelist=false,doi=true]{biblatex}
\usepackage{graphicx}
\usepackage{float}
\usepackage[section]{placeins}
\usepackage{booktabs}
\usepackage{subcaption}
\newcommand{\maese}[2]{#1$_{\scriptscriptstyle #2}$}
\newcommand{\maesebf}[2]{\textbf{#1}$_{\scriptscriptstyle #2}$}
\usepackage{amsmath,amssymb}
\usepackage{multirow}
\usepackage{xcolor}
\usepackage{authblk}

\DeclareDelimFormat{multinamedelim}{\addsemicolon\space}
\DeclareDelimFormat{finalnamedelim}{\addsemicolon\space}
\DeclareDelimFormat[textcite]{finalnamedelim}{\addspace\bibstring{and}\space}

\usepackage[colorlinks=true,linkcolor=blue,citecolor=blue,urlcolor=blue]{hyperref}

\newcommand{\claim}[1]{\par\noindent\textbf{#1}\hspace{0.35em}}

\title{Downstream Transfer of Scaling in Molecular Language Models}
\author[1,2]{Gor Simonyan$^{\ast}$}
\author[3]{Artur Safrastyan}
\author[1]{Tigran Fahradyan}
\author[1,2]{Hrant Khachatrian}
\affil[1]{YerevaNN, Yerevan, Armenia}
\affil[2]{Yerevan State University, Yerevan, Armenia}
\affil[3]{American University of Armenia, Yerevan, Armenia}
\date{$^{\ast}$Email: gor@yerevann.com\\[0.35em]
{\small Submitted to the \textit{Journal of Chemical Information and Modeling.}}}

\begin{document}

\maketitle

\begin{abstract}
Pretraining loss of chemical language models (CLMs) decreases predictably with parameter count, yet downstream transfer to realistic drug-design benchmarks remains poorly understood. Prior work (NovoMolGen) reported flat docking optimization from 32M to 1B parameters, suggesting early scaling limits. To test this more broadly, we pretrain four Llama-3-based CLMs (170M, 380M, 1B and 3B parameters) from scratch on a PubChem-derived corpus under a matched token budget. We evaluate transfer across zero-shot property-conditioned generation, docking-based optimization (PMO-Dock and NovoMolGen's five-target benchmark), and supervised fine-tuning on three modern property prediction benchmarks (Polaris ADME, OpenADMET PXR induction, BELKA). Zero-shot conditional generation improves consistently with scale across single- and multi-property prompts. On NovoMolGen's novel-docking benchmark, evolutionary search with our 380M, 1B and 3B models surpasses NovoMolGen's flat ceiling, with 3B reaching the highest mean score. Expanding the oracle budget improves all four sizes consistently. Across PMO-Dock, no single size ranking emerges. Hit generation saturates at 380M, while lead optimization and specificity binding shift with oracle budget and overlap closely among 380M, 1B and 3B. Supervised fine-tuning is similarly mixed: mean Polaris ADME $R^2$ rises modestly from 0.493 to 0.505, whereas PXR induction and BELKA peak at 380M. Under a fixed pretraining token budget, scaling CLM parameter count alone is therefore not a reliable lever for realistic drug-design tasks.
\end{abstract}

\vspace{0.55em}

\vspace{0.3em}
\noindent\textbf{Abbreviations.}
ADME, absorption, distribution, metabolism and excretion; AP, average precision; BELKA, Big Encoded Library for Chemical Assessment; CLM, chemical language model; MAE, mean absolute error; MLP, multi-layer perceptron; Mol-E, molecular language model powered evolutionary algorithm; PMO, practical molecular optimization; PXR, pregnane X receptor; QED, quantitative estimate of drug-likeness; SA, synthetic accessibility; SMILES, simplified molecular-input line-entry system; TPSA, topological polar surface area.

\section{Introduction}\label{sec:intro}

Transformer architectures \citep{vaswani2017} are widely used in cheminformatics and molecular machine learning \citep{ross2022, guevorguian2024, chithrananda2020}. Molecules are represented as SMILES strings \citep{weininger1988}, and property values can be written into the prompt in natural language or as special tags, so a language model can be trained on them as on text. The same models can be fine-tuned, with or without a small head, for molecular property prediction or used as the proposal model inside an evolutionary or reinforcement-learning algorithm to optimize molecules against an external oracle.

The practical question is how these models behave as they grow. Scaling laws for pretraining loss are well established in natural language processing \citep{kaplan2020, hoffmann2022}. Some studies find that downstream error can be predicted from that scale \citep{gadre2025, isik2025scaling}, while others find that downstream scaling laws are often unreliable \citep{lourie2025scaling, mckenzie2023inverse, wei2023inverse}. Chemical models show a similar split. Graph networks scale consistently on molecular data \citep{sypetkowski2024}. Pretraining loss of transformer-based chemical language models (CLMs) also follows a clear scale trend \citep{xu2026scaling, sagawa2026transfer, cai2025chemfm}. Those studies then ask whether the same scale transfers to downstream property prediction and molecular optimization.

Property-prediction evidence is often collected on MoleculeNet, a suite whose assay quality and leakage problems make it a weak basis for method ranking \citep{walters2023benchmarks}. Goal-directed generation is often scored on Practical Molecular Optimization (PMO), whose oracles are simple property combinations rather than structure-based design \citep{gao2022pmo}. Docking-based inverse-design suites such as TARTARUS \citep{nigam2023tartarus} use a live docking oracle, but they do not cover lead optimization or specificity binding under a PMO-style unique-molecule budget. Other work finds that dataset composition can matter more than further size scaling: diversified pretraining sets can match or beat larger corpora on hit generation \citep{medina2026diversity}, and the ChemFM foundation model used scaling experiments to select an informative pretraining corpus rather than the largest available library \citep{cai2025chemfm}.

The closest prior study of downstream CLM scaling is NovoMolGen \citep{balaji2026scaling}, which extended scaling beyond pretraining loss to PMO and to a five-target novel-docking benchmark under a reinforcement-learning loop. Their docking metric is the mean QuickVina2 score of the top 5\% of ZINC-250K-novel molecules passing QED and SA filters. Across this benchmark, NovoMolGen reported flat docking performance from 32M to 1B parameters (five-target sum 66.3 versus 66.2~kcal/mol), suggesting early scaling limits for molecular optimization. It remains open whether that flat ceiling reflects a fundamental limit of CLM parameter scaling, or whether scaling behavior changes under evolutionary search, larger backbones up to 3B, expanded oracle budgets and broader docking tasks.

ChemBERTa \citep{chithrananda2020} and MolFormer \citep{ross2022} showed that large-scale self-supervised pretraining on SMILES yields useful representations for property prediction. Chemlactica is a family of Galactica-style decoders trained on PubChem molecules \citep{guevorguian2024, taylor2022galactica}; the same work introduces Mol-E, a Molecular Language Model powered Evolutionary Algorithm that uses that decoder as the proposal model on PMO. \citet{fahradyan2024} studied how Mol-E scales with Galactica-based Chemlactica models on PMO. As docking objectives became common, prior studies reported results on incompatible hit or lead tasks without a shared unique-molecule budget or validation/evaluation split \citep{pmodock}. PMO-Dock \citep{pmodock} standardizes three docking families (hit generation, lead optimization and specificity binding) under one protocol, with hyperparameters chosen on held-out validation tasks and a unique-molecule oracle budget on the evaluation tasks. Lead optimization seeks a stronger predicted binder structurally close to a known active ligand, while specificity binding seeks a larger docking-score margin between an on-target pocket and an off-target pocket. ChemLlama retains Chemlactica's property-tag training format while replacing the Galactica backbone with a Llama-3 decoder \citep{touvron2023, grattafiori2024} trained from scratch on the same PubChem corpus of approximately 110 million molecules \citep{kim2016}. PMO-Dock previously evaluated Mol-E with a single ChemLlama size.

This study evaluates data-matched model scaling across four parts:
\begin{enumerate}
\item We pretrain four ChemLlama models (170M, 380M, 1B and 3B parameters) with a Llama-3 architecture on a fixed PubChem corpus under a matched token budget of approximately 30 billion tokens.
\item We measure whether the reduction in pretraining loss with parameter count transfers to zero-shot property-conditioned generation.
\item We evaluate whether those pretraining gains transfer to four docking-based molecular optimization tasks: PMO-Dock hit generation, lead optimization and specificity binding, plus the five-target novel-docking protocol of \citet{balaji2026scaling}.
\item We fine-tune all four sizes on Polaris ADME \citep{polaris2024}, OpenADMET PXR induction \citep{pxr2024} and BELKA \citep{belka2024}, tuning hyperparameters independently for each model size so that scaling trends are not masked by under-tuned larger checkpoints \citep{lourie2026smallscale}.
\end{enumerate}
The Methods section details the pretrained models and evaluation protocols; evaluation code is publicly available \citep{molscalingcode}.

Across these evaluations, pretraining loss decreases monotonically with model size, and zero-shot property-conditioned generation inherits that improvement. On NovoMolGen's five-target novel-docking benchmark, evolutionary search with ChemLlama-380M, 1B and 3B surpasses NovoMolGen's flat 32M--1B ceiling at the matched $3{,}000$-molecule budget, with 3B reaching the highest mean score. Expanding the oracle budget to $10{,}000$ molecules improves all four sizes consistently and lifts even 170M above NovoMolGen's $3{,}000$-molecule score. Across PMO-Dock, no single size ranking emerges: hit generation saturates at 380M, while lead optimization and specificity binding shift with the oracle budget and overlap closely among 380M, 1B and 3B. Fine-tuned property prediction shows similarly mixed trends, with a modest mean rise on Polaris ADME and 380M peaks on PXR induction and BELKA. Together, these findings show that increasing CLM parameter count under a fixed pretraining token budget does not reliably translate into stronger downstream performance.

\section{Methods}\label{sec:methods}

\subsection{ChemLlama models and pretraining}\label{sec:models}

\begin{figure}[!t]
  \centering
  \begin{subfigure}{0.495\textwidth}
    \includegraphics[width=\textwidth]{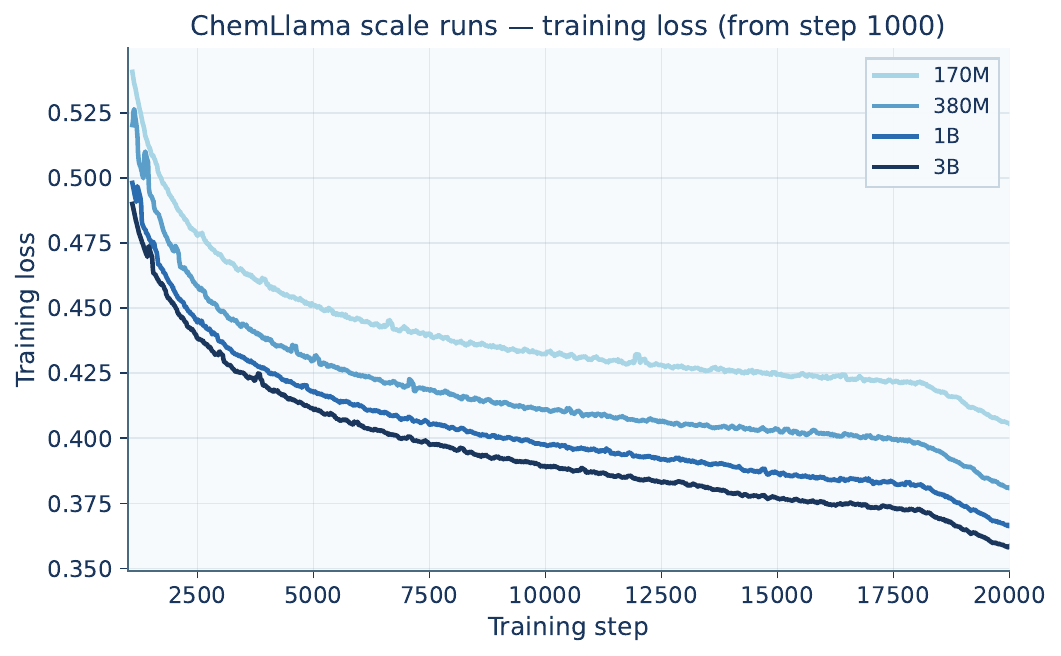}
    \caption{Training loss.}
    \label{fig:chemllama_train}
  \end{subfigure}
  \hfill
  \begin{subfigure}{0.495\textwidth}
    \includegraphics[width=\textwidth]{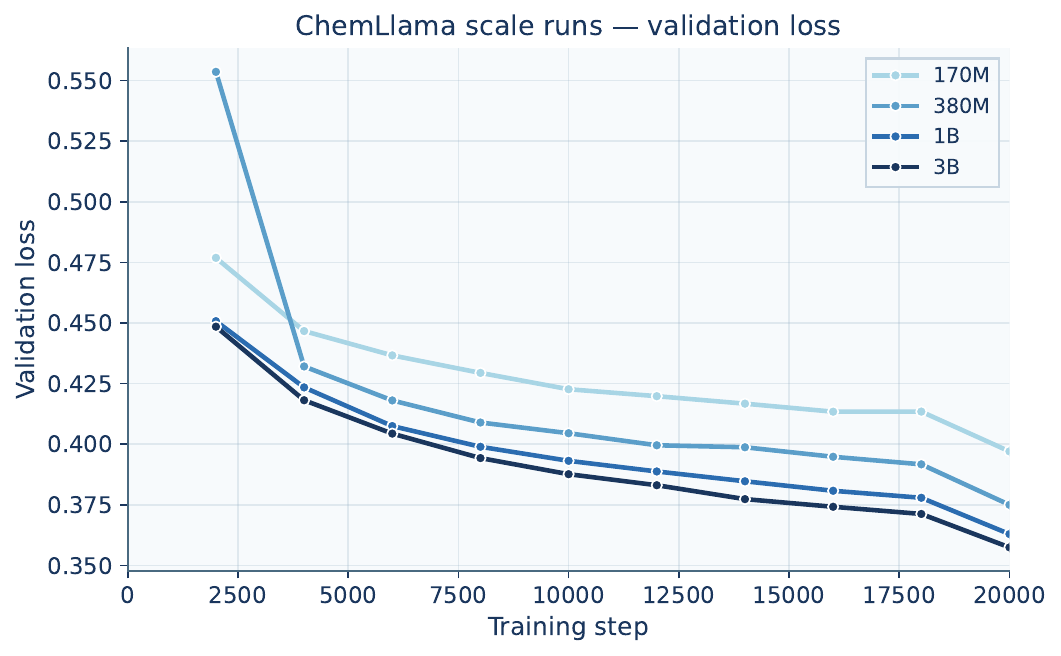}
    \caption{Validation loss.}
    \label{fig:chemllama_valid}
  \end{subfigure}
  \caption{Pretraining loss versus step for the four ChemLlama sizes under a matched budget of roughly $30$B tokens. Larger models reach lower training and validation loss. Training curves (a) are shown from step $1000$ (after warmup) with a 100-step moving average; validation loss (b) is evaluated every $2{,}000$ steps.}
  \label{fig:chemllama_loss}
\end{figure}

All downstream experiments in this paper use the same four decoder-only Transformers pretrained from scratch on the PubChem corpus \citep{kim2016}. The architectures follow Llama-3 \citep{touvron2023, grattafiori2024}, with tied input/output embeddings, the original Llama-3 tokenizer (vocabulary size $128{,}256$), and standard rotary positional embeddings (RoPE, $\theta=10{,}000$). The four checkpoints are named ChemLlama-170M, ChemLlama-380M, ChemLlama-1B (1.24 billion actual parameters) and ChemLlama-3B (3.21 billion actual parameters).

\begin{table}[ht]
  \caption{ChemLlama architectures and data-matched pretraining recipe on 6 GPUs. Tokens $=$ steps $\times$ BS $\times$ $2048$, where global batch size (BS) $=$ microbatch $\times$ gradient accumulation $\times$ 6. Wall time is elapsed training time. The 3B feed-forward network (FFN) uses a $2/3$ width multiplier matching Llama~3.2--3B. Heads are query / key-value.}
  \label{tab:pretrain}
  \centering
  \small
  \setlength{\tabcolsep}{5pt}
  \begin{tabular}{lccccccccccc}
        \toprule
        & \multicolumn{5}{c}{\textit{Architecture}} & \multicolumn{6}{c}{\textit{Pretraining}} \\
        \cmidrule(lr){2-6} \cmidrule(lr){7-12}
        \textbf{Model} & Params & $L$ & $d_{\mathrm{model}}$ & Heads & FFN & LR & BS & Tokens & $L_{\mathrm{tr}}$ & $L_{\mathrm{va}}$ & Wall (h) \\
        \midrule
        170M & 169M & 8  & 768  & 16/8 & 3072 & $6\times 10^{-4}$ & 768 & 31.46B & 0.406 & 0.397 & 8.2 \\
        380M & 383M & 16 & 1024 & 16/8 & 4096 & $6\times 10^{-4}$ & 756 & 30.97B & 0.383 & 0.375 & 12.9 \\
        1B & 1.24B & 16 & 2048 & 32/8 & 8192 & $4\times 10^{-4}$ & 720 & 29.49B & 0.374 & 0.363 & 26.9 \\
        3B   & 3.21B & 28 & 3072 & 24/8 & 8192 & $2\times 10^{-4}$ & 720 & 29.49B & 0.366 & 0.357 & 66.9 \\
        \bottomrule
  \end{tabular}
\end{table}

The training molecules come from the PubChemForLM corpus released with Chemlactica: approximately 110 million PubChem compounds with RDKit-standardized SMILES \citep{rdkit}, computed descriptors and related-molecule pairs, with a cutoff of 26 January 2023 \citep{guevorguian2024}. Each training example is a tagged string with a fixed core of descriptors always present (SMILES, similar neighbours, synthetic accessibility under the \texttt{[SAS]} tag, molecular weight, TPSA, calculated octanol--water partition coefficient CLogP, QED, ring count and molecular formula); every optional field is retained independently with probability $0.1$, matching Chemlactica. Tag syntax, tag ordering and ranged numeric properties are detailed in Appendix~\ref{app:pretrain}.

Training uses single-precision floating point (FP32) with AdamW, gradient clipping at $1.0$, sequence length $2048$, seed $42$ and $20{,}000$ steps. Validation loss is logged every $2{,}000$ steps. The learning-rate schedule follows warmup--stable--decay: linear warmup over the first $500$ steps, a constant peak for steps $500$--$18{,}000$ and linear decay to zero over the final $10\%$ of training (Figure~\ref{fig:chemllama_lr}). Peak learning rate, global batch size, token count and wall-clock time are listed in Table~\ref{tab:pretrain}. Global batch size is nearly matched ($720$--$768$ sequences), giving every size a data-matched budget of roughly $30$ billion tokens ($29.5$--$31.5$B tokens; smaller models see $6.7\%$ more tokens due to microbatch divisibility across 6 GPUs).

Peak learning rate is reduced for the two larger models. Microbatch $\times$ gradient accumulation on 6 GPUs is $16\times 8$, $14\times 9$, $10\times 12$ and $6\times 20$ at 170M, 380M, 1B and 3B, respectively. All four sizes use the same corpus, step count and tokenizer, and all downstream evaluations start from the final step-$20{,}000$ checkpoints released on Hugging Face. Conditional generation and molecular optimization use these checkpoints zero-shot, whereas property prediction attaches a lightweight prediction head and fine-tunes with a size-specific hyperparameter search.

\subsection{Conditional generation}\label{sec:methods-condgen}
Conditional generation tests whether a pretrained ChemLlama model can emit a molecule matching prompted property values without task-specific fine-tuning. We measure how conditioning error scales with model size $N$ across single-, two- and three-property prompts, and permute the QED and SA tags on multi-property prompts to test whether tag order biases generation.

We evaluate the four ChemLlama checkpoints zero-shot on nine prompt templates: QED, SA and similarity alone; QED$+$SA in both tag orders; QED$+$similarity and SA$+$similarity; and QED$+$SA$+$similarity in both tag orders with similarity held last. Each template uses 1000 prompts (36{,}000 total generations across four sizes and nine templates). QED and SA targets are drawn from a single molecule randomly sampled from ZINC-250K so that every target pair is chemically attainable. Because random molecule pairs from ZINC-250K are mostly dissimilar, prompts built from their Tanimoto similarities would cluster near zero, while uniform draws from $[0,1]$ against a random reference need not be chemically realizable. Similarity targets are therefore drawn from real molecule pairs in a ZINC-250K subset that combines diverse molecules selected via MaxMin fingerprint picking with their nearest-neighbour analogs. A draw from $\mathrm{Uniform}[0,1]$ selects the closest unused pair, ensuring that all 1000 reference molecules and 1000 witness molecules are distinct and that every prompted similarity is attainable. A prompt consists of property tags followed by \texttt{{[}SMILES{]}}, and the model decodes until \texttt{{[}/SMILES{]}}. Prompt templates, target sampling and decoding settings are detailed in Appendix~\ref{app:condgen} and Table~\ref{tab:condgen_prompts}.

The primary metric is conditioning error, the MAE between the prompted target and the descriptor of the generated molecule, on valid SMILES only. Table~\ref{tab:condgen_mae} reports the mean with the standard error over valid prompts as a subscript (Tables~\ref{tab:condgen_mae_sim} and~\ref{tab:condgen_mae_swap} report similarity MAE and swapped tag orders as mean $\pm$ standard error). A trial is valid if a SMILES span can be extracted, RDKit parses it and every prompted descriptor can be computed. Validity is reported per prompt type and size. Exact copies of pretraining SMILES are counted on the same generations. Distance of non-copies to the nearest corpus neighbour is defined in Appendix~\ref{app:condgen}.

\subsection{Molecular optimization}\label{sec:methods-molopt}
Molecular optimization puts the same prompt format inside Mol-E \citep{guevorguian2024}. The language model proposes candidates, an external oracle scores them and the best-scoring molecules are fed back as prompts. The oracle is docking, so evaluations are expensive and budgeted, and success is a docking outcome rather than error on a prompted property.

\subsubsection{PMO-Dock}\label{sec:methods-pmodock}
We run Mol-E across all three PMO-Dock task families (hit generation, lead optimization and specificity binding) using each of the four ChemLlama sizes as the proposal backbone. Throughout the optimization experiments, QuickVina2 docking scores \citep{alhossary2015} (computed at exhaustiveness 1) are reported negated in kcal/mol so that higher values indicate stronger predicted binding. Whereas PMO-Dock evaluated Mol-E at one ChemLlama size under the original unique-molecule budgets, we sweep both model size $N$ and unique-molecule oracle budget $k$ up to $k=10000$. The budget $k$ counts only valid SMILES not previously scored in that run; each iteration samples until 50 new valid molecules are obtained and then docks them. Mol-E hyperparameters are held fixed across sizes. Each size is evaluated over five random seeds: hit generation covers five target proteins (100 runs total), lead optimization covers five proteins with three seed ligands each (300 runs), and specificity binding pairs the TYK2 JH2 on-target pocket (PDB 6NZP) against five off-target pockets (100 runs). Pairwise size rankings at the original PMO-Dock budgets and at $k=10000$ are assessed with a 10{,}000-replicate cross-task bootstrap over task $\times$ seed cells (25 cells for hit generation and specificity binding, 75 for lead optimization), treating one model size as statistically ahead of another when it achieves a higher mean in at least 95\% of replicates (Appendix~\ref{app:molopt} and Figures~\ref{fig:bootstrap_orig} and~\ref{fig:bootstrap_10k}).

In hit generation, a molecule is counted as a hit if it simultaneously meets a target-specific docking cutoff (against PARP1, FA7, 5-HT1B, BRAF or JAK2), $\mathrm{QED} \ge 0.5$ and $\mathrm{SA} \le 5$; the metric is the hit rate at budget $k$, defined as the percentage of the first $k$ unique valid molecules that qualify as hits. In lead optimization, search starts from a known active ligand and maximizes predicted docking affinity against one of the same five proteins subject to lead constraints (Tanimoto similarity to the seed ligand, $\mathrm{QED} \in [0.6, 1]$ and $\mathrm{SA} \in [1, 4]$); the metric is the top-1 constraint-satisfying docking score in kcal/mol (defaulting to the seed score if no candidate satisfies all constraints). In specificity binding, search maximizes the docking-score margin of the TYK2 JH2 on-target pocket (6NZP) over an off-target pocket subject to specificity constraints (on-target negated docking score at least the median docking score of known actives for 6NZP, 10.67~kcal/mol, together with $\mathrm{QED} \in [0.4, 1]$ and $\mathrm{SA} \in [1, 4]$). The five off-target pockets are 7UYT (TYK2 JH1), 5UT5 (JAK2 JH2), 7UYW (JAK2 JH1), 4L00 (JAK1 JH2) and 5KHW (JAK1 JH1), and the metric is the mean top-10 constraint-satisfying margin in kcal/mol.

\subsubsection{Novel docking}\label{sec:methods-noveldock}
Whereas PMO-Dock hit generation measures the fraction of proposals passing a docking cutoff, \citet{balaji2026scaling} evaluate the top-5\% predicted docking scores among novel drug-like molecules. To place the four ChemLlama sizes alongside their published NovoMolGen scores, we run Mol-E on the same five target proteins using their evaluation metric. Because \citet{balaji2026scaling} optimize with reinforcement learning while we use Mol-E, this comparison evaluates end-to-end systems on a shared metric rather than isolating search algorithms.

A generated molecule is eligible if it is RDKit-valid, unique within the run, has Morgan Tanimoto similarity below $0.4$ to ZINC-250K, and satisfies $\mathrm{QED} \ge 0.5$ and $\mathrm{SA} \le 5$. The evaluation metric is the mean negated QuickVina2 score (in kcal/mol, exhaustiveness 1; higher is better) of the top $5\%$ of eligible molecules, summed across the five targets. We score every run at $k=3000$ (the original oracle budget of \citet{balaji2026scaling}) and extend all runs to $k=10000$ to examine budget scaling.

During search, Mol-E optimizes a shaped docking reward: the negated QuickVina2 docking score divided by 20, multiplied by three penalty factors for the target-specific median docking score of known actives (lower bound), $\mathrm{QED} \in [0.5, 1]$ and $\mathrm{SA} \in [1, 5]$. Each factor equals 1 when the criterion is met and decays as $\exp(-\tfrac{1}{2}(d/\sigma)^2)$ outside it, where $d$ is the distance to the cutoff or nearest interval endpoint (widths $\sigma$ in Appendix~\ref{app:molopt}), so any candidate meeting all three cutoffs is ranked directly by its normalized docking score. Pool size, prompts per iteration and sampling match the PMO-Dock Mol-E configuration (Appendix~\ref{app:molopt} and Table~\ref{tab:molopt_config}).

\subsection{Property prediction}\label{sec:methods-property}
We fine-tune the four ChemLlama models to predict molecular properties from SMILES strings across three distinct benchmark settings. Table~\ref{tab:dataset_summary} summarizes the downstream datasets, task formulations and split sample sizes.

\begin{table}[ht]
  \centering
  \caption{Overview of evaluated downstream property prediction benchmark datasets.}
  \label{tab:dataset_summary}
  \begin{tabular}{llr}
    \toprule
    \textbf{Dataset} & \textbf{Task Formulation} & \textbf{Train / Test Samples} \\
    \midrule
    Polaris ADME & Multi-task Regression (6 endpoints) & 2,812 / 704 \\
    PXR Induction & Single-task Regression ($p\text{EC}_{50}$) & 4,140 / 513 \\
    BELKA & Multi-target Binary Classification & $\sim$98.4M / $\sim$1.67M \\
    \bottomrule
  \end{tabular}
\end{table}

Polaris ADME (\texttt{polaris/adme-fang-r-1}) is a multi-task regression benchmark covering six experimental ADME endpoints: Human Liver Microsomal Clearance (HLM), Rat Liver Microsomal Clearance (RLM), MDR1-MDCK Efflux Ratio, Aqueous Solubility, Human Plasma Protein Binding (hPPB) and Rat Plasma Protein Binding (rPPB) \citep{polaris2024, fang2023adme}. The number of available training samples varies substantially across endpoints, ranging from 127 to 2,467 compounds (Table~\ref{tab:polaris_endpoint_samples}).

\begin{table}[ht]
  \centering
  \caption{Number of training samples per property endpoint in the Polaris ADME multi-task benchmark.}
  \label{tab:polaris_endpoint_samples}
  \begin{tabular}{llr}
    \toprule
    \textbf{Property / Assay} & \textbf{Endpoint Identifier} & \textbf{Training Samples} \\
    \midrule
    Human Liver Microsomal Clearance & \texttt{LOG\_HLM\_CLint} & 2,467 \\
    Rat Liver Microsomal Clearance & \texttt{LOG\_RLM\_CLint} & 2,441 \\
    MDR1-MDCK Efflux Ratio & \texttt{LOG\_MDR1-MDCK\_ER} & 2,100 \\
    Aqueous Solubility & \texttt{LOG\_SOLUBILITY} & 1,724 \\
    Human Plasma Protein Binding & \texttt{LOG\_HPPB} & 148 \\
    Rat Plasma Protein Binding & \texttt{LOG\_RPPB} & 127 \\
    \bottomrule
  \end{tabular}
\end{table}

OpenADMET PXR induction is single-task continuous regression predicting ligand-induced agonist activation ($p\text{EC}_{50}$) of the human Pregnane X Receptor on 4,140 training and 513 unblinded test molecules \citep{pxr2024}. 

BELKA is a large-scale multi-target binary classification benchmark derived from DNA-encoded chemical library (DEL) screening against BRD4, HSA and sEH, with active binders comprising less than 0.5\% of the dataset \citep{belka2024}. For BELKA, final multiseed models were trained on the full 98.4M samples without internal validation splits, and predictions were evaluated on the official Kaggle test benchmark ($\sim$1.67M compounds) across both the Public (contains $\sim$35\% of the out-of-distribution test data) and Private (contains $\sim$65\% of the out-of-distribution test data) leaderboards \citep{belka2024}.

Each model scale was tuned independently via Bayesian optimization across a defined hyperparameter search space (see Table~\ref{tab:search_space}), spanning differential learning rates, weight decay, MLP capacity, pooling mechanisms, batch sizes and depth-proportional layer unfreezing \citep{howard2018universal, snoek2012practical}. Optimal hyperparameters are listed in Tables~\ref{tab:polaris_hparams}--\ref{tab:belka_hparams}. Reported scores are means over five random seeds. Size rankings on Polaris ADME are compared with a cross-task bootstrap over the 30 endpoint $\times$ seed cells (Appendix~\ref{app:plots} and Figure~\ref{fig:bootstrap_polaris}). Data curation, splitting protocols and runtime details are provided in Appendix~\ref{app:prop_pred} and Tables~\ref{tab:grid_runtimes} and~\ref{tab:individual_runtimes}.

\section{Results}\label{sec:results}

\begin{table}[t]
\centering
\caption{Hyperparameter search spaces across the evaluated downstream benchmarks.}
\label{tab:search_space}
\footnotesize
\setlength{\tabcolsep}{4pt}
\begin{tabular}{@{}lccc@{}}
\toprule
\textbf{Hyperparameter} & \textbf{BELKA} & \textbf{PXR Induction} & \textbf{Polaris ADME multitask} \\
\midrule
Head Learning Rate & $[10^{-4}, 10^{-2}]$ & $[10^{-5}, 5\times 10^{-2}]$ & $[10^{-5}, 5\times 10^{-2}]$ \\
Backbone Learning Rate & $[10^{-5}, 10^{-3}]$ & $[10^{-6}, 5\times 10^{-3}]$ & $[10^{-6}, 5\times 10^{-3}]$ \\
Weight Decay  & $\{0.001, 0.05, 0.1, 0.2\}$ & $\{0.001, 0.05, 0.1, 0.15, 0.2, 0.25\}$ & $\{0.001, 0.05, 0.1, 0.15, 0.2, 0.25\}$ \\
MLP Hidden Dimension & $\{512, 1024\}$ & $\{256, 512, 1024\}$ & $\{256, 512, 1024\}$ \\
Pooling Mechanism & $\{\text{last token}, \text{attn}\}$ & $\{\text{mean}, \text{last token}, \text{attn}\}$ & $\{\text{mean}, \text{last token}, \text{attn}\}$ \\
Batch Size & 128 & $\{16, 32, 64\}$ & $\{16, 32, 64\}$ \\
Epochs & 1 & 10 & 10 \\
Focal Loss Parameter ($\gamma$) & $\{0, 2\}$ & N/A & N/A \\
\midrule
\multicolumn{4}{l}{\textit{Depth-Proportional Unfrozen Layer Ranges}} \\
\quad 170M ($L=8$) & $\{4, 8\}$ & $\{2, 4, 8\}$ & $\{2, 4, 8\}$ \\
\quad 380M ($L=16$) & $\{4, 8, 16\}$ & $\{2, 4, 8, 12, 16\}$ & $\{2, 4, 8, 12, 16\}$ \\
\quad 1B ($L=16$) & $\{4, 8, 16\}$ & $\{2, 4, 8, 12, 16\}$ & $\{2, 4, 8, 12, 16\}$ \\
\quad 3B ($L=28$) & $\{4, 8, 16, 28\}$ & $\{2, 4, 8, 12, 16, 20, 24, 28\}$ & $\{2, 4, 8, 12, 16, 20, 24, 28\}$ \\
\bottomrule
\end{tabular}
\end{table}

\subsection{Pretraining loss}
Under the data-matched budget of roughly 30 billion tokens, both training and validation loss decrease monotonically with parameter count (Figure~\ref{fig:chemllama_loss} and Table~\ref{tab:pretrain}): final validation loss falls from $0.397$ at 170M to $0.357$ at 3B. This monotonic pretraining improvement provides the baseline against which downstream transfer is evaluated below.

\subsection{Conditional generation}\label{sec:condgen}

\begin{figure}[!t]
\centering
\includegraphics[width=0.82\textwidth]{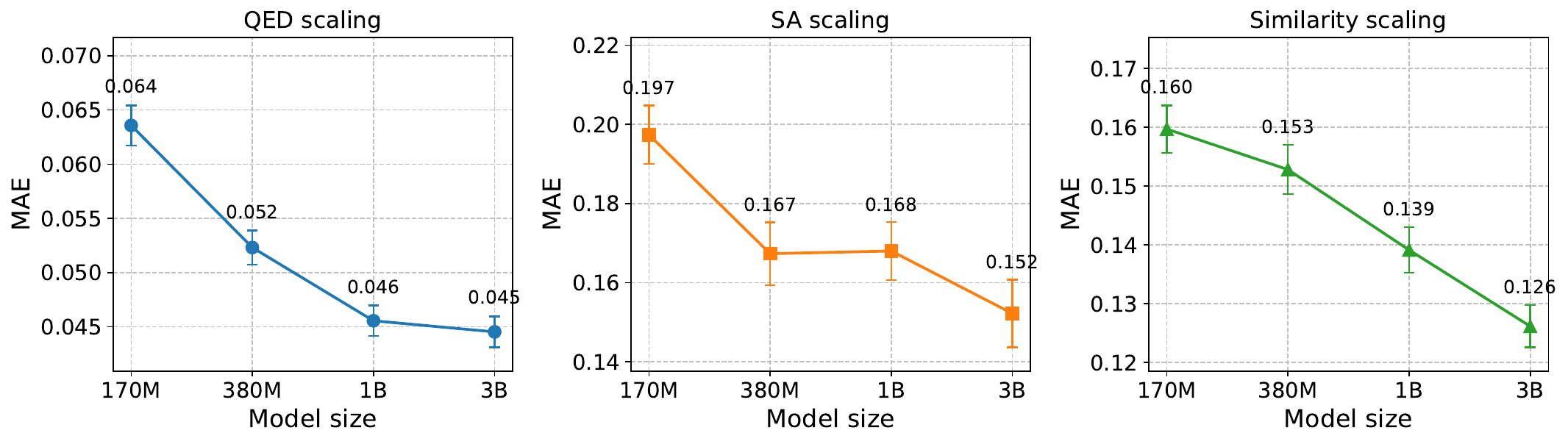}
\caption{Conditioning error versus model size under single-property prompts. Error bars are the standard error of the MAE over valid prompts.}
\label{fig:cond_single}

\vspace{0.6em}

\captionsetup{type=table}
\caption{QED and SA conditioning error (MAE, lower is better) as further constraints are added. The subscript on each mean is the standard error over valid prompts (one decoding seed). Two- and three-property columns use the tag order that places the reported property first, with similarity last. Best mean per column in bold. Similarity MAE and the swapped tag orders are in Tables~\ref{tab:condgen_mae_sim} and~\ref{tab:condgen_mae_swap}.}
\label{tab:condgen_mae}
\footnotesize
\setlength{\tabcolsep}{3.5pt}
\begin{tabular}{lcccccccc}
\toprule
& \multicolumn{4}{c}{\textit{QED error}} & \multicolumn{4}{c}{\textit{SA error}} \\
\cmidrule(lr){2-5} \cmidrule(lr){6-9}
\textbf{Model} & Alone & $+$SA & $+$Sim. & Triple & Alone & $+$QED & $+$Sim. & Triple \\
\midrule
170M & \maese{0.064}{0.002} & \maese{0.066}{0.002} & \maese{0.108}{0.003} & \maese{0.106}{0.003} & \maese{0.197}{0.007} & \maese{0.184}{0.006} & \maese{0.344}{0.013} & \maese{0.337}{0.012} \\
380M & \maese{0.052}{0.002} & \maese{0.056}{0.002} & \maese{0.109}{0.004} & \maese{0.104}{0.003} & \maese{0.167}{0.008} & \maese{0.143}{0.006} & \maese{0.363}{0.017} & \maese{0.278}{0.011} \\
1B & \maese{0.046}{0.001} & \maese{0.051}{0.002} & \maese{0.099}{0.003} & \maese{0.091}{0.003} & \maese{0.168}{0.007} & \maese{0.137}{0.005} & \maese{0.311}{0.014} & \maese{0.266}{0.010} \\
3B & \maesebf{0.045}{0.001} & \maesebf{0.047}{0.001} & \maesebf{0.083}{0.003} & \maesebf{0.083}{0.003} & \maesebf{0.152}{0.009} & \maesebf{0.132}{0.006} & \maesebf{0.284}{0.012} & \maesebf{0.263}{0.011} \\
\bottomrule
\end{tabular}
\end{figure}

\claim{Single properties.}
Zero-shot conditioning error decreases steadily with model size across all three single-property prompts (Figure~\ref{fig:cond_single} and Table~\ref{tab:condgen_mae}), with 3B achieving the lowest mean error in every column. QED error drops sharply from 170M to 1B (0.064 to 0.046) and then levels off at 3B (0.045), whereas SA (0.197 to 0.152) and similarity (0.160 to 0.126) continue improving through 3B.

\claim{Multi-property conditioning and tag order.}
Adding a second numeric property barely degrades accuracy: on QED$+$SA prompts, QED error stays close to the single-property baseline and SA error actually improves (Table~\ref{tab:condgen_mae}). In contrast, pairing either scalar descriptor with a structural similarity constraint roughly doubles both QED and SA error (at 3B, QED MAE rises from 0.045 to 0.083 and SA from 0.152 to 0.284), while similarity error itself remains close to its single-property level (Table~\ref{tab:condgen_mae_sim}). Combining all three properties adds little further degradation beyond the similarity pairs, so joint three-property control is governed mainly by the similarity constraint. Tag order has a small, consistent effect on the QED$+$SA pair: placing SA first lowers SA error at every model size (0.132 versus 0.143 at 3B) without improving QED. Once similarity is included, however, tag order has negligible impact at 1B and 3B (Figures~\ref{fig:cond_double}--\ref{fig:cond_triple} and Table~\ref{tab:condgen_mae_swap}).

\begin{figure}[!t]
\centering
\begin{subfigure}[t]{0.495\textwidth}
  \centering
  \includegraphics[width=\linewidth]{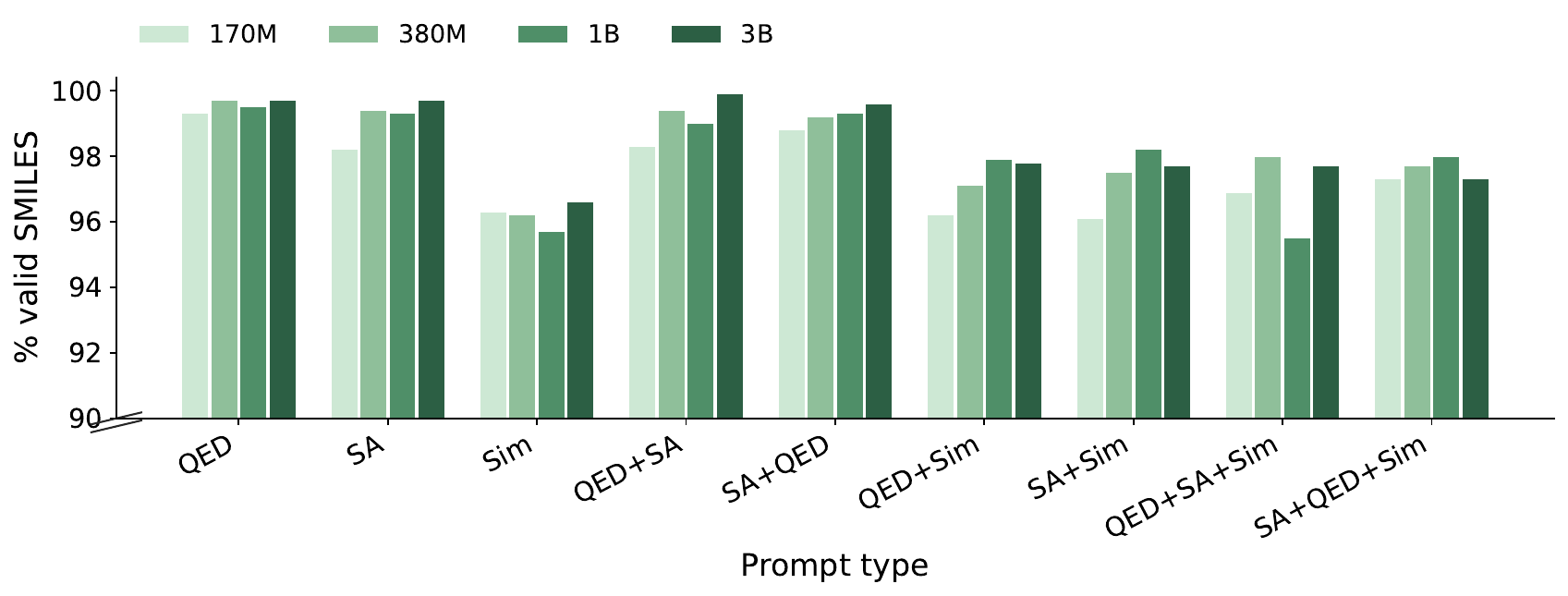}
  \caption{Validity of generated SMILES. The $y$-axis is truncated at 90\%.}
  \label{fig:condgen_validity}
\end{subfigure}
\hfill
\begin{subfigure}[t]{0.495\textwidth}
  \centering
  \includegraphics[width=\linewidth]{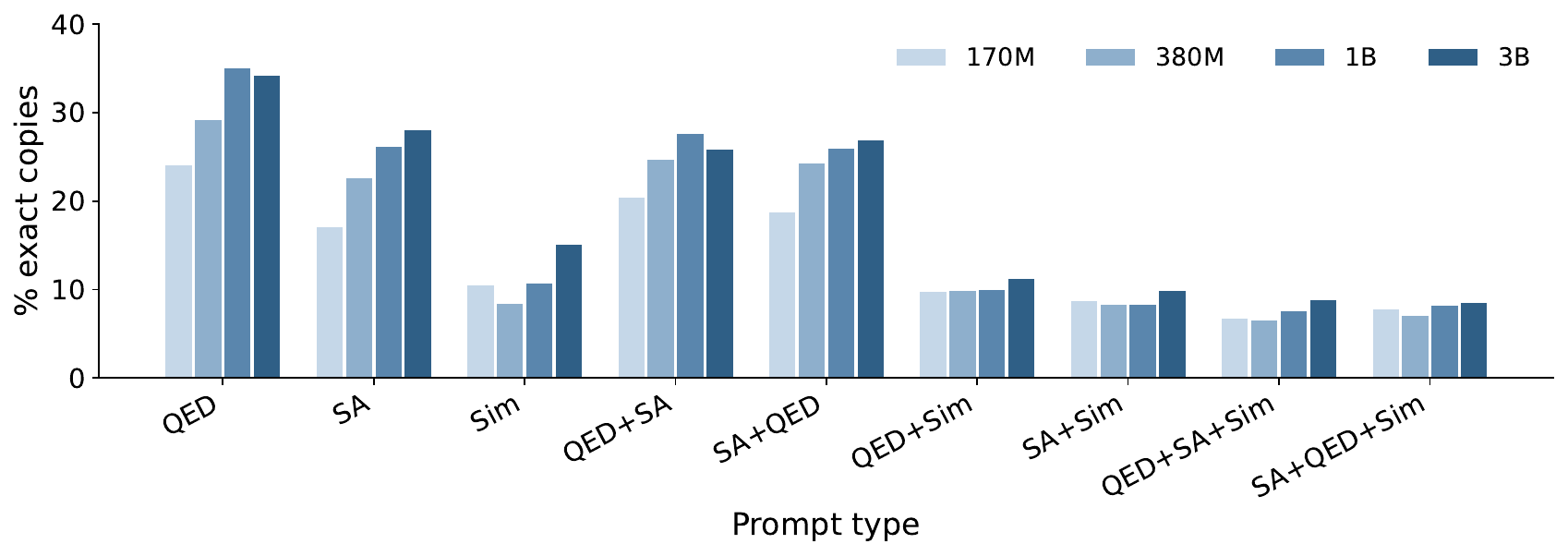}
  \caption{Exact copies among valid SMILES.}
  \label{fig:condgen_copy}
\end{subfigure}
\caption{Validity and exact-copy rates by prompt type and model size.}
\label{fig:condgen_validity_copy}
\end{figure}

\claim{Validity and pretraining-corpus copying.}
Chemical validity remains high across all templates and scales, averaging 98.1\% across all 36{,}000 generations, with similarity constraints reducing validity by only 1--3 percentage points (Figure~\ref{fig:condgen_validity_copy}, panel~\ref{fig:condgen_validity}; Table~\ref{tab:condgen_validity}. Scaling improvements in MAE therefore reflect tighter property control rather than recovery from invalid SMILES syntax. Exact-copy rates, however, rise with parameter count on scalar-property prompts (Figure~\ref{fig:condgen_copy}; Table~\ref{tab:condgen_copy}: QED-only prompts copy roughly a third of valid outputs verbatim from PubChemForLM at 1B (35.1\%) and 3B (34.2\%), up from 24.1\% at 170M. Prompts that include a similarity constraint copy far less often (6--11\%, except 15.1\% for single similarity at 3B). Among non-copied molecules, nearest-neighbour Tanimoto distances to the pretraining corpus depend strongly on prompt type but remain nearly invariant to model size (Figures~\ref{fig:condgen_nn} and~\ref{fig:condgen_nn_all}).

\subsection{Molecular optimization}\label{sec:molopt}
\begin{figure}[!t]
  \begin{center}
    \begin{subfigure}[t]{0.42\textwidth}
      \centering
      \includegraphics[width=\linewidth]{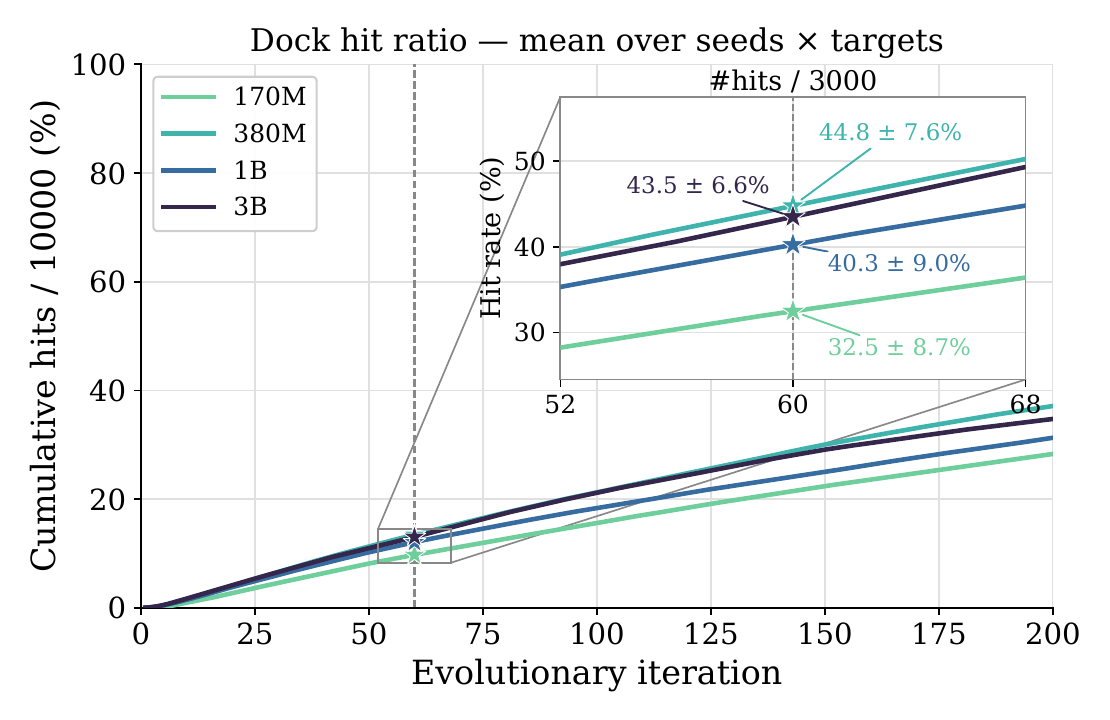}
      \caption{Hit generation}
      \label{fig:hitgen}
    \end{subfigure}
    \hfill
    \begin{subfigure}[t]{0.42\textwidth}
      \centering
      \includegraphics[width=\linewidth]{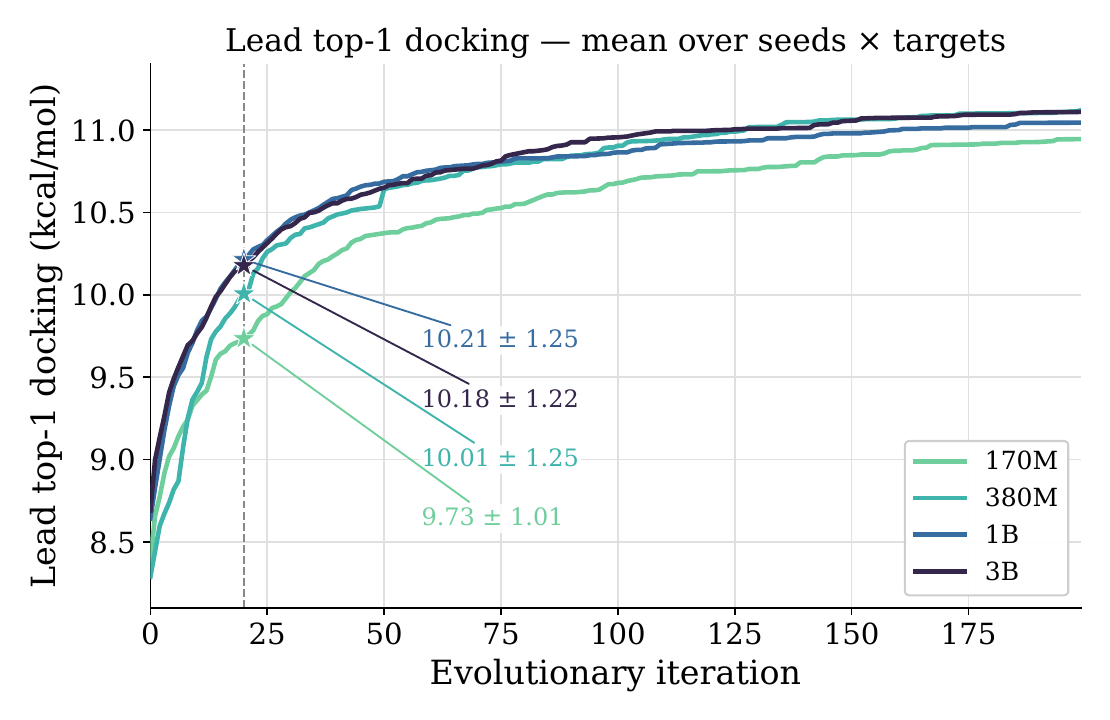}
      \caption{Lead optimization}
      \label{fig:leadopt}
    \end{subfigure}

    \vspace{0.6em}

    \begin{subfigure}[t]{0.42\textwidth}
      \centering
      \includegraphics[width=\linewidth]{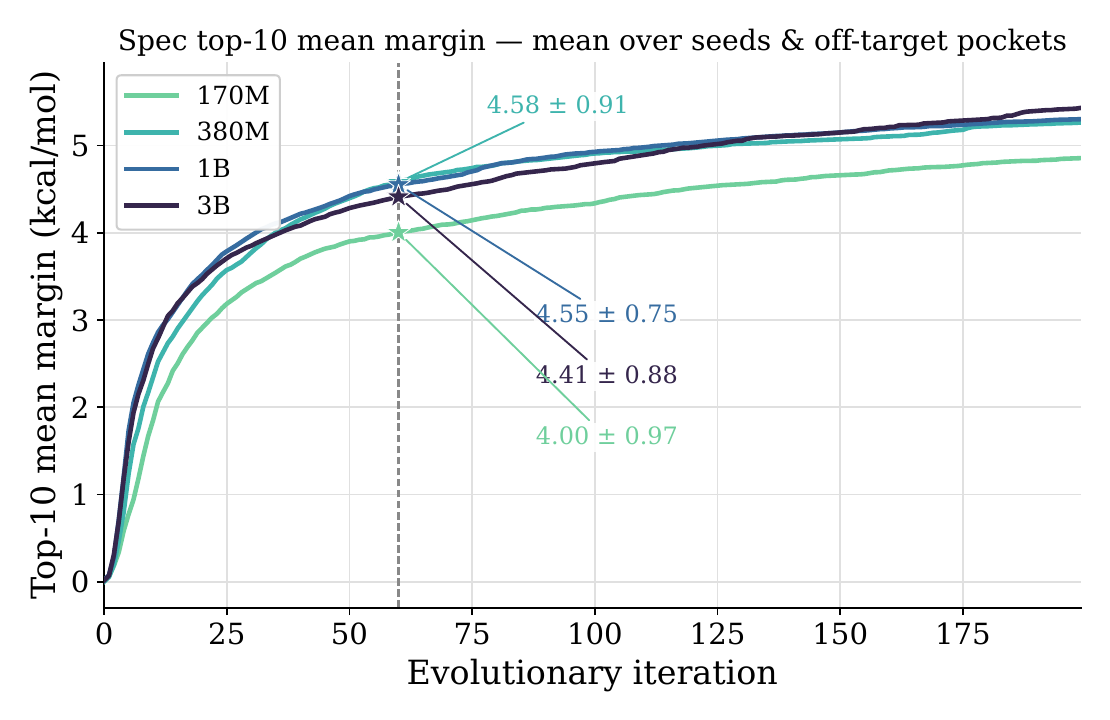}
      \caption{Specificity binding}
      \label{fig:specbind}
    \end{subfigure}
    \hfill
    \begin{subfigure}[t]{0.42\textwidth}
      \centering
      \includegraphics[width=\linewidth]{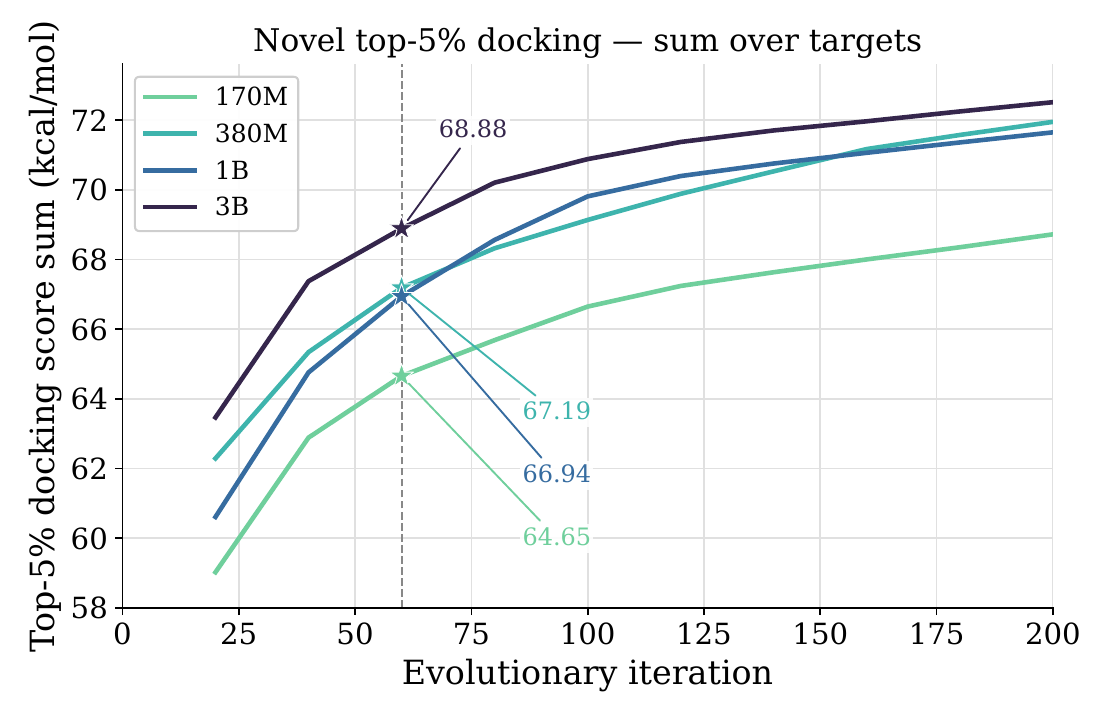}
      \caption{Novel docking}
      \label{fig:noveldock_vs_budget}
    \end{subfigure}
  \end{center}
  \caption{Search curves for the three PMO-Dock task families and for novel docking, each averaged over tasks and seeds. (a)~Cumulative hits divided by $10000$ versus iteration. The inset uses denominator $3000$, so the star is the PMO-Dock hit rate at $k{=}3000$. (b)~Lead-optimization top-1 constraint-satisfying docking score (kcal/mol) versus iteration (stars mark $k{=}1000$). (c)~Specificity-binding top-10 mean docking margin (kcal/mol) versus iteration (stars mark $k{=}3000$). (d)~Five-target novel docking sum of mean top-$5\%$ docking scores (kcal/mol, higher is better) versus iteration (stars mark $k{=}3000$).}
  \label{fig:molopt_cross}
\end{figure}

Figure~\ref{fig:molopt_cross} summarizes cross-target search trajectories for the three PMO-Dock families and the novel-docking benchmark; per-target tables and curves are provided in Tables~\ref{tab:noveldock_3k_si}--\ref{tab:specbind} and Figures~\ref{fig:noveldock_size_per_target}--\ref{fig:spec_per_target}.

\subsubsection{Hit generation}

\claim{Scaling in $N$ and $k$.}
At the PMO-Dock budget ($k=3000$), cross-target hit rate jumps from 32.5\% at 170M to 44.8\% at 380M and then plateaus (40.3\% at 1B, 43.5\% at 3B; Figure~\ref{fig:hitgen} and Table~\ref{tab:hitgen}). Under the cross-task bootstrap, 380M significantly outperforms 170M and 1B, while 380M and 3B are statistically indistinguishable (Figures~\ref{fig:bootstrap_orig} and~\ref{fig:bootstrap_10k}); 1B is never the top size on any individual protein. Extending the budget to $k=10000$ increases the cumulative hit count while lowering the hit fraction (as later proposals qualify less frequently) and preserves the exact same size ranking, indicating no trade-off between $N$ and $k$. Across all four sizes, mean negated docking scores of accepted hits sit just above each target cutoff (Table~\ref{tab:molopt_dock}), showing that larger models increase the yield of constraint-satisfying hits without pushing binding affinity further once the cutoff is met.

\subsubsection{Lead optimization}

\claim{Scaling in $N$ and $k$.}
At the original budget ($k=1000$, Figure~\ref{fig:leadopt}), lead optimization favors the larger checkpoints: 1B (10.21~kcal/mol) and 3B (10.18~kcal/mol) both significantly outperform 170M (9.73~kcal/mol), while 380M sits in between (10.01~kcal/mol; Table~\ref{tab:leadopt} and Figure~\ref{fig:bootstrap_orig}). Unlike hit generation, the lead-optimization objective continues rewarding stronger docking scores after property constraints are satisfied, allowing larger models to find stronger top-1 binders at low budget. Extending every run to $k=10000$ lifts all four sizes, but compresses them into a narrow 0.17~kcal/mol band (10.95 to 11.12~kcal/mol), where 380M (11.12~kcal/mol) and 3B (11.11~kcal/mol) slightly edge out 1B (11.05~kcal/mol; Table~\ref{tab:leadopt} and Figures~\ref{fig:lead_per_target} and~\ref{fig:bootstrap_10k}). Additional oracle calls therefore erase the initial advantage of 1B over 380M.

\subsubsection{Specificity binding}

\claim{Scaling in $N$ and $k$.}
At $k=3000$ (Figure~\ref{fig:specbind}), 380M achieves the highest mean top-10 selectivity margin across the five off-target pockets (4.58~kcal/mol), followed closely by 1B (4.55~kcal/mol), 3B (4.41~kcal/mol) and 170M (4.00~kcal/mol; Table~\ref{tab:specbind}. Extending to $k=10000$ raises margins across all sizes, with 3B reaching the highest mean (5.43~kcal/mol versus 5.30 at 1B, 5.27 at 380M and 4.86 at 170M). At both budgets, the cross-task bootstrap separates 380M, 1B and 3B from 170M, but finds no statistically supported ranking among the three larger sizes (Figures~\ref{fig:spec_per_target}, \ref{fig:bootstrap_orig} and~\ref{fig:bootstrap_10k}).

\subsubsection{Elite-pool distance to the pretraining corpus}\label{sec:elite-pool}

Across all four model sizes, elite-pool proximity to PubChemForLM is governed by the task family rather than parameter count (Appendix~\ref{app:molopt} and Figure~\ref{fig:pmodock_pool_nn}). Hit-generation and specificity-binding elite pools rapidly move away from the pretraining corpus (mean nearest-neighbour Tanimoto distance rising from 0.21--0.28 initially to 0.51--0.55 by $k=1000$ and 0.55--0.64 by $k=10000$), whereas lead-optimization pools remain closer (0.39--0.47) because of their explicit similarity constraint to a known active ligand. Across the 100 hit-generation runs at $k=3000$, mean corpus distance does not predict hit rate (Spearman $r=0.08$), whereas elite-pool turnover correlates strongly with success ($r=0.51$).

\subsubsection{Novel docking}\label{sec:noveldock}

\begin{figure}[ht]
\centering
\includegraphics[width=0.46\textwidth]{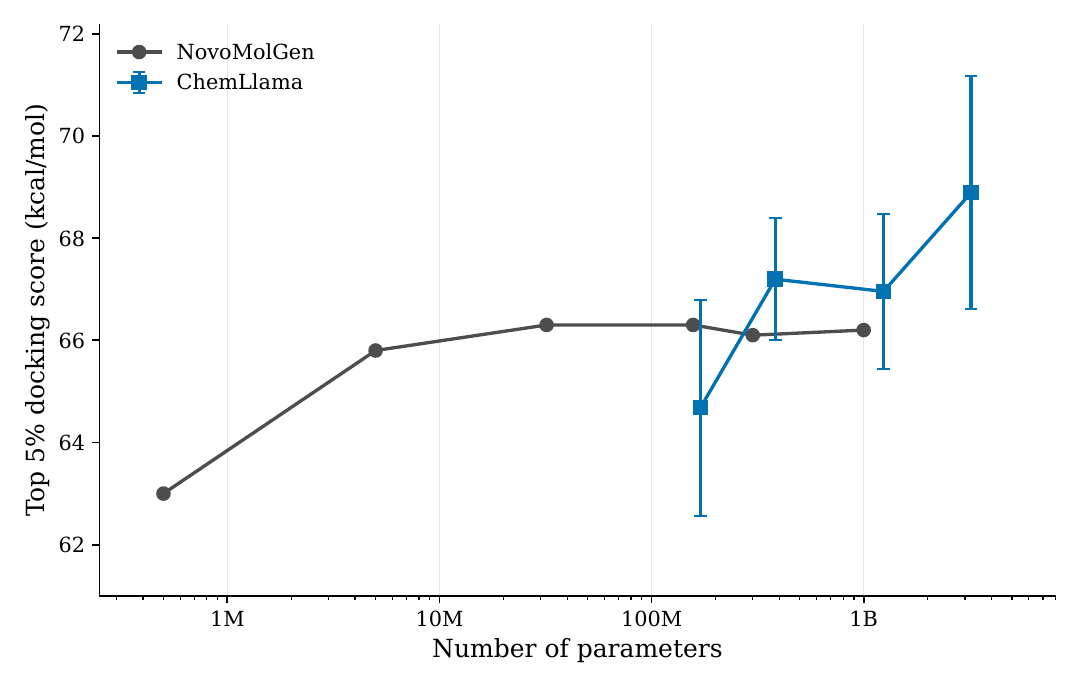}
\caption{Five-target novel docking versus model size at $k=3000$ unique oracle calls, compared with NovoMolGen \citep{balaji2026scaling}. The y-axis is the negated five-target sum of mean top-$5\%$ QuickVina2 docking scores in kcal/mol (higher is better). ChemLlama error bars show the sample standard deviation over five seeds; NovoMolGen has no published seed standard deviation.}
\label{fig:noveldock_vs_size}
\end{figure}

Figure~\ref{fig:noveldock_vs_size} and Table~\ref{tab:noveldock_3k} compare the four ChemLlama sizes against NovoMolGen \citep{balaji2026scaling} at $k=3000$, and Figure~\ref{fig:noveldock_vs_budget} tracks the five-target sum up to $k=10000$ (per-target breakdowns in Tables~\ref{tab:noveldock_3k_si} and~\ref{tab:noveldock_10k_si} and Figures~\ref{fig:noveldock_size_per_target} and~\ref{fig:noveldock_budget_per_target}).

\claim{Scaling in $N$ and $k$.}
Whereas NovoMolGen remains flat from 32M to 1B parameters (66.3 versus 66.2~kcal/mol at $k=3000$), ChemLlama with Mol-E rises from 64.65~kcal/mol at 170M to 68.88~kcal/mol at 3B (Table~\ref{tab:noveldock_3k}). All three larger models (380M, 1B and 3B) surpass NovoMolGen's flat ceiling at the matched budget, with 3B achieving the highest mean score on four of the five proteins. However, seed-to-seed variance is substantial ($\pm 1.2$ to $\pm 2.3$~kcal/mol across seeds, Figure~\ref{fig:noveldock_vs_size}). As a result, 380M, 1B and NovoMolGen-32M overlap closely, and the small dip from 380M to 1B falls well within run-to-run noise. Extending every run to $k=10000$ improves all four sizes consistently (68.72 to 72.51~kcal/mol, with 3B highest; Table~\ref{tab:noveldock_10k_si} and lifts even 170M above NovoMolGen's $k=3000$ score.

\begin{table}[ht]
\centering
\caption{Novel docking at $k=3000$. Entries are the negated mean top-$5\%$ QuickVina2 affinity in kcal/mol (higher is better); five-target sums are computed before rounding per-target means. ChemLlama values are means over seeds 0--4. NovoMolGen values are from \citet{balaji2026scaling}, who do not report a seed standard deviation. Best ChemLlama result per column in bold. Per-target seed standard deviations are in Table~\ref{tab:noveldock_3k_si}.}
\label{tab:noveldock_3k}
\small
\setlength{\tabcolsep}{4pt}
\begin{tabular}{lcccccc}
\toprule
\textbf{Model} & \textbf{PARP1} & \textbf{FA7} & \textbf{5-HT1B} & \textbf{BRAF} & \textbf{JAK2} & \textbf{Sum} \\
\midrule
ChemLlama-170M & $14.06$ & $10.72$ & $13.37$ & $13.78$ & $12.75$ & $64.65$ \\
ChemLlama-380M & $14.85$ & $11.48$ & $13.40$ & $13.88$ & $13.59$ & $67.19$ \\
ChemLlama-1B & $14.74$ & $11.63$ & $13.20$ & $13.64$ & $\mathbf{13.75}$ & $66.94$ \\
ChemLlama-3B & $\mathbf{14.99}$ & $\mathbf{11.91}$ & $\mathbf{14.18}$ & $\mathbf{14.50}$ & $13.31$ & $\mathbf{68.88}$ \\
\midrule
NovoMolGen-5M & $14.2$ & $10.9$ & $14.0$ & $13.6$ & $13.0$ & $65.8$ \\
NovoMolGen-32M & $14.3$ & $11.0$ & $14.1$ & $13.8$ & $13.1$ & $66.3$ \\
NovoMolGen-1B & $14.3$ & $11.0$ & $14.0$ & $13.8$ & $13.1$ & $66.2$ \\
\bottomrule
\end{tabular}
\end{table}

\FloatBarrier
\subsection{Property prediction}\label{sec:property}

\begin{table}[ht]
\centering
\caption{Downstream property prediction, mean over five seeds for all datasets (Polaris, PXR and BELKA). Best ChemLlama result per row in bold.}
\label{tab:compact_results}
\begin{tabular}{lccccc}
\toprule
\textbf{Metric} & \textbf{170M} & \textbf{380M} & \textbf{1B} & \textbf{3B} & \textbf{External Reference} \\
\midrule
\multicolumn{6}{c}{\textit{Polaris ADME (mean $R^2$ over six endpoints)} \citep{muller2026polaris}} \\
\midrule
$R^2$ & 0.493 & 0.494 & 0.497 & \textbf{0.505} & 0.476 \\
\midrule
\multicolumn{6}{c}{\textit{PXR Induction} \citep{openadmet_github2024}} \\
\midrule
$R^2$ & 0.383 & \textbf{0.414} & 0.411 & 0.396 & 0.598 \\
\midrule
\multicolumn{6}{c}{\textit{BELKA Binding Classification} \citep{shlepov2026belka}} \\
\midrule
Public AP & 0.39627 & \textbf{0.40472} & 0.38762 & 0.39075 & 0.535 \\
Private AP & 0.23687 & \textbf{0.25218} & 0.24619 & 0.23972 & 0.306 \\
\bottomrule
\end{tabular}
\end{table}

\begin{figure}[ht]
  \begin{center}
    \includegraphics[width=\textwidth]{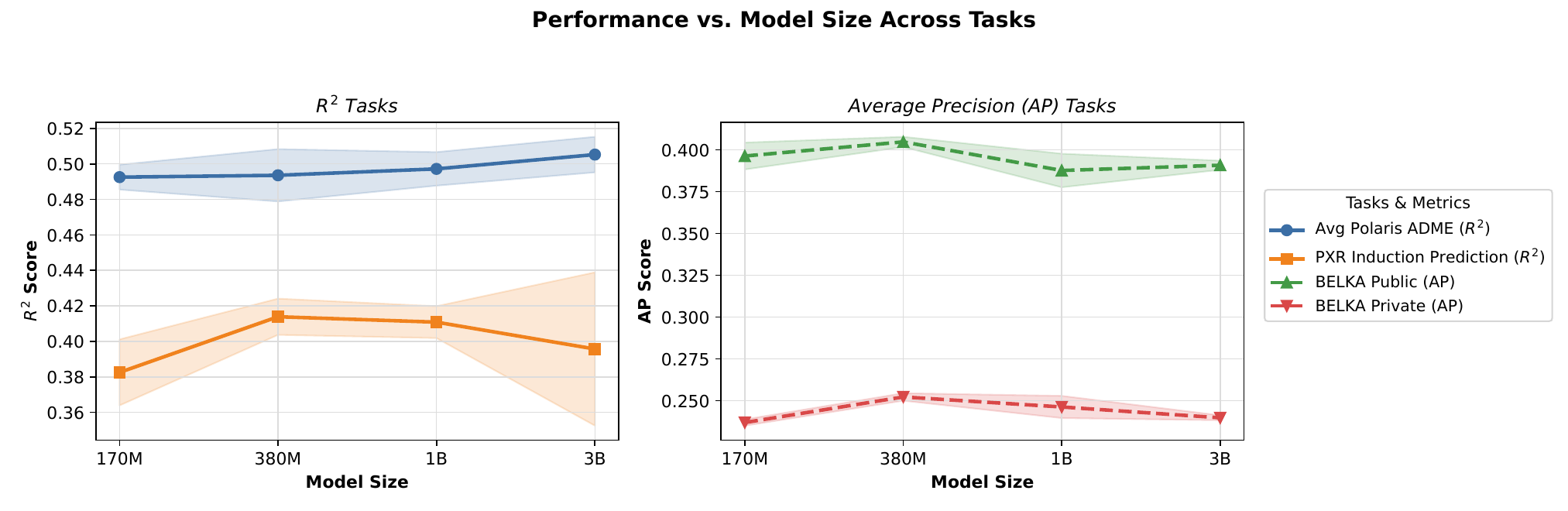}
    \caption{Property-prediction performance versus model size (Polaris ADME and PXR induction $R^2$, BELKA Public and Private AP). Shaded bands denote $\pm 1$ standard deviation across five random seeds.}
    \label{fig:metric_vs_size}
  \end{center}
\end{figure}

\claim{Polaris ADME shows a slight mean rise across heterogeneous endpoints.}
Table~\ref{tab:compact_results} and Figure~\ref{fig:metric_vs_size} summarize fine-tuned property-prediction performance across all three benchmarks. On Polaris ADME, mean $R^2$ across the six endpoints rises modestly from 0.493 at 170M to 0.505 at 3B (a 2.6\% relative gain), with all four sizes exceeding the external reference (0.476). However, individual endpoints do not scale monotonically: HLM rises and plateaus, MDR1-MDCK and RLM peak at mid-scale, hPPB is U-shaped, rPPB peaks at 170M, and solubility is nearly flat (Figure~\ref{fig:pol_adme}). Under the cross-task bootstrap, 3B exceeds 170M and 380M but is not statistically distinguishable from 1B (Appendix~\ref{app:plots} and Figure~\ref{fig:bootstrap_polaris}).

\claim{PXR induction peaks at 380M with elevated variance at 3B.}
On OpenADMET PXR induction, mean $R^2$ increases from 0.383 at 170M to 0.414 at 380M ($+8.2\%$), then dips slightly to 0.411 at 1B and 0.396 at 3B (Table~\ref{tab:compact_results} and Figure~\ref{fig:metric_vs_size}). Seed-to-seed standard deviation expands more than fourfold at 3B (0.043 versus 0.010 at 380M, driven largely by a single low-performing seed), so the apparent decline beyond 380M reflects fine-tuning instability in a data-limited regime rather than a statistically established drop \citep{mckenzie2023inverse, lourie2025scaling, dodge2020fine}. All four SMILES-only models remain below the external reference (0.598), which combines a multi-task graph neural network, hand-engineered chemical descriptors and auxiliary training data.

\claim{BELKA peaks at 380M on both evaluation splits.}
On BELKA binding classification, average precision rises from 170M to 380M ($+2.1\%$ relative on Public AP and $+6.5\%$ on Private AP) before declining at 1B and 3B. Because both the Public and Private leaderboards exhibit the same peak, the non-monotonicity is consistent across evaluation splits rather than specific to one test subset.

Overall, supervised fine-tuning across these three benchmarks does not follow a consistent scaling law: Polaris ADME improves modestly only in the cross-endpoint average, while PXR induction and BELKA both peak at 380M. This contrasts sharply with the steady scaling observed in zero-shot conditional generation (Section~\ref{sec:condgen}).

\section{Discussion}\label{sec:discussion}

\claim{Pretraining-format alignment governs downstream transfer.}
Under a data-matched budget of roughly 30 billion PubChem tokens, ChemLlama pretraining and validation loss decrease monotonically from 170M to 3B parameters, matching standard language-model scaling behavior. Downstream transfer, however, depends sharply on how closely the task matches next-token prediction on tagged property--SMILES strings. Zero-shot conditional generation queries the exact \texttt{[SMILES]} completion template seen during pretraining, so lower next-token loss directly yields tighter property control across single- and multi-property prompts. By contrast, docking-based optimization and supervised property prediction decouple the evaluation metric from next-token likelihood, and neither regime inherits a reliable size ranking.

\claim{Tighter control versus chemical-space exploration.}
Even within conditional generation, lower conditioning error does not imply broader generalization away from the pretraining distribution. On scalar QED and SA prompts, exact copying of PubChemForLM molecules rises steadily with parameter count (reaching roughly one third of valid outputs at 1B--3B), while nearest-neighbour Tanimoto distances of non-copied molecules remain nearly constant across sizes. Inside Mol-E evolutionary search, elite-pool distance from PubChem is likewise dictated by task constraints rather than model capacity: hit-generation and specificity-binding pools rapidly leave the pretraining neighbourhood, whereas lead-optimization pools remain closer due to their seed-similarity constraint, and pool turnover rather than corpus distance tracks hit yield.

\claim{Objective structure and oracle budget in molecular optimization.}
Across the docking benchmarks, scaling behavior reflects how each objective rewards proposals once property constraints are satisfied. Hit generation uses a saturating reward that stops incentivizing stronger binding past the docking cutoff; consequently, scale increases admissible yield up to 380M and saturates there at both budgets. Lead optimization, specificity binding and the novel-docking metric instead continue ranking stronger docking scores (or selectivity margins) inside the admissible region. Under those unbounded objectives, 380M, 1B and 3B all outperform 170M, yet pairwise differences among the three larger sizes are small relative to seed variance, and their ranking changes when the oracle budget expands to $k=10000$ (Figure~\ref{fig:molopt_cross} and Figures~\ref{fig:bootstrap_orig} and~\ref{fig:bootstrap_10k}). On the novel-docking benchmark, Mol-E with ChemLlama-380M, 1B and 3B breaks past NovoMolGen's flat 32M--1B ceiling at $k=3000$, with 3B reaching the highest mean. Breaking past NovoMolGen's plateau at the same budget shows that its flat 32M--1B curve is specific to that model and RL setup. Across all three unbounded docking tasks, expanding the oracle budget to $k=10000$ improves every model size consistently and yields larger gains than scaling parameters past 380M.

\claim{Data-matched capacity scaling and fine-tuning fragility.}
Two factors help explain why 1B and 3B fail to dominate downstream prediction and search. First, this study evaluates \emph{data-matched} scaling under a fixed budget of roughly 30 billion tokens rather than compute-optimal scaling. Under this budget, 170M and 380M see 81--186 tokens per parameter, whereas 3B sees roughly 9.2 tokens per parameter. Larger checkpoints may therefore remain under-trained for broad representation transfer despite achieving lower validation loss. Second, supervised fine-tuning of billion-parameter decoders is sensitive to data scale and hyperparameter optimization. On PXR (4,140 training compounds), 3B exhibits fourfold higher seed variance than 380M, pointing to optimization instability rather than a true 380M optimum \citep{dodge2020fine}. On BELKA, hyperparameters were tuned over 20 trials on a 10\% subset and transferred to the full 98.4M-molecule dataset, which may under-tune larger models despite per-size search. By contrast, on Polaris ADME, 98.44\% of the 3,516 compounds appear in PubChem (2,767 of 2,812 training and 694 of 704 test molecules, with 45 training and 10 test compounds absent). For comparison, 95.83\% of PXR compounds appear in PubChem, whereas less than 0.9\% of BELKA compounds do.

\claim{Scope and limitations.}
These experiments vary parameter count $N$ and, in docking, unique-molecule oracle budget $k$ while holding the pretraining corpus, token budget, tokenizer and Mol-E hyperparameters fixed. Several practical boundaries apply: docking evaluations use QuickVina2 at exhaustiveness~1, which introduces pose-scoring noise relative to higher-exhaustiveness docking or physics-based free-energy methods; conditional generation uses a single decoding seed and fixed sampling settings without ablating \texttt{[SIMILAR]} tag placement; and cross-task bootstrap comparisons treat task $\times$ seed cells as resampling units within each benchmark family. Accordingly, our conclusions characterize data-matched parameter scaling of SMILES decoders under realistic computational budgets rather than establishing a universal scaling law across all corpora, tokenizers or docking oracles.

\section{Conclusions}\label{sec:conclusion}

Four ChemLlama models (170M to 3B parameters), pretrained from scratch under a data-matched budget of roughly 30 billion PubChem tokens, achieve monotonic reductions in pretraining and validation loss. That improvement transfers reliably to zero-shot property-conditioned generation, only partially and inconsistently to docking-based molecular optimization, and unreliably to supervised fine-tuning on Polaris ADME, PXR induction and BELKA. In docking optimization, expanding the oracle budget consistently improves all four sizes on lead optimization, specificity binding and novel docking, whereas scaling parameters past 380M yields no consistent gain. For cheminformatics practitioners operating under fixed pretraining data and realistic downstream budgets, scaling chemical language model parameter count alone is not a dependable lever for improving molecular design or property prediction.

\section*{Acknowledgements}

This research was supported by the Higher Education and Science Committee of MESCS RA (Research project No. 24FP-1A058).
H.K.\ and T.F.\ designed the ChemLlama size sweep, pretraining corpus and architecture.
G.S.\ designed the conditional-generation and molecular-optimization evaluations.
A.S.\ designed and performed the property-prediction experiments.
T.F.\ implemented the Llama training code.
G.S.\ pretrained the four ChemLlama checkpoints and performed the conditional-generation, molecular optimization and PubChem nearest-neighbour experiments.
G.S.\ wrote the manuscript except the property-prediction sections, which were written by A.S.
H.K.\ supervised the project, acquired funding and revised the manuscript.
All authors approved the final manuscript.
The authors declare no competing financial interest.
Correspondence: gor@yerevann.com.

\section*{Data Availability}

The pretraining molecules are the PubChemForLM corpus released with Chemlactica \citep{guevorguian2024}. ChemLlama checkpoints used in this work are available on Hugging Face as \path{yerevann/ChemLlama-{170M,380M,1B,3B}}. Source code is available \citep{molscalingcode}. Polaris ADME, OpenADMET PXR and BELKA evaluation data are public benchmarks cited in the text.

\clearpage
\FloatBarrier
\printbibliography[title={References}]

\clearpage
\appendix
\titleformat{\section}{\large\bfseries}{Appendix~\thesection}{0.7em}{}
\counterwithin{figure}{section}
\counterwithin{table}{section}
\renewcommand{\theHfigure}{\thesection.\arabic{figure}}
\renewcommand{\theHtable}{\thesection.\arabic{table}}
\renewcommand{\theHsubfigure}{\thesection.\arabic{figure}.\arabic{subfigure}}

\section{Additional Pretraining Details}\label{app:pretrain}

\paragraph{Tagged-string construction.}
The Llama-3 tokenizer uses bracket tags such as \texttt{{[}SMILES{]}}\ldots\texttt{{[}/SMILES{]}} rather than Chemlactica's \texttt{{[}START\_SMILES{]}} form. Two construction choices differ from Chemlactica. First, Chemlactica places SMILES first with probability $1/2$ and otherwise shuffles it with the remaining tags. ChemLlama shuffles \emph{all} tags, including SMILES, so the molecule can appear anywhere and is never pinned to the start of the document. Second, Chemlactica writes every numeric property as the exact PubChem or RDKit scalar, e.g.\ \texttt{{[}QED{]}0.72{[}/QED{]}}. ChemLlama, independently for each numeric tag that appears \emph{before} SMILES, replaces that scalar by a closed interval containing the true value with probability $1/2$, e.g.\ \texttt{{[}QED{]}{[}0.41,0.88{]}{[}/QED{]}} and keeps the scalar otherwise. Tags after SMILES stay exact, so the property-prediction order is unchanged. Interval endpoints are drawn uniformly between a property-specific bound and the true value (floats to two decimals and integers as integers). Similarity scores on neighbour molecules are ranged in the same way. Ranging only before SMILES teaches range-conditioned generation, which PMO-Dock later uses as ranged QED/SA constraints, without turning property prediction into an interval-filling task.

\begin{figure}[ht]
  \begin{center}
    \includegraphics[width=0.55\textwidth]{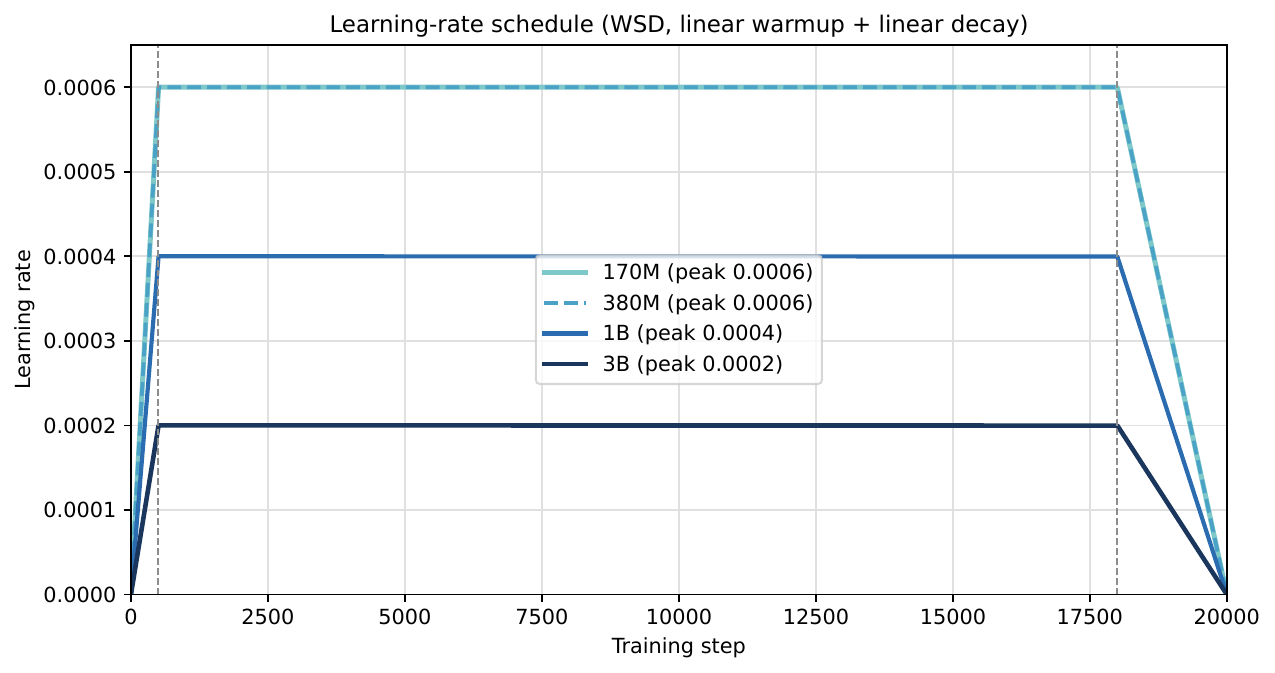}
    \caption{Warmup--stable--decay learning-rate schedules.}
    \label{fig:chemllama_lr}
  \end{center}
\end{figure}

Figure~\ref{fig:chemllama_lr} shows the warmup--stable--decay learning-rate schedules corresponding to Table~\ref{tab:pretrain}. Peak LR is $6\times 10^{-4}$ at 170M and 380M, $4\times 10^{-4}$ at 1B and $2\times 10^{-4}$ at 3B. Architecture widths and the matched token budget are in Table~\ref{tab:pretrain}. Training is FP32 AdamW with gradient clipping at $1.0$, sequence length $2048$, seed $42$ and validation every $2{,}000$ steps. Rotary embeddings use default (unscaled) RoPE with $\theta=10{,}000$. Input and output embeddings are tied.

\section{Downstream Property Prediction: Models, Datasets and Optimization}\label{app:prop_pred}

\paragraph{Hardware and Distributed Training.}
Training used NVIDIA H100 Tensor Core GPUs. Hyperparameter optimization and final training for the Polaris ADME and OpenADMET PXR benchmarks were performed on a single H100 GPU. For the 98.4M-sample BELKA combinatorial dataset, training was distributed across eight H100 GPUs using bfloat16 mixed precision, PyTorch Scaled Dot-Product Attention (SDPA) and gradient accumulation to manage memory throughput.

\subsection{Bayesian Hyperparameter Search Strategy and Search Spaces}\label{app:grid_strategy}
Hyperparameters were selected with a Bayesian sweep for each dataset. The search ran for 100 trials on the Polaris ADME and OpenADMET PXR datasets (10 epochs per trial) and 20 trials of 1 epoch on a 10\% subset ($\sim$9.84M molecules) of the 98.4M-example BELKA training set.

The search space is summarized in Table~\ref{tab:search_space}:
\begin{itemize}
    \item \textbf{Differential Learning Rates:} To stabilize fine-tuning, models used separate learning rates for different parameter groups. The \textit{head learning rate} controls updates to the task-specific multi-layer perceptron (MLP) and final projection layer, while the \textit{backbone learning rate} controls updates to the pretrained transformer backbone.
    \item \textbf{Regularization and MLP Capacity:} $L_2$ weight decay was searched over a discrete set from 0.001 to 0.25 to prevent overfitting on low-data regimes. The MLP hidden dimension ($\{256, 512, 1024\}$) determined the capacity of the two feed-forward layers attached on top of the pooled backbone representations.
    \item \textbf{Sequence Pooling Mechanisms:} Three pooling mechanisms were evaluated to compress variable-length token sequences into fixed-dimensional vectors:
    \begin{enumerate}
        \item \textit{Mean Pooling:} Computes the average of hidden state representations across all valid tokens in the SMILES sequence.
        \item \textit{Last-Token Pooling:} Uses the hidden state of the final sequence delimiter token (\texttt{{[}/SMILES{]}}), which in an autoregressive decoder captures full causal context across the preceding molecular tokens.
        \item \textit{Attention Pooling:} Applies a parameterized multi-head attention pooling query to compute a weighted combination of sequence token representations.
    \end{enumerate}
    \item \textbf{Depth-Proportional Layer Unfreezing:} The number of unfrozen transformer layers was scaled proportionally to the depth $L$ of each architecture.
    \item \textbf{Focal Loss Parameter ($\gamma$):} For the BELKA classification challenge, the focal loss modulation parameter $\gamma \in \{0, 2\}$ was included in the sweep to address extreme label sparsity and class imbalance ($<$0.5\% positive binding).
\end{itemize}

Table~\ref{tab:grid_runtimes} reports the total computational time required to complete the hyperparameter search for each dataset and model size.

\begin{table}[ht]
\centering
\caption{Cumulative wall-clock time for the complete Bayesian hyperparameter search.}
\label{tab:grid_runtimes}
\small
\begin{tabular}{lcccc}
\toprule
\textbf{Dataset} & \textbf{170M} & \textbf{380M} & \textbf{1B} & \textbf{3B} \\
\midrule
Polaris ADME & 2h 1m & 4h 1m & 11h 30m & 40h 34m \\
PXR Induction & 2h 35m & 5h 20m & 15h 57m & 61h 48m \\
BELKA & 3h 27m & 6h 24m & 9h 12m & 15h 52m \\
\bottomrule
\end{tabular}
\end{table}

\subsection{Downstream Benchmark Datasets and Curation Protocols}\label{app:datasets_curation}
Downstream datasets, task formulations and split sample sizes are summarized in Table~\ref{tab:dataset_summary}. Curation and split protocols were:

\paragraph{PXR Induction Challenge.}
The Pregnane X Receptor (PXR) induction benchmark is a late-stage lead optimization challenge comprising 4,140 training and 513 unblinded test molecules \citep{pxr2024}. It is formulated as a single-task continuous regression problem, with the objective of predicting ligand-induced agonist activation ($p\text{EC}_{50}$) of the human Pregnane X Receptor. Several curation protocols were applied following challenge recommendations:
\begin{itemize}
    \item \textit{Electrophile Filtering:} Reactive electrophiles (specifically acrylamides, acrylates and aliphatic/aromatic aldehydes) were filtered to eliminate assay artifacts and false positives.
    \item \textit{Tautomer Standardization:} SMILES strings were canonicalized and standardized using RDKit's \texttt{Tautomer\-Enumerator}, resolving enol forms to keto forms.
    \item \textit{Sample Weighting:} Sample weights were computed and applied to the training loss function to balance active and inactive measurement distributions.
    \item \textit{Butina Clustering Split and Evaluation Protocol:} We split the 4,140 training molecules into a 90/10 train/validation split using Butina clustering with a Tanimoto distance threshold of 0.4 on Morgan fingerprints. In the hyperparameter search, this 10\% validation split was used to select the best hyperparameters across 100 trials. For the final five-seed evaluation, models were trained for 10 epochs on the 90\% training split, saving the checkpoint with the lowest validation error on the 10\% holdout, and evaluated on the 513 unblinded test molecules.
\end{itemize}

\paragraph{Polaris ADME Multi-Task Benchmark.}
The Polaris ADME benchmark (\texttt{polaris/adme-fang-r-1}) is a multi-task regression benchmark covering six experimental ADME endpoints: Human Liver Microsomal Clearance (HLM), Rat Liver Microsomal Clearance (RLM), MDR1-MDCK Efflux Ratio, Aqueous Solubility, Human Plasma Protein Binding (hPPB) and Rat Plasma Protein Binding (rPPB). It contains 2,812 training compounds and 704 blinded test molecules \citep{polaris2024, fang2023adme}, with per-endpoint training counts listed in Table~\ref{tab:polaris_endpoint_samples}.

To handle sparse and continuous multi-task labels during hyperparameter optimization, a stratified 80/20 train/validation split was used:
\begin{itemize}
    \item Each continuous measurement was discretized into a categorical label based on its task-specific median value (\textit{High}, \textit{Low} or \textit{Missing}).
    \item Discretized task labels were concatenated into a composite 6-task profile vector for each compound.
    \item Molecules were partitioned into five stratified folds by iteratively assigning each compound profile to minimize distributional variance across folds, preventing task-specific distribution shifts.
    \item In the hyperparameter sweep, one of these folds (20\%) was held out as a fixed validation set across all 100 trials, while the remaining four folds (80\%) were used for training.
\end{itemize}
For the final five-seed evaluation, models were trained on the full set of 2,812 training compounds for 10 epochs without a validation split, saving the checkpoint with the lowest training loss. Final predictions were evaluated on the 704 blinded test molecules from the benchmark.

\paragraph{BELKA Combinatorial Binding Classification.}
The BELKA dataset \citep{belka2024} is a large-scale binary classification benchmark derived from DNA-encoded chemical library (DEL) screening. The objective is to predict binding interactions between small molecules and three distinct protein targets: BRD4, Human Serum Albumin (HSA) and Soluble Epoxide Hydrolase (sEH). The dataset features extreme class imbalance, with active binding instances accounting for less than 0.5\% of the total measurements among 98,415,610 training compounds and 1,674,896 test compounds.

To handle both hyperparameter tuning and final evaluation on this scale:
\begin{itemize}
    \item \textit{Hyperparameter Search Split:} We extracted a representative 10\% subset using deterministic MD5 hashing of molecular SMILES strings. Sweep trials were evaluated on a 97/3 combinatorial building block validation split \citep{shlepov2026belka} over 20 trials of 1 epoch each.
    \item \textit{Final Evaluation Protocol:} For the final five-seed evaluation, models were trained for 1 epoch on the full 98.4M training dataset without internal validation splits.
\end{itemize}

\subsection{Optimal Hyperparameter Configurations and Selection Criteria}\label{app:optimal_hparams}
The optimal hyperparameter configurations were selected from the Bayesian sweep trials based on dataset-specific validation objectives:
\begin{itemize}
    \item \textbf{Polaris ADME:} Configurations were selected by minimizing multi-task validation loss (masked mean squared error) and maximizing average $R^2$ on the stratified validation holdout (Table~\ref{tab:polaris_hparams}).
    \item \textbf{PXR Induction:} Configurations were selected by minimizing validation Mean Absolute Error (MAE) and maximizing validation $R^2$ on the held-out Butina cluster validation set (Table~\ref{tab:pxr_hparams}).
    \item \textbf{BELKA Classification:} Configurations were selected by maximizing multi-target validation Mean Average Precision (mAP) on the held-out building block validation subset (Table~\ref{tab:belka_hparams}).
\end{itemize}

\begin{table}[ht]
\centering
\caption{Optimal Hyperparameter Configurations on Polaris ADME Multi-Task Benchmark.}
\label{tab:polaris_hparams}
\scriptsize
\begin{tabular}{lcccc}
\toprule
\textbf{Parameter} & \textbf{170M} & \textbf{380M} & \textbf{1B} & \textbf{3B} \\
\midrule
Backbone LR & $1.58\times 10^{-5}$ & $3.55\times 10^{-5}$ & $1.54\times 10^{-5}$ & $9.78\times 10^{-6}$ \\
Head LR & $3.14\times 10^{-5}$ & $6.46\times 10^{-3}$ & $4.65\times 10^{-4}$ & $4.57\times 10^{-5}$ \\
Batch Size & 16 & 16 & 16 & 32 \\
MLP Hidden Size & 256 & 512 & 512 & 512 \\
Unfrozen Layers & 8 & 16 & 16 & 24 \\
Pooling Strategy & last token & last token & last token & last token \\
Weight Decay & 0.001 & 0.20 & 0.15 & 0.25 \\
\bottomrule
\end{tabular}
\end{table}

\begin{table}[ht]
\centering
\caption{Optimal Hyperparameter Configurations on PXR Induction Challenge.}
\label{tab:pxr_hparams}
\scriptsize
\begin{tabular}{lcccc}
\toprule
\textbf{Parameter} & \textbf{170M} & \textbf{380M} & \textbf{1B} & \textbf{3B} \\
\midrule
Backbone LR & $6.86\times 10^{-6}$ & $2.61\times 10^{-5}$ & $2.56\times 10^{-5}$ & $6.22\times 10^{-6}$ \\
Head LR & $5.19\times 10^{-5}$ & $1.20\times 10^{-4}$ & $8.97\times 10^{-4}$ & $9.95\times 10^{-5}$ \\
Batch Size & 16 & 64 & 64 & 64 \\
MLP Hidden Size & 256 & 512 & 256 & 256 \\
Unfrozen Layers & 8 & 16 & 12 & 24 \\
Pooling Strategy & attention & last token & last token & attention \\
Weight Decay & 0.05 & 0.15 & 0.15 & 0.15 \\
\bottomrule
\end{tabular}
\end{table}

\begin{table}[ht]
\centering
\caption{Optimal Hyperparameter Configurations on BELKA.}
\label{tab:belka_hparams}
\scriptsize
\begin{tabular}{lcccc}
\toprule
\textbf{Parameter} & \textbf{170M} & \textbf{380M} & \textbf{1B} & \textbf{3B} \\
\midrule
Backbone LR & $4.28\times 10^{-4}$ & $4.38\times 10^{-4}$ & $5.46\times 10^{-4}$ & $1.27\times 10^{-4}$ \\
Head LR & $1.71\times 10^{-4}$ & $4.13\times 10^{-3}$ & $1.66\times 10^{-4}$ & $1.38\times 10^{-3}$ \\
Batch Size & 128 & 128 & 128 & 128 \\
MLP Hidden Size & 1024 & 1024 & 1024 & 1024 \\
Unfrozen Layers & 8 & 16 & 8 & 16 \\
Pooling Strategy & last token & last token & attention & attention \\
Weight Decay & 0.20 & 0.20 & 0.001 & 0.05 \\
Focal Loss $\gamma$ & 2 & 2 & 2 & 2 \\
\bottomrule
\end{tabular}
\end{table}
Table~\ref{tab:individual_runtimes} reports the wall-clock time required for a single training run using the final optimal hyperparameter configuration.

\begin{table}[ht]
\centering
\caption{Wall-clock runtime for a single evaluation using the optimal hyperparameter configuration.}
\label{tab:individual_runtimes}
\small
\begin{tabular}{lcccc}
\toprule
\textbf{Dataset} & \textbf{170M} & \textbf{380M} & \textbf{1B} & \textbf{3B} \\
\midrule
Polaris ADME & 1m 29s & 2m 54s & 8m 24s & 25m 12s \\
PXR Induction & 1m 49s & 3m 11s & 8m 44s & 33m 44s \\
BELKA & 17m 8s & 21m 57s & 27m 34s & 1h 3m 11s \\
\bottomrule
\end{tabular}
\end{table}

\section{Conditional Generation Details}\label{app:condgen}

\paragraph{Prompt construction.}
Three descriptors appear as pretraining tags: QED on $[0,1]$ \citep{bickerton2012}, SA on roughly $[1,10]$ \citep{ertl2009} (prompt tag \texttt{[SAS]}) and Tanimoto similarity to a reference molecule \citep{rogers2010}. A prompt is a sequence of property tags followed by \texttt{{[}SMILES{]}}, after which the model decodes until \texttt{{[}/SMILES{]}}. Table~\ref{tab:condgen_prompts} lists the nine task templates. When both numeric tags are present we compare \textbf{QED-first} and \textbf{SA-first} orderings, with \texttt{[SIMILAR]} held last. QED and SA targets are taken from one ZINC-250K molecule \citep{irwin2012, gomezbombarelli2018} so the pair is chemically attainable. Independently drawn uniforms would mix instruction-following failures with empty chemical regions.

Similarity uses the same attainability rule. A pool of about 7500 ZINC molecules is built by MaxMin-picking 2500 diverse fingerprints from 20{,}000 candidates and adding each molecule's two nearest neighbours in that candidate set. Pairwise Tanimoto similarities on the pool span far and close pairs. For each prompt, $u\sim\mathrm{Uniform}[0,1]$ selects the closest unused pair (neither molecule used yet). A coin flip assigns one molecule as the reference $r$ and the other as the QED/SA witness. The prompt writes that pair's true Tanimoto $z$. In multi-property templates the witness supplies $(x,y)$, so $(x,y,z)$ is jointly realized. The 1000 references and 1000 witnesses are all distinct. Tag order was randomized during pretraining, so neither ordering is privileged a priori.

\begin{table}[ht]
\centering
\caption{Prompt templates for the nine conditional generation tasks. Here $x$ and $y$ are the QED and SA values of a witness molecule, $r$ is a reference SMILES and $z$ is the Tanimoto similarity of the attainable pair $(r,w)$.}
\label{tab:condgen_prompts}
\footnotesize
\begin{tabular}{llp{0.52\textwidth}}
\toprule
\textbf{Arity} & \textbf{Tag order} & \textbf{Prompt} \\
\midrule
Single & -- & \texttt{[QED]}$x$\texttt{[/QED][SMILES]} \\
Single & -- & \texttt{[SAS]}$y$\texttt{[/SAS][SMILES]} \\
Single & -- & \texttt{[SIMILAR]}$r$~$z$\texttt{[/SIMILAR][SMILES]} \\
\midrule
Double & QED-first & \texttt{[QED]}$x$\texttt{[/QED][SAS]}$y$\texttt{[/SAS][SMILES]} \\
Double & SA-first & \texttt{[SAS]}$y$\texttt{[/SAS][QED]}$x$\texttt{[/QED][SMILES]} \\
Double & -- & \texttt{[QED]}$x$\texttt{[/QED][SIMILAR]}$r$~$z$\texttt{[/SIMILAR][SMILES]} \\
Double & -- & \texttt{[SAS]}$y$\texttt{[/SAS][SIMILAR]}$r$~$z$\texttt{[/SIMILAR][SMILES]} \\
\midrule
Triple & QED-first & \texttt{[QED]}$x$\texttt{[/QED][SAS]}$y$\texttt{[/SAS][SIMILAR]}$r$~$z$\texttt{[/SIMILAR][SMILES]} \\
Triple & SA-first & \texttt{[SAS]}$y$\texttt{[/SAS][QED]}$x$\texttt{[/QED][SIMILAR]}$r$~$z$\texttt{[/SIMILAR][SMILES]} \\
\bottomrule
\end{tabular}
\end{table}

\paragraph{Metric, sampling and decoding.}
A trial is one prompt and one sampled completion. Conditioning error is the absolute difference between the number written into the prompt and the descriptor computed from the generated molecule. Table~\ref{tab:condgen_mae} reports the mean over valid trials with the standard error as a subscript, while Tables~\ref{tab:condgen_mae_sim} and~\ref{tab:condgen_mae_swap} report mean $\pm$ standard error ($s/\sqrt{n}$ over valid prompts). A trial is valid if a SMILES span can be extracted, RDKit \citep{rdkit} parses it and every prompted descriptor can be computed. For joint QED$+$SA control we report $E_{Q+S}=\mathrm{MAE}_{\mathrm{QED}}+\tfrac{1}{5}\mathrm{MAE}_{\mathrm{SA}}$, a weighted sum that puts the two ranges on a comparable scale. A single global seed with per-task offsets governs target sampling. Each SA-first task reuses the offsets of its QED-first counterpart, so the two orderings see identical targets. Generation uses multinomial sampling with \texttt{temperature} 1.0, a repetition penalty of 1.01 and at most 500 new tokens, in single precision on one GPU. Numeric targets are written into the prompt rounded to two decimal places, while scoring compares against the stored full-precision targets. Extraction takes the span delimited by \texttt{[SMILES]} and \texttt{[/SMILES]}. For similarity prompts an unterminated span stopped at the next tag opening is also accepted.

\begin{figure}[ht]
\begin{center}
    \includegraphics[width=0.82\textwidth]{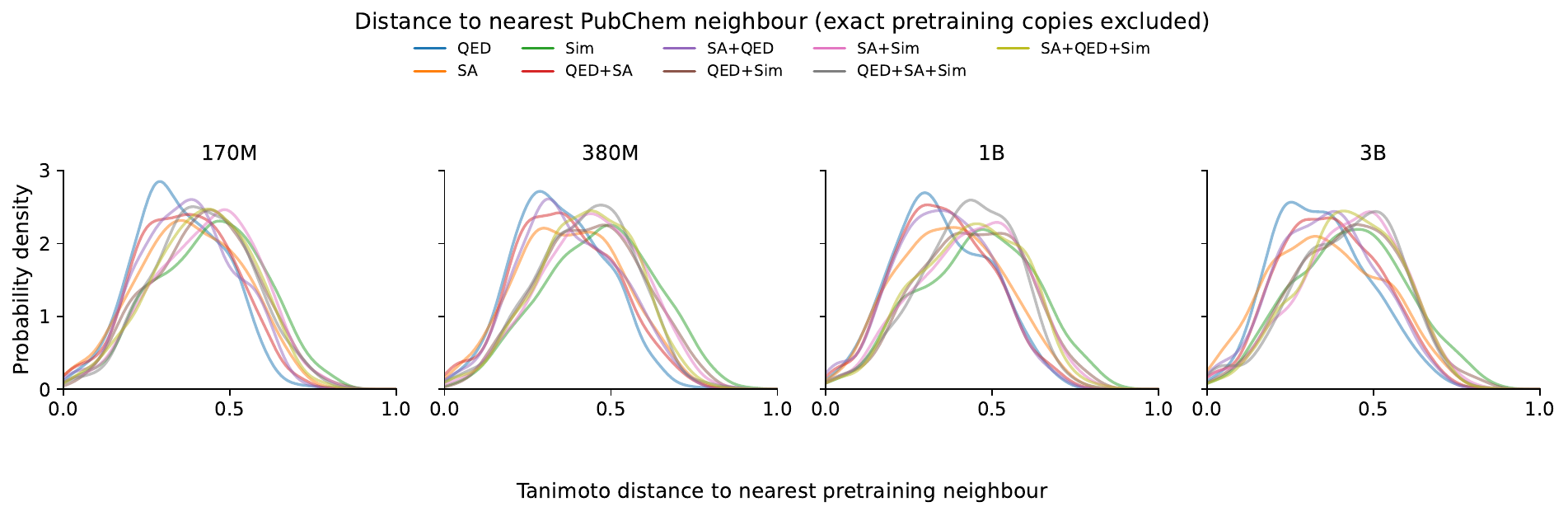}
    \caption{Kernel density estimates of Tanimoto distance (Morgan radius 2, 2048 bits) from each valid generated molecule to its nearest pretraining neighbour, excluding exact SMILES copies. One panel per model size. Each curve integrates to 1. Height is probability density, not the fraction of molecules at that distance.}
    \label{fig:condgen_nn}
  \end{center}
\end{figure}

\begin{figure}[ht]
\begin{center}
    \includegraphics[width=0.82\textwidth]{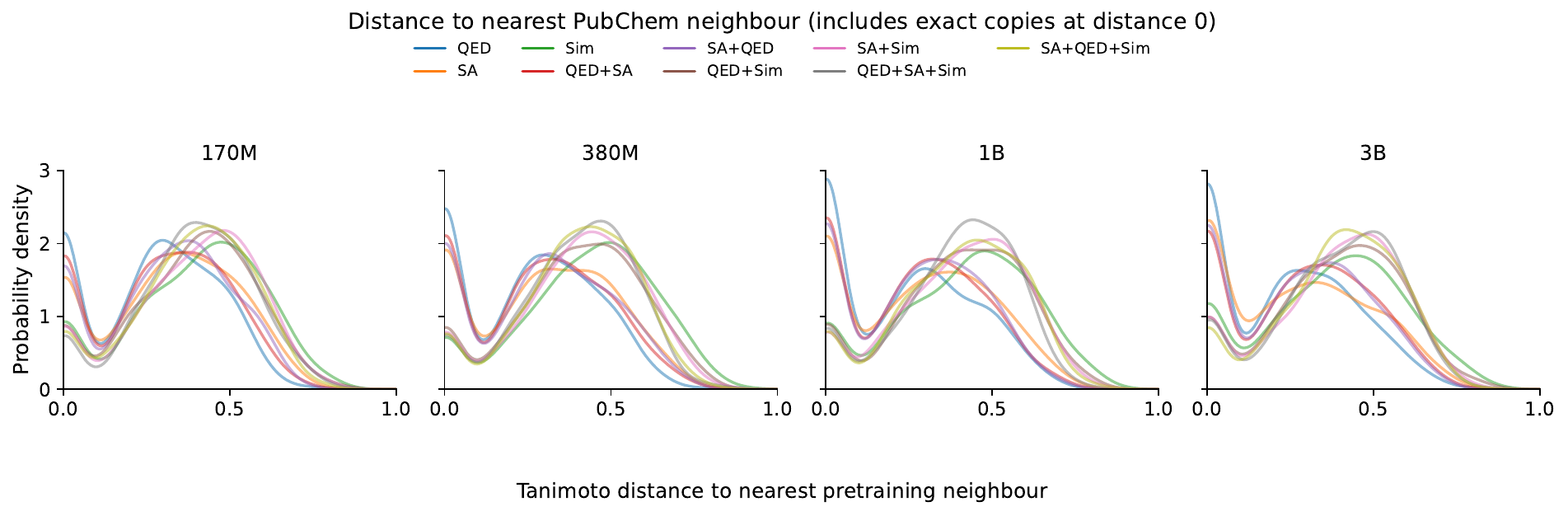}
    \caption{Kernel density estimates of Tanimoto distance to the nearest pretraining neighbour, including exact SMILES copies at distance 0. Each curve integrates to 1. The spike at the origin is copy mass, smeared by the kernel, so its height is not the copy rate. One panel per model size.}
    \label{fig:condgen_nn_all}
  \end{center}
\end{figure}

\paragraph{Exact copies and nearest-neighbour distance.}
A valid generated molecule is an exact copy if the extracted SMILES or its RDKit-canonical form is among the 94.9 million unique strings in the PubChemForLM corpus. Exact-copy rates are reported in Figure~\ref{fig:condgen_validity_copy}. For molecules that are not copies we report the Tanimoto distance (Morgan radius 2, 2048 bits) to the nearest pretraining neighbour, queried with USearch HNSW \citep{vardanian2023usearch}. Figures~\ref{fig:condgen_nn} and~\ref{fig:condgen_nn_all} show kernel density estimates of that distance with copies removed and with copies kept at distance 0.

\paragraph{Limitations.}
These runs use one decoding seed and 1000 prompts per task. Conditioning errors are computed on valid molecules only. The reported $\pm$ values and error bars are the standard error of the MAE over those valid prompts, not over independent training or decoding seeds. Decoding was not swept, so the reported errors characterize this single configuration. The position of the \texttt{[SIMILAR]} tag was not ablated. It is held last whenever similarity is present. Extreme similarities near 1 appear only when analog pairs remain unused in the ZINC pool.

\begin{figure}[ht]
\centering
\includegraphics[width=0.82\textwidth]{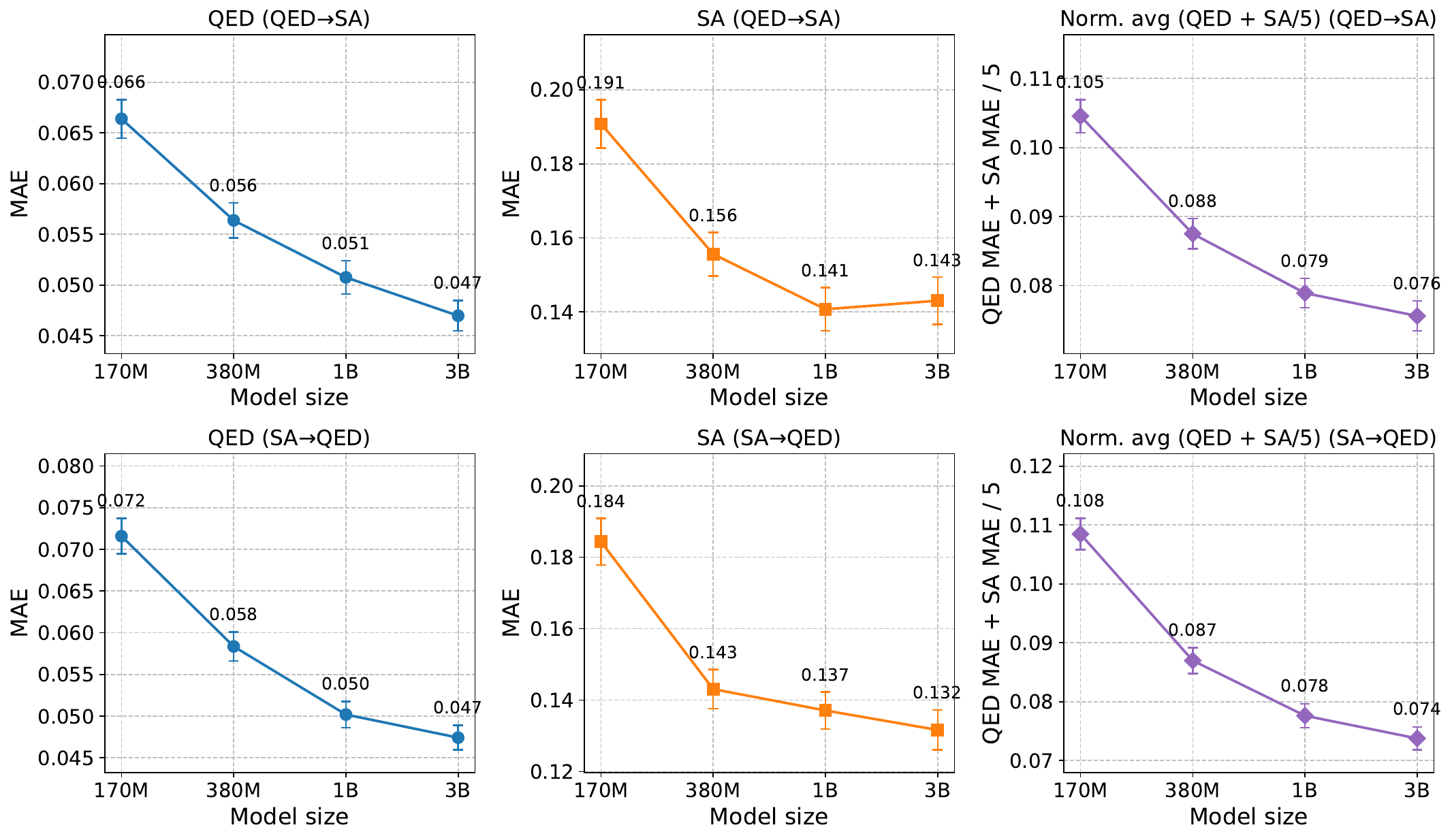}
\caption{Conditioning error versus model size under two-property QED$+$SA prompts. Top row is QED-first; bottom row is SA-first. The right column shows the scale-adjusted sum $E_{Q+S}=\mathrm{MAE}_{\mathrm{QED}}+\tfrac{1}{5}\mathrm{MAE}_{\mathrm{SA}}$ (labeled ``Norm.\ avg (QED + SA/5)'' in the panel header). Error bars are the standard error of the MAE over valid prompts.}
\label{fig:cond_double}
\end{figure}

\begin{figure}[ht]
\centering
\includegraphics[width=0.82\textwidth]{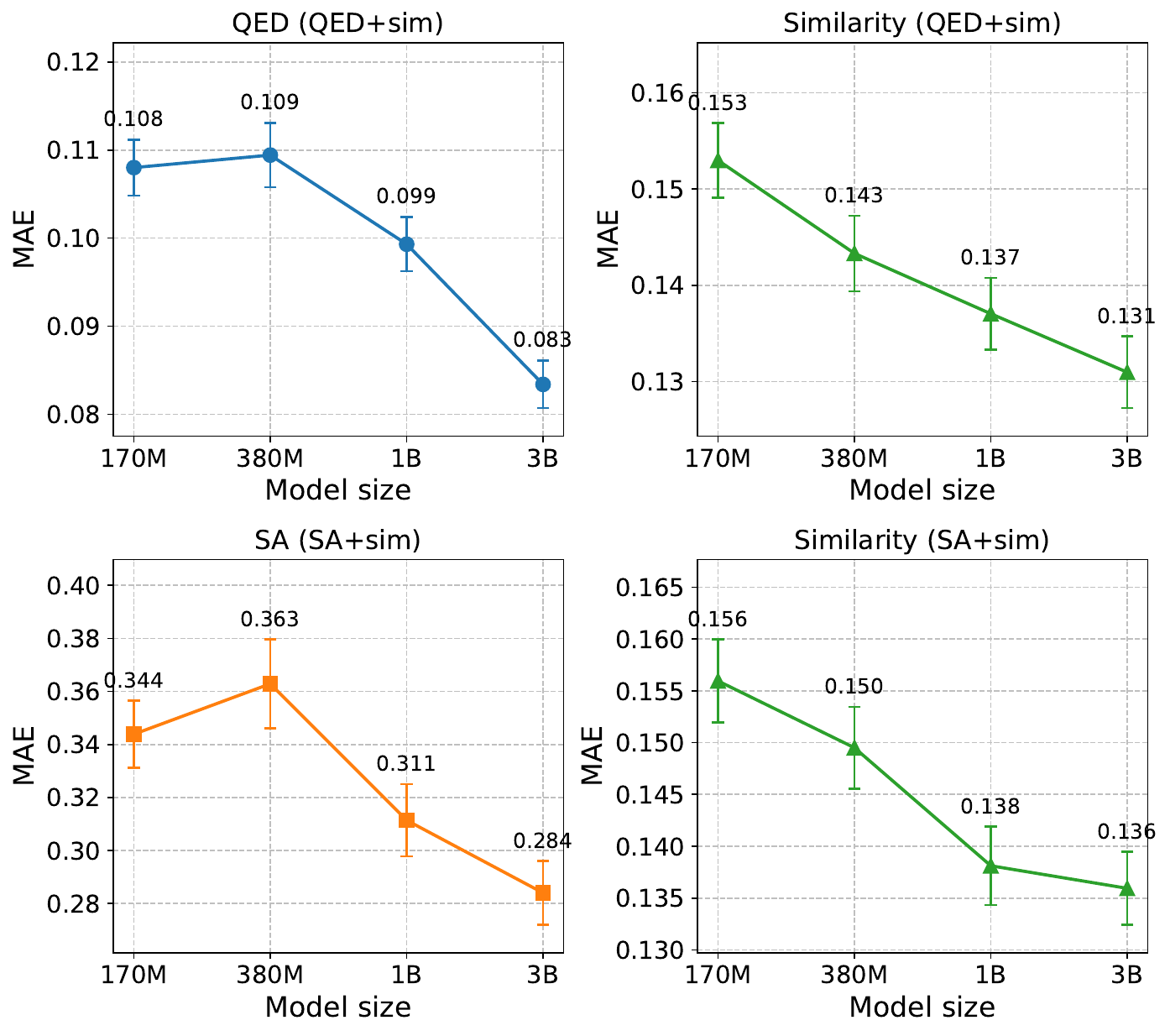}
\caption{Conditioning error versus model size under QED$+$similarity and SA$+$similarity prompts. Error bars are the standard error of the MAE over valid prompts.}
\label{fig:cond_double_sim}
\end{figure}

\begin{figure}[ht]
\centering
\includegraphics[width=0.82\textwidth]{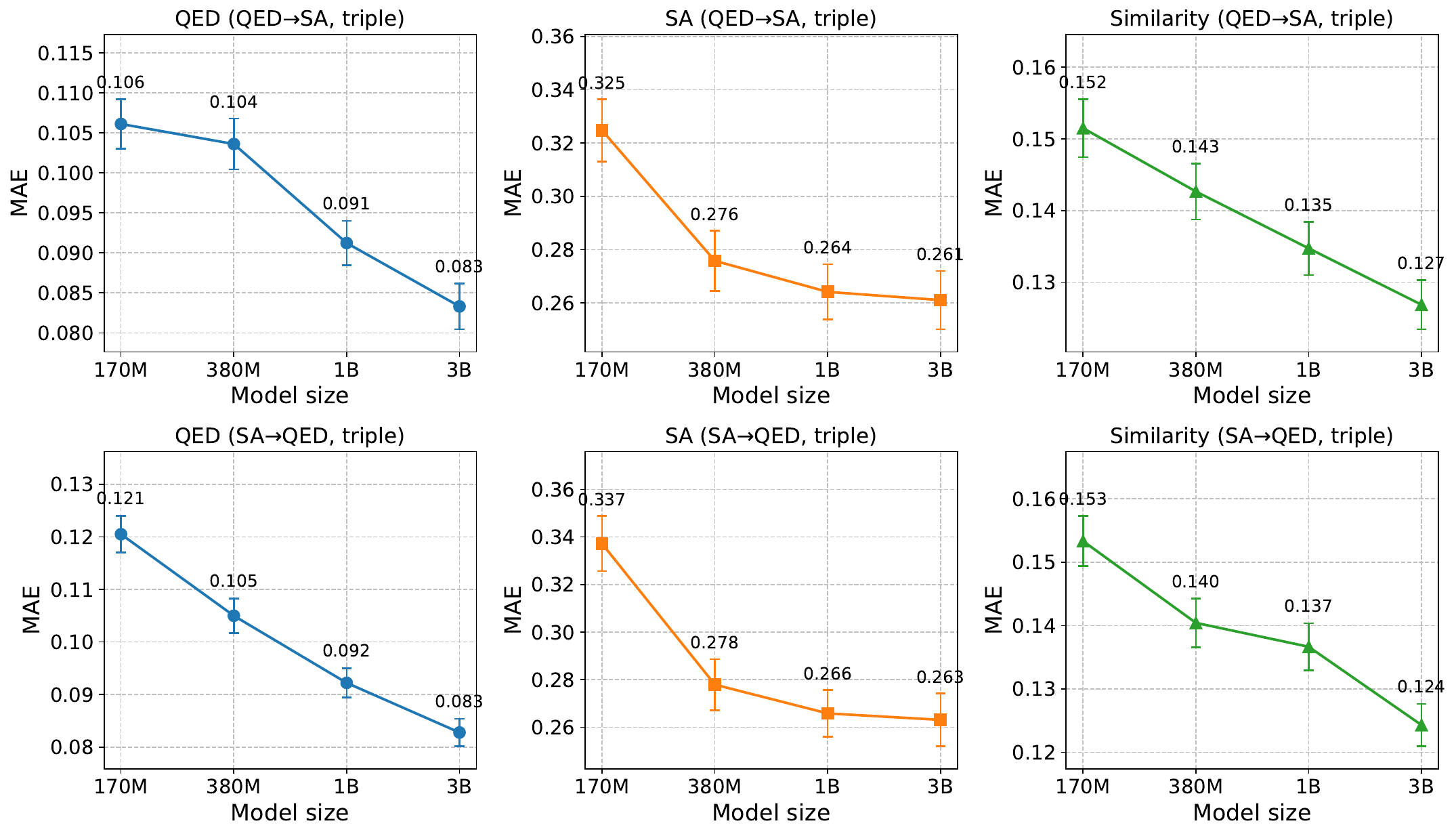}
\caption{Conditioning error versus model size under three-property prompts. Top row is QED-first. Bottom row is SA-first. The \texttt{{[}SIMILAR{]}} tag is held last in both orderings. Error bars are the standard error of the MAE over valid prompts.}
\label{fig:cond_triple}
\end{figure}

\paragraph{Two- and three-property scaling curves.}
Figures~\ref{fig:cond_double},~\ref{fig:cond_double_sim} and~\ref{fig:cond_triple} plot two- and three-property MAE versus model size, including both tag orders and similarity error. The main-text table reports QED-first columns for QED and SA-first columns for SA.

\paragraph{Similarity MAE and swapped tag orders.}
Table~\ref{tab:condgen_mae_sim} is the similarity counterpart of the main-text QED/SA table. Table~\ref{tab:condgen_mae_swap} reports the QED and SA columns that use the opposite tag order from that table.

\begin{table}[ht]
\centering
\caption{Similarity conditioning error (MAE, lower is better) $\pm$ standard error over valid prompts. Best mean per column in bold.}
\label{tab:condgen_mae_sim}
\small
\setlength{\tabcolsep}{4pt}
\begin{tabular}{lccccc}
\toprule
\textbf{Model} & Alone & $+$QED & $+$SA & Triple QED-first & Triple SA-first \\
\midrule
170M & 0.160 $\pm$ 0.004 & 0.153 $\pm$ 0.004 & 0.156 $\pm$ 0.004 & 0.152 $\pm$ 0.004 & 0.153 $\pm$ 0.004 \\
380M & 0.153 $\pm$ 0.004 & 0.143 $\pm$ 0.004 & 0.150 $\pm$ 0.004 & 0.143 $\pm$ 0.004 & 0.140 $\pm$ 0.004 \\
1B & 0.139 $\pm$ 0.004 & 0.137 $\pm$ 0.004 & 0.138 $\pm$ 0.004 & 0.135 $\pm$ 0.004 & 0.137 $\pm$ 0.004 \\
3B & \textbf{0.126} $\pm$ 0.004 & \textbf{0.131} $\pm$ 0.004 & \textbf{0.136} $\pm$ 0.004 & \textbf{0.127} $\pm$ 0.003 & \textbf{0.124} $\pm$ 0.003 \\
\bottomrule
\end{tabular}
\end{table}

\begin{table}[ht]
\centering
\caption{QED and SA MAE $\pm$ standard error in the tag order not shown in the main-text table (SA-first for QED, QED-first for SA). Best mean per column in bold.}
\label{tab:condgen_mae_swap}
\small
\setlength{\tabcolsep}{4pt}
\begin{tabular}{lcccc}
\toprule
\textbf{Model} & QED ($+$SA, SA-first) & QED (triple, SA-first) & SA ($+$QED, QED-first) & SA (triple, QED-first) \\
\midrule
170M & 0.072 $\pm$ 0.002 & 0.121 $\pm$ 0.003 & 0.191 $\pm$ 0.007 & 0.325 $\pm$ 0.012 \\
380M & 0.058 $\pm$ 0.002 & 0.105 $\pm$ 0.003 & 0.156 $\pm$ 0.006 & 0.276 $\pm$ 0.011 \\
1B & 0.050 $\pm$ 0.002 & 0.092 $\pm$ 0.003 & \textbf{0.141} $\pm$ 0.006 & 0.264 $\pm$ 0.010 \\
3B & \textbf{0.047} $\pm$ 0.001 & \textbf{0.083} $\pm$ 0.003 & 0.143 $\pm$ 0.006 & \textbf{0.261} $\pm$ 0.011 \\
\bottomrule
\end{tabular}
\end{table}

\paragraph{Validity and exact-copy rates.}
Tables~\ref{tab:condgen_validity} and~\ref{tab:condgen_copy} give the per-cell numbers behind Figure~\ref{fig:condgen_validity_copy}.

\begin{table}[ht]
\centering
\caption{Validity, the fraction of the 1000 trials per task yielding a parseable SMILES with computable descriptors.}
\label{tab:condgen_validity}
\small
\setlength{\tabcolsep}{3pt}
\begin{tabular}{lccccccccc}
\toprule
& \multicolumn{3}{c}{\textit{Single}} & \multicolumn{4}{c}{\textit{Double}} & \multicolumn{2}{c}{\textit{Triple}} \\
\cmidrule(lr){2-4} \cmidrule(lr){5-8} \cmidrule(lr){9-10}
\textbf{Model} & QED & SA & Sim. & QED$+$SA & SA$+$QED & QED$+$sim & SA$+$sim & QED-first & SA-first \\
\midrule
170M & 0.993 & 0.982 & 0.963 & 0.983 & 0.988 & 0.962 & 0.961 & 0.969 & 0.973 \\
380M & 0.997 & 0.994 & 0.962 & 0.994 & 0.992 & 0.971 & 0.975 & 0.980 & 0.977 \\
1B & 0.995 & 0.993 & 0.957 & 0.990 & 0.993 & 0.979 & 0.982 & 0.955 & 0.980 \\
3B & 0.997 & 0.997 & 0.966 & 0.999 & 0.996 & 0.978 & 0.977 & 0.977 & 0.973 \\
\bottomrule
\end{tabular}
\end{table}

\begin{table}[ht]
\centering
\caption{Exact-copy rate, the percentage of valid generated SMILES that already occur in the pretraining corpus.}
\label{tab:condgen_copy}
\small
\setlength{\tabcolsep}{3pt}
\begin{tabular}{lccccccccc}
\toprule
& \multicolumn{3}{c}{\textit{Single}} & \multicolumn{4}{c}{\textit{Double}} & \multicolumn{2}{c}{\textit{Triple}} \\
\cmidrule(lr){2-4} \cmidrule(lr){5-8} \cmidrule(lr){9-10}
\textbf{Model} & QED & SA & Sim. & QED$+$SA & SA$+$QED & QED$+$sim & SA$+$sim & QED-first & SA-first \\
\midrule
170M & 24.1 & 17.1 & 10.5 & 20.4 & 18.8 & 9.8 & 8.7 & 6.8 & 7.8 \\
380M & 29.2 & 22.6 & 8.4 & 24.7 & 24.3 & 9.9 & 8.3 & 6.5 & 7.1 \\
1B & 35.1 & 26.2 & 10.8 & 27.7 & 26.0 & 10.0 & 8.4 & 7.6 & 8.3 \\
3B & 34.2 & 28.1 & 15.1 & 25.9 & 26.9 & 11.2 & 9.9 & 8.9 & 8.5 \\
\bottomrule
\end{tabular}
\end{table}

\paragraph{Nearest-neighbour distance of non-copies.}
String-novel molecules are still close to the corpus. Figure~\ref{fig:condgen_nn} shows kernel density estimates of Tanimoto distance to the nearest pretraining neighbour after exact copies are removed, one panel per size. Every panel is unimodal. QED peaks near distance 0.3. SA sits just to the right of QED. Similarity, QED$+$sim, SA$+$sim and both triples peak near 0.42--0.47 and have a longer right shoulder past 0.5. QED$+$SA doubles sit between QED and similarity. Tag-order pairs overlay. The four size panels nearly overlay: prompt type separates the modes and model size does not. Almost no mass sits beyond distance 0.7. Median distances are 0.33--0.34 for QED and 0.44--0.47 for similarity, i.e.\ median Tanimoto similarities of about 0.53 to 0.67. As reported in Section~\ref{sec:condgen}, scaling up increases exact copying under QED and SA. It does not push the remaining molecules farther from the training set.

\paragraph{Densities with copies included.}
Figure~\ref{fig:condgen_nn_all} repeats that analysis with exact pretraining copies kept at Tanimoto distance 0. Each panel has a spike at the origin and a second mode of nearby analogs around 0.3--0.5. The origin spike is the copy mass from Figure~\ref{fig:condgen_copy}. Kernel density smears that mass slightly off 0, so the peak height is not the copy rate. The spike is tallest for QED, especially at 1B and 3B, which is why QED looks closer to the corpus on this plot. Figure~\ref{fig:condgen_nn} is the cleaner view of non-copies.

\section{Molecular Optimization Details}\label{app:molopt}

\begin{figure}[ht]
  \begin{center}
    \begin{subfigure}{0.32\textwidth}
      \includegraphics[width=\textwidth]{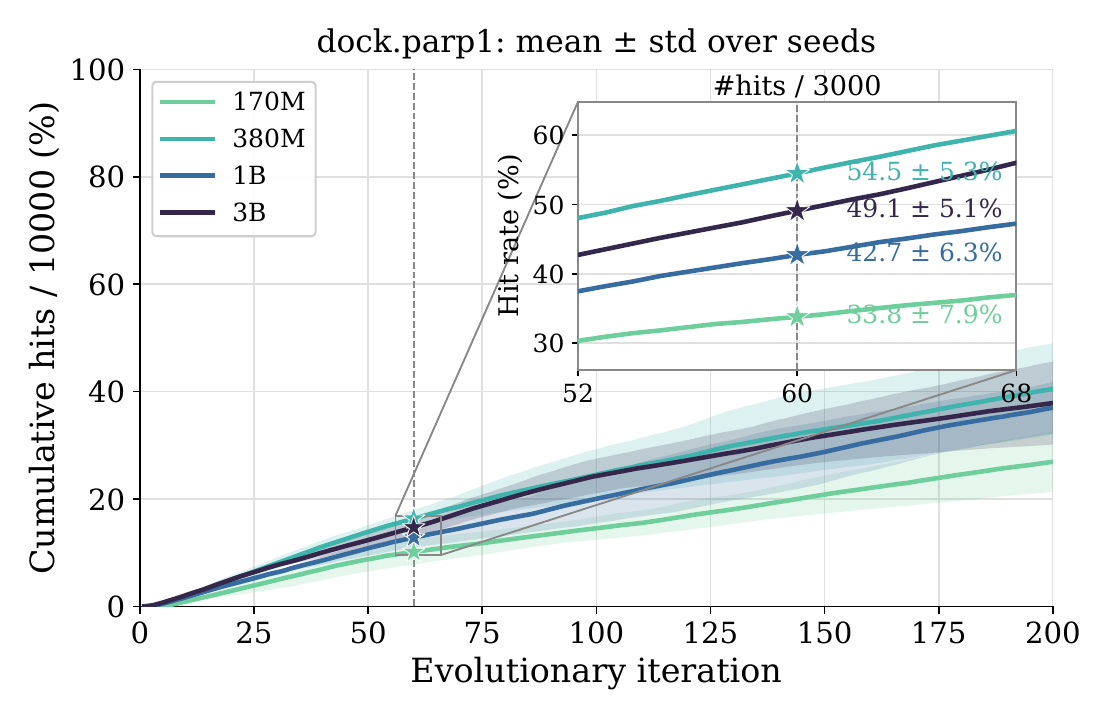}
      \caption{PARP1}
      \label{fig:hit_parp1}
    \end{subfigure}
    \hfill
    \begin{subfigure}{0.32\textwidth}
      \includegraphics[width=\textwidth]{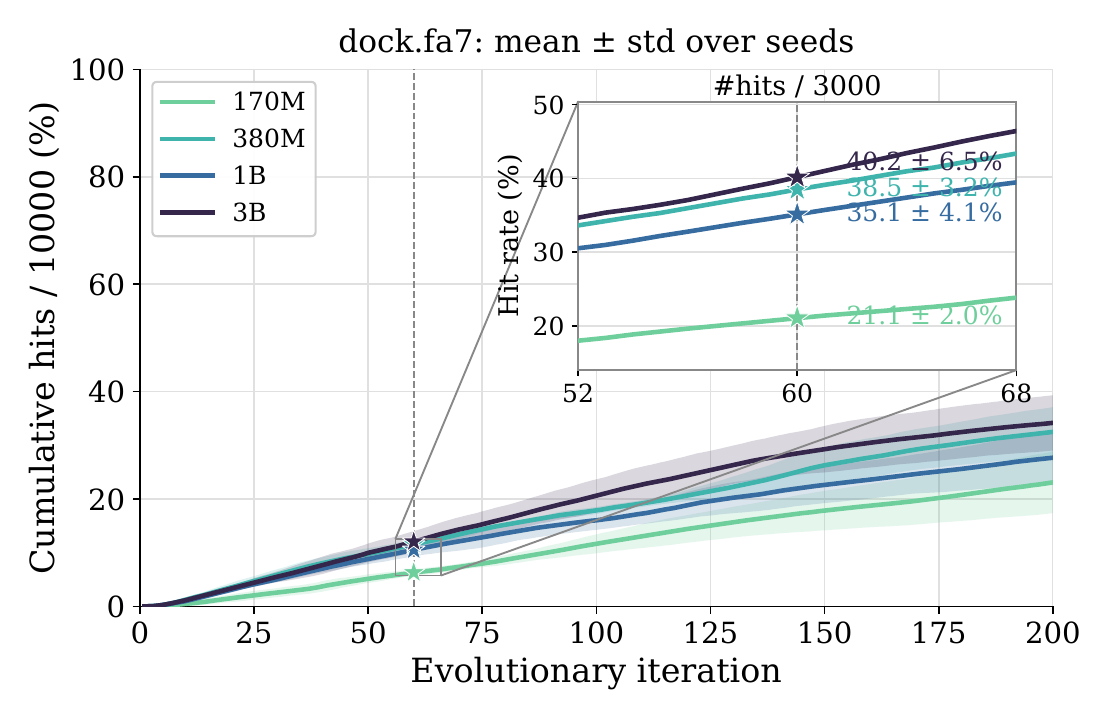}
      \caption{FA7}
      \label{fig:hit_fa7}
    \end{subfigure}
    \hfill
    \begin{subfigure}{0.32\textwidth}
      \includegraphics[width=\textwidth]{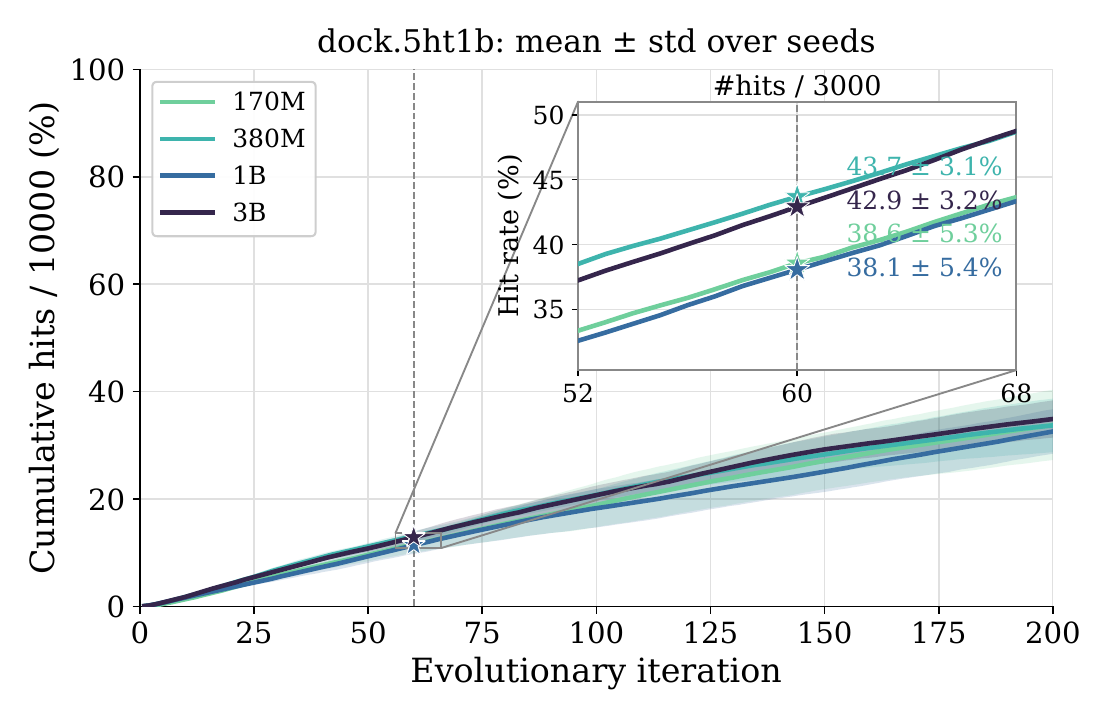}
      \caption{5-HT1B}
      \label{fig:hit_5ht1b}
    \end{subfigure}

    \vspace{0.1in}

    \makebox[\textwidth][c]{%
    \begin{subfigure}{0.32\textwidth}
      \includegraphics[width=\textwidth]{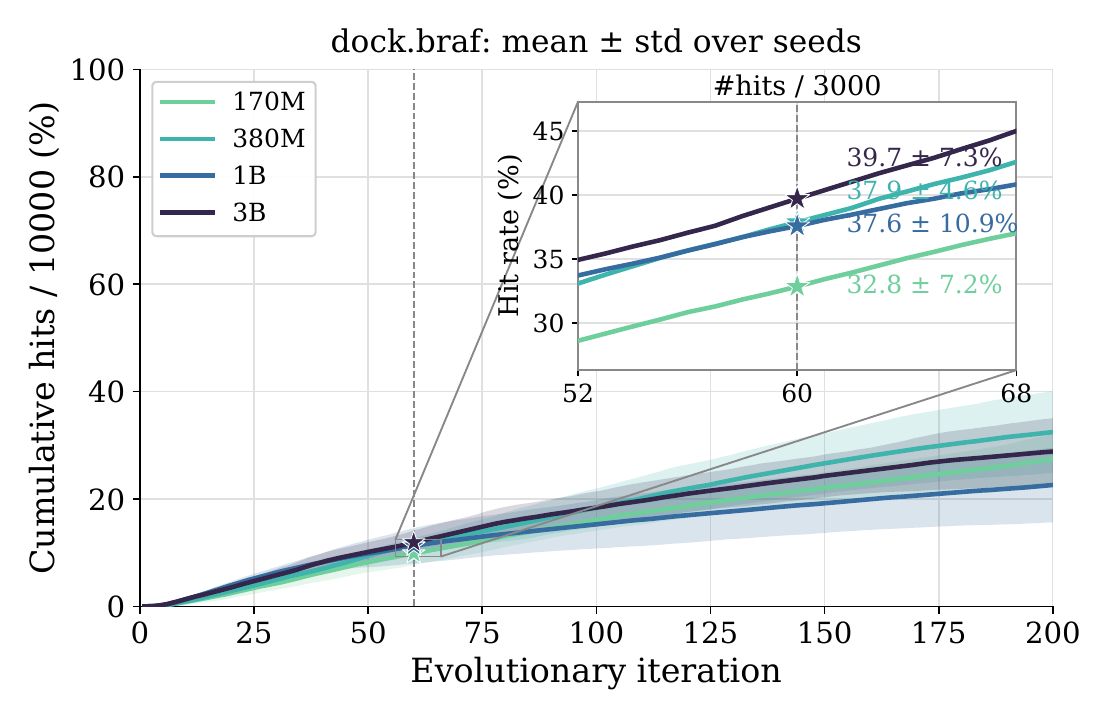}
      \caption{BRAF}
      \label{fig:hit_braf}
    \end{subfigure}\hspace{0.02\textwidth}%
    \begin{subfigure}{0.32\textwidth}
      \includegraphics[width=\textwidth]{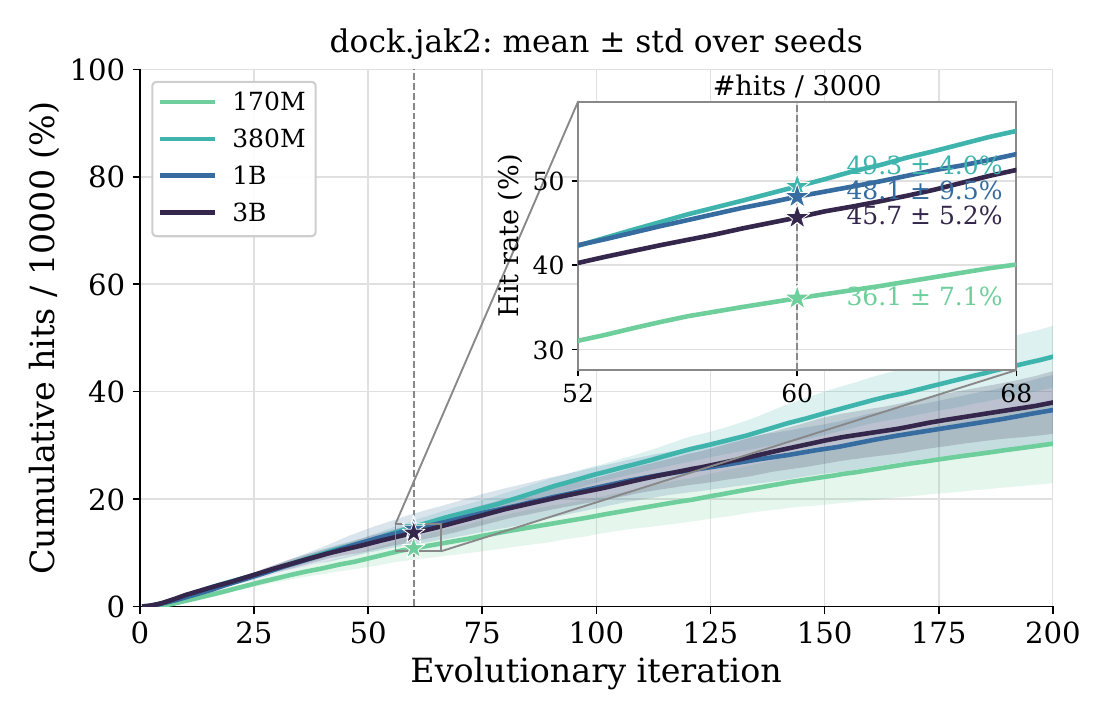}
      \caption{JAK2}
      \label{fig:hit_jak2}
    \end{subfigure}%
    }
  \end{center}
  \caption{Per-target hit-generation curves versus Mol-E iteration. The main y-axis is cumulative hits divided by $10000$. The inset y-axis is the same counts with denominator $3000$, so the star is the PMO-Dock hit rate $\#\mathrm{hits}/3000$. Shaded bands are $\pm 1$ standard deviation over the five seeds. Stars and the dashed line mark the $k=3000$ budget.}
  \label{fig:hit_per_target}
\end{figure}

\paragraph{Hit criterion and metric.}
Docking scores are computed with QuickVina2 \citep{alhossary2015} and reported \emph{negated} in kcal/mol, so larger values indicate stronger predicted binding. Each target's cutoff is the median docking score of its known actives: PARP1 $10.0$, FA7 $8.5$, 5-HT1B $8.78$, BRAF $10.3$, JAK2 $9.1$. A molecule is a hit if it simultaneously meets that cutoff, $\mathrm{QED} \ge 0.5$ and $\mathrm{SA} \le 5$. The oracle budget $k$ counts unique valid canonical SMILES that have not already been scored in that run. Invalid strings and duplicates consume model compute but do not increment $k$. The hit rate at budget $k$ is $100 \times \#\{\text{hits among the first } k \text{ unique valid molecules}\}/k$. The search curves in Figure~\ref{fig:hitgen} and in Figure~\ref{fig:hit_per_target} plot cumulative hits divided by the extended budget of $10000$. The inset uses denominator $3000$, so the star is $\#\mathrm{hits}/3000$, the PMO-Dock hit rate at that budget.

\paragraph{Mol-E loop.}
The optimizer is Mol-E \citep{guevorguian2024}. It maintains a pool of the 20 highest-scoring unique molecules. Each iteration assembles 50 prompts from that pool, combining up to two pool molecules as similarity references (Tanimoto target drawn from $[0.6, 0.9]$) with ranged property tags describing the hit constraints. Molecules are sampled at temperature $1.0$ until 50 are valid and new to that run, then docked, scored and inserted into the pool. The search score is a product of per-constraint rewards that \textbf{saturates} at 1 once all three constraints hold, leaving no incentive to push docking past the cutoff. Mol-E hyperparameters are frozen across sizes (Table~\ref{tab:molopt_config}). PMO-Dock used ten random seeds on hit generation and specificity binding and three on lead optimization. We use seeds 1 through 5 throughout. The design is four sizes $\times$ five targets $\times$ five seeds, 100 runs, each carried to exactly $10000$ unique evaluations.

\begin{table}[ht]
\centering
\caption{Mol-E configuration, held fixed across all four model sizes.}
\label{tab:molopt_config}
\small
\begin{tabular}{ll}
\toprule
\textbf{Setting} & \textbf{Value} \\
\midrule
Pool size & 20 highest-scoring unique molecules \\
Prompts per iteration & 50 \\
Similarity references per prompt & 2, Tanimoto target sampled from $[0.6, 0.9]$ \\
Sampling & multinomial, $T = 1.0$, repetition penalty 1.01, $\le 500$ new tokens \\
Molecule representation & SMILES delimited by \texttt{{[}SMILES{]}} and \texttt{{[}/SMILES{]}} \\
Property tags & ranged docking, QED and SA tags matching the hit constraints \\
Oracle & unique valid molecules not previously scored in the run, stopping at $10000$ \\
Iterations & 200, each scoring 50 new valid molecules \\
Seeds & 1 through 5, independent Mol-E and sampling seeds \\
\bottomrule
\end{tabular}
\end{table}

\paragraph{Novel docking protocol.}
The novel docking runs use Mol-E on the same five proteins as PMO-Dock hit generation, but they follow the evaluation protocol of \citet{balaji2026scaling} rather than the PMO-Dock hit-rate metric. Docking scores are QuickVina2 at exhaustiveness 1. The search reward is the negated QuickVina2 docking score divided by 20, multiplied by one Gaussian penalty term each for docking, QED and SA. Each term is 1 inside its target region and $\exp(-0.5 (d/\sigma)^2)$ outside it, where $d$ is the distance to the cutoff or nearest endpoint. The criteria are a negated docking score at least the median docking score of known actives (PARP1 $10.0$, FA7 $8.5$, 5-HT1B $8.78$, BRAF $10.3$, JAK2 $9.1$~kcal/mol), QED in $[0.5, 1]$ and SA in $[1, 5]$. The sigmas are $2.0$, $0.1$ and $0.7$. When all three cutoffs are met the product is 1, so the reward is the normalized docking score. A missing docking score scores 0. The prompt is \texttt{{[}QED{]}{[}0.5, 0.94{]}{[}/QED{]}{[}SAS{]}{[}1, 5{]}{[}/SAS{]}{[}SMILES{]}}. There is no docking tag. Pool size, prompts per iteration, similarity references and sampling match Table~\ref{tab:molopt_config}. Seeds are 0 through 4. Each run is scored at $k=3000$ unique valid molecules and continued to $k=10000$. Both Tables~\ref{tab:noveldock_3k_si} and~\ref{tab:noveldock_10k_si} use this reward; Table~\ref{tab:noveldock_10k_si} evaluates the first $10{,}000$ unique molecules of the same runs.

A molecule enters the metric pool if it is RDKit-valid, unique within the seed, has Morgan Tanimoto similarity (radius 2, 2048 bits) below $0.4$ to ZINC-250K, $\mathrm{QED} \ge 0.5$ and $\mathrm{SA} \le 5$. Novelty is measured against ZINC-250K, as in \citet{balaji2026scaling}, not against the full PubChem pretraining corpus. The score is the mean QuickVina2 affinity of the top $5\%$ of that pool, $n_{\mathrm{top}}=\max(1,\lceil 0.05 n\rceil)$, matching the published NovoMolGen metric (distinct from the PMO-Dock hit rate). The median docking score of known actives is used in the search reward, not as an extra filter on this metric. Reported scores are negated QuickVina2 affinities in kcal/mol, so higher is better, matching the figures.

\begin{table}[ht]
\centering
\caption{Novel docking at $k=3000$, mean $\pm$ sample standard deviation over seeds 0--4. The score is the negated mean top-$5\%$ QuickVina2 affinity of ZINC-novel molecules with $\mathrm{QED}\ge 0.5$ and $\mathrm{SA}\le 5$, in kcal/mol (higher is better). Best ChemLlama result per column in bold.}
\label{tab:noveldock_3k_si}
\small
\begin{tabular}{lccccc}
\toprule
\textbf{Model} & \textbf{PARP1} & \textbf{FA7} & \textbf{5-HT1B} & \textbf{BRAF} & \textbf{JAK2} \\
\midrule
170M & $14.06\pm 1.34$ & $10.72\pm 0.52$ & $13.37\pm 0.76$ & $13.78\pm 0.38$ & $12.75\pm 1.13$ \\
380M & $14.85\pm 1.10$ & $11.48\pm 0.46$ & $13.40\pm 0.44$ & $13.88\pm 0.53$ & $13.59\pm 0.78$ \\
1B & $14.74\pm 0.40$ & $11.63\pm 0.39$ & $13.20\pm 1.03$ & $13.64\pm 1.08$ & $\mathbf{13.75}\pm 0.36$ \\
3B & $\mathbf{14.99}\pm 0.59$ & $\mathbf{11.91}\pm 0.74$ & $\mathbf{14.18}\pm 0.51$ & $\mathbf{14.50}\pm 0.88$ & $13.31\pm 1.02$ \\
\bottomrule
\end{tabular}
\end{table}

\begin{table}[ht]
\centering
\caption{Novel docking at $k=10000$, mean $\pm$ sample standard deviation over seeds 0--4. The score is the negated mean top-$5\%$ QuickVina2 affinity of ZINC-novel molecules with $\mathrm{QED}\ge 0.5$ and $\mathrm{SA}\le 5$, in kcal/mol (higher is better). These are the same runs as Table~\ref{tab:noveldock_3k_si}, extended to the first $10{,}000$ unique molecules. Best ChemLlama result per column in bold.}
\label{tab:noveldock_10k_si}
\small
\setlength{\tabcolsep}{4pt}
\begin{tabular}{lcccccc}
\toprule
\textbf{Model} & \textbf{PARP1} & \textbf{FA7} & \textbf{5-HT1B} & \textbf{BRAF} & \textbf{JAK2} & \textbf{Sum} \\
\midrule
170M & $14.67\pm 1.24$ & $11.23\pm 0.56$ & $13.99\pm 0.79$ & $14.68\pm 0.51$ & $14.15\pm 1.13$ & $68.72$ \\
380M & $\mathbf{15.88}\pm 0.52$ & $\mathbf{12.49}\pm 0.67$ & $14.23\pm 0.80$ & $14.60\pm 0.45$ & $\mathbf{14.75}\pm 0.22$ & $71.95$ \\
1B & $15.35\pm 0.13$ & $12.33\pm 0.56$ & $14.41\pm 0.44$ & $14.88\pm 0.61$ & $14.68\pm 0.29$ & $71.65$ \\
3B & $15.78\pm 0.64$ & $12.40\pm 0.74$ & $\mathbf{15.11}\pm 0.33$ & $\mathbf{15.03}\pm 0.85$ & $14.19\pm 1.22$ & $\mathbf{72.51}$ \\
\bottomrule
\end{tabular}
\end{table}

\begin{figure}[ht]
  \begin{center}
    \begin{subfigure}{0.32\textwidth}
      \includegraphics[width=\textwidth]{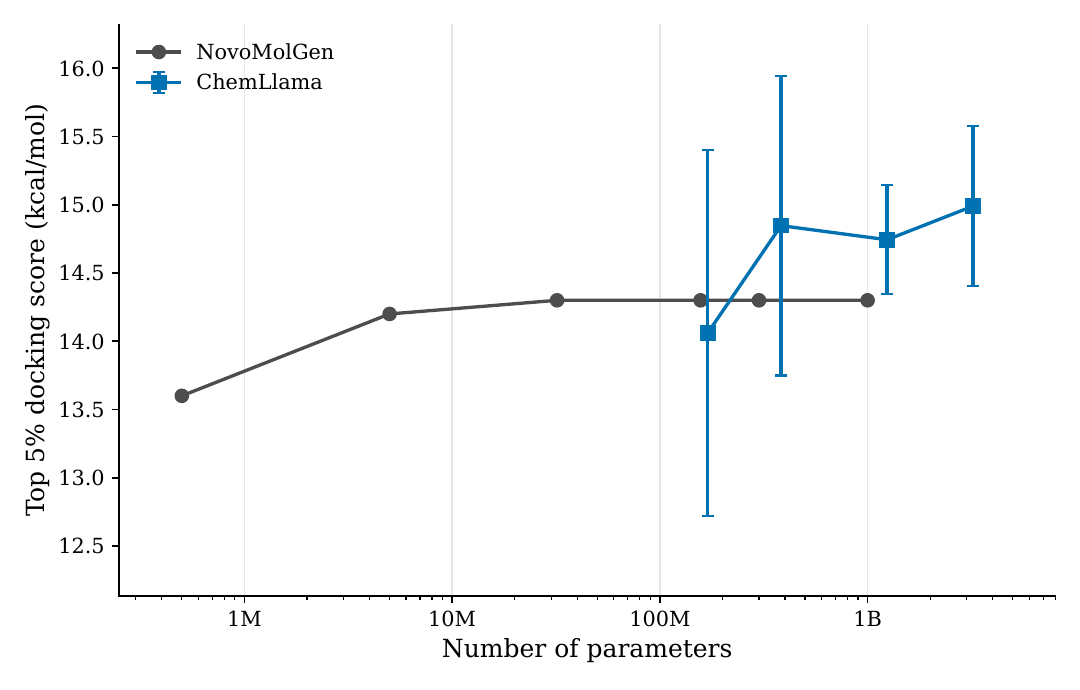}
      \caption{PARP1}
      \label{fig:noveldock_size_parp1}
    \end{subfigure}
    \hfill
    \begin{subfigure}{0.32\textwidth}
      \includegraphics[width=\textwidth]{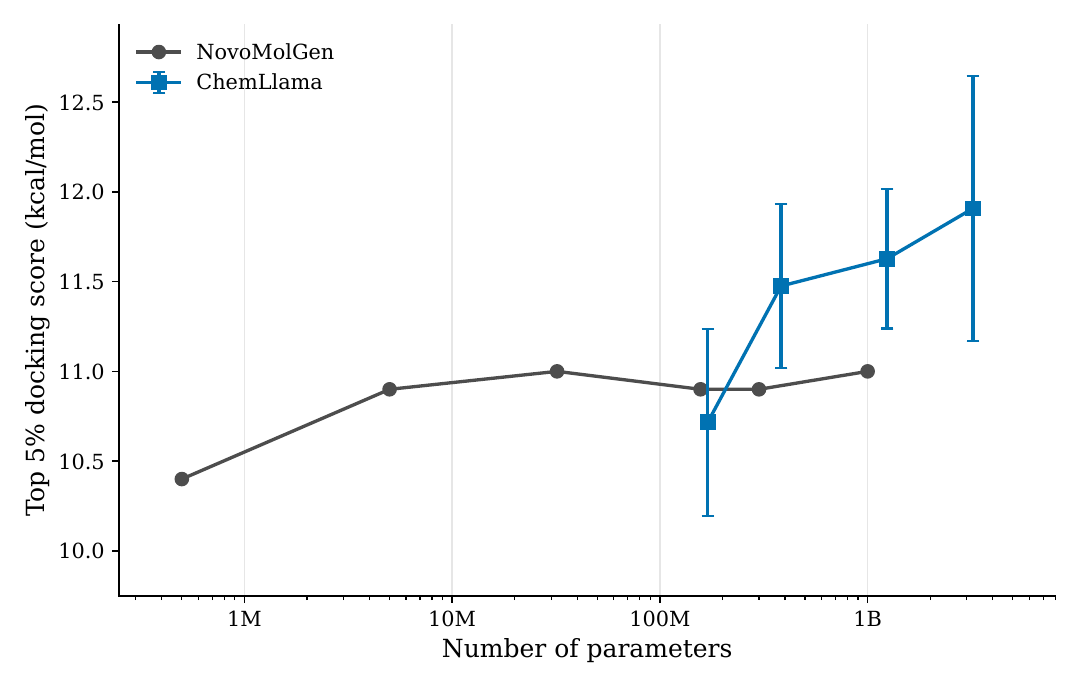}
      \caption{FA7}
      \label{fig:noveldock_size_fa7}
    \end{subfigure}
    \hfill
    \begin{subfigure}{0.32\textwidth}
      \includegraphics[width=\textwidth]{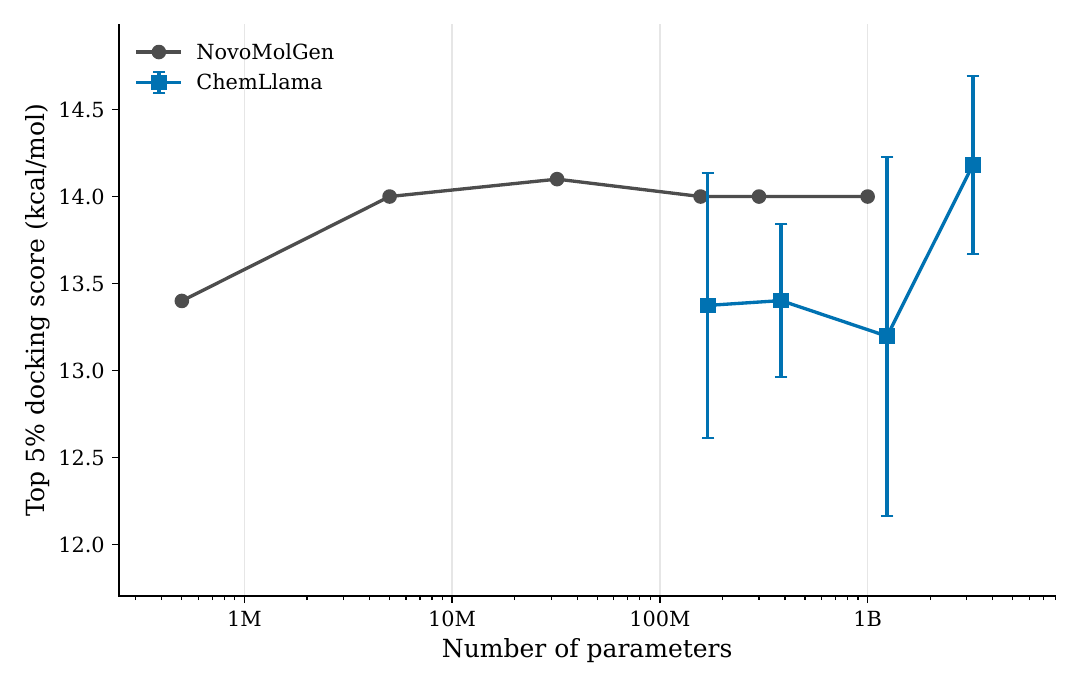}
      \caption{5-HT1B}
      \label{fig:noveldock_size_5ht1b}
    \end{subfigure}

    \vspace{0.1in}

    \makebox[\textwidth][c]{%
    \begin{subfigure}{0.32\textwidth}
      \includegraphics[width=\textwidth]{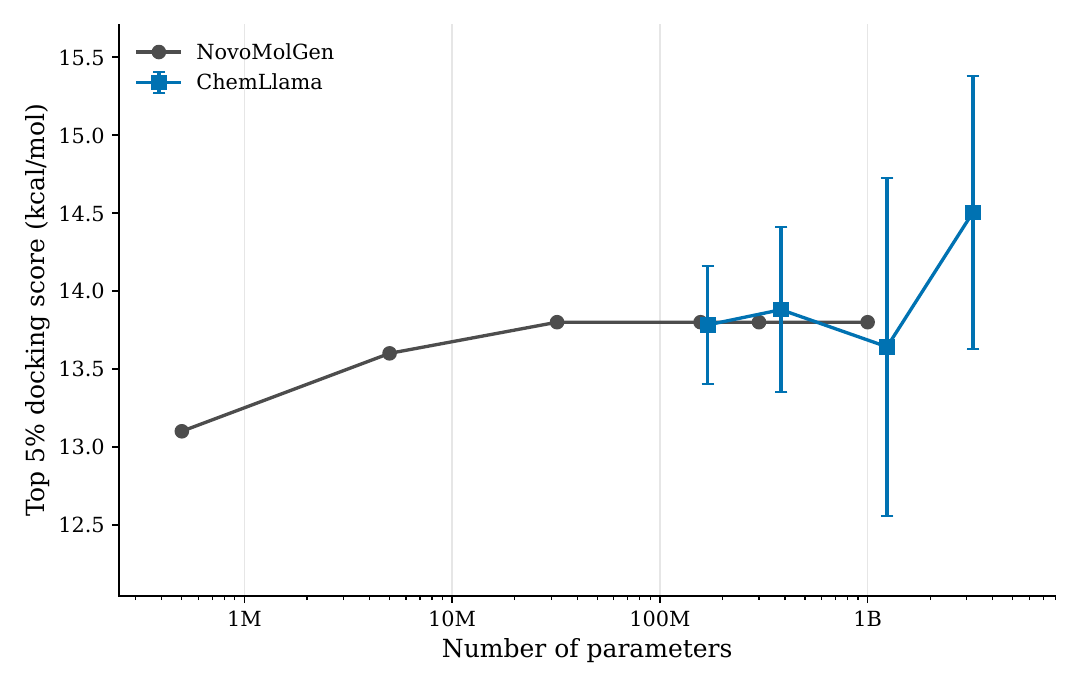}
      \caption{BRAF}
      \label{fig:noveldock_size_braf}
    \end{subfigure}\hspace{0.02\textwidth}%
    \begin{subfigure}{0.32\textwidth}
      \includegraphics[width=\textwidth]{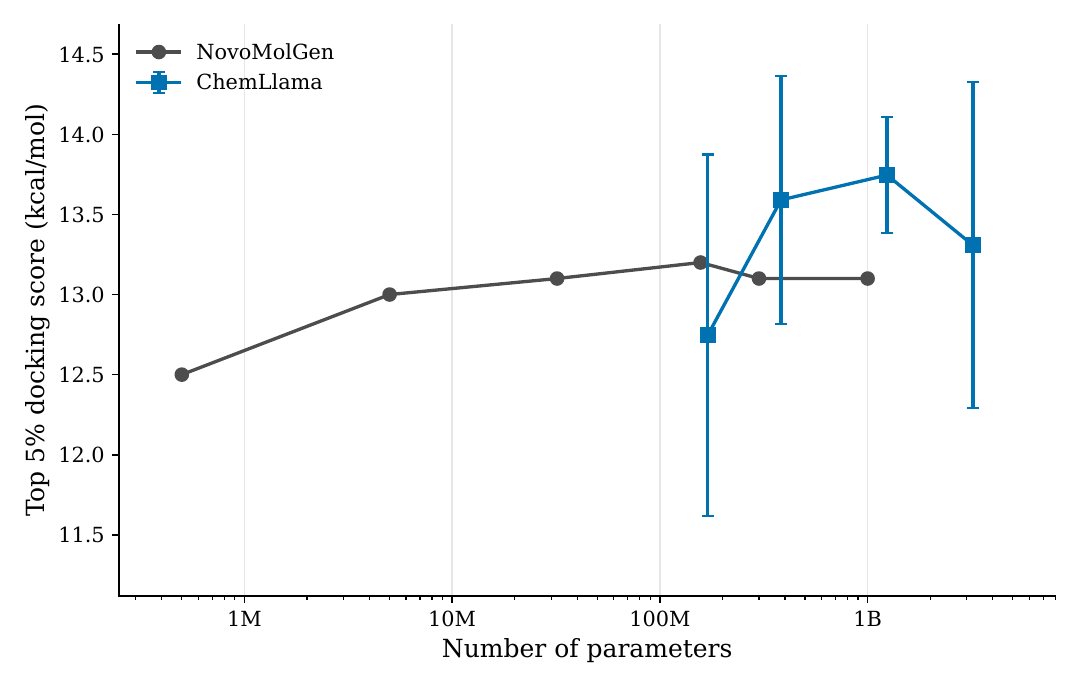}
      \caption{JAK2}
      \label{fig:noveldock_size_jak2}
    \end{subfigure}%
    }
  \end{center}
  \caption{Per-target novel docking versus model size at $k=3000$. The y-axis is the negated mean top-$5\%$ QuickVina2 affinity in kcal/mol (higher is better). ChemLlama error bars are the sample standard deviation over seeds 0--4; NovoMolGen has no published seed standard deviation.}
  \label{fig:noveldock_size_per_target}
\end{figure}

\paragraph{Per-target comparison with NovoMolGen.}
Figure~\ref{fig:noveldock_vs_size} is the five-target sum. Figure~\ref{fig:noveldock_size_per_target} is the same NovoMolGen comparison per protein.

\begin{figure}[ht]
  \begin{center}
    \begin{subfigure}{0.32\textwidth}
      \includegraphics[width=\textwidth]{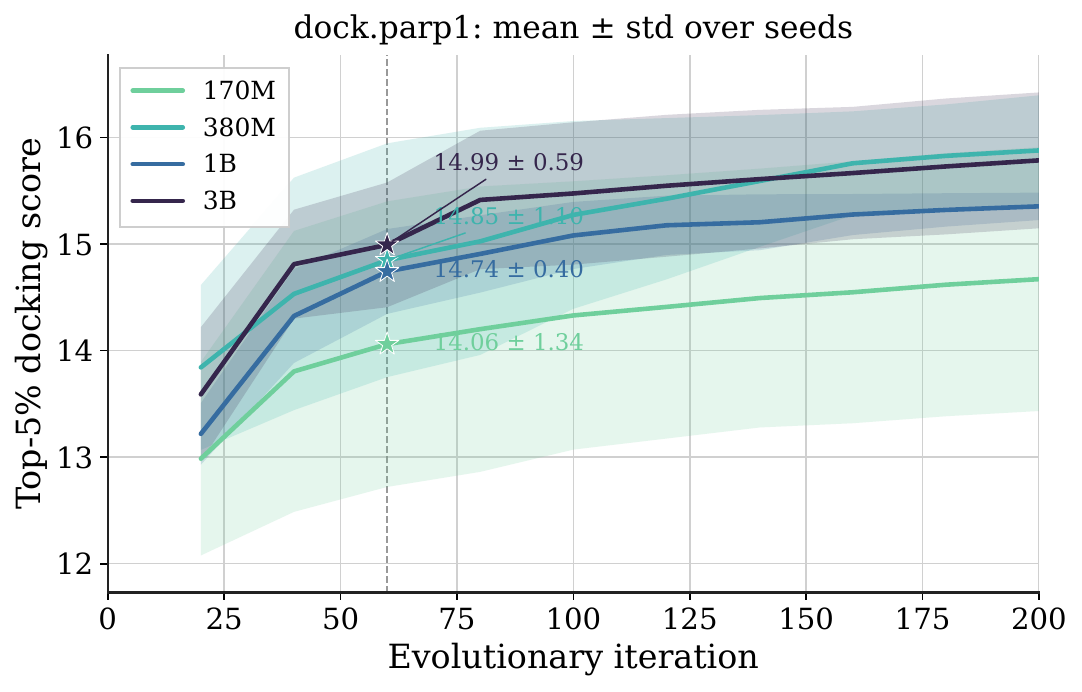}
      \caption{PARP1}
      \label{fig:noveldock_budget_parp1}
    \end{subfigure}
    \hfill
    \begin{subfigure}{0.32\textwidth}
      \includegraphics[width=\textwidth]{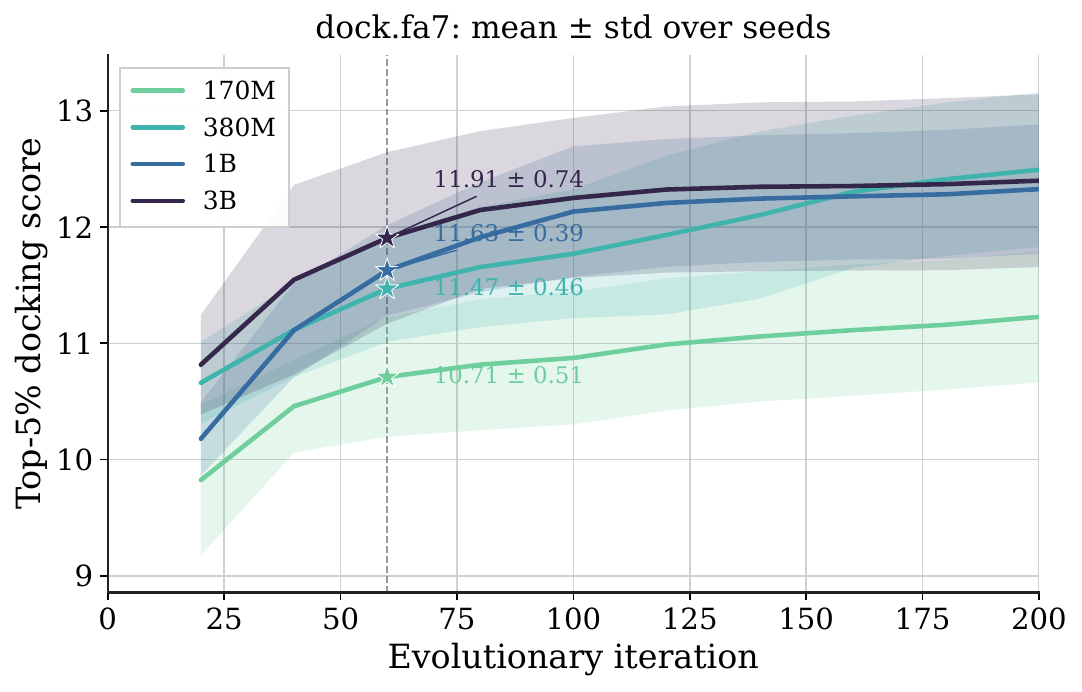}
      \caption{FA7}
      \label{fig:noveldock_budget_fa7}
    \end{subfigure}
    \hfill
    \begin{subfigure}{0.32\textwidth}
      \includegraphics[width=\textwidth]{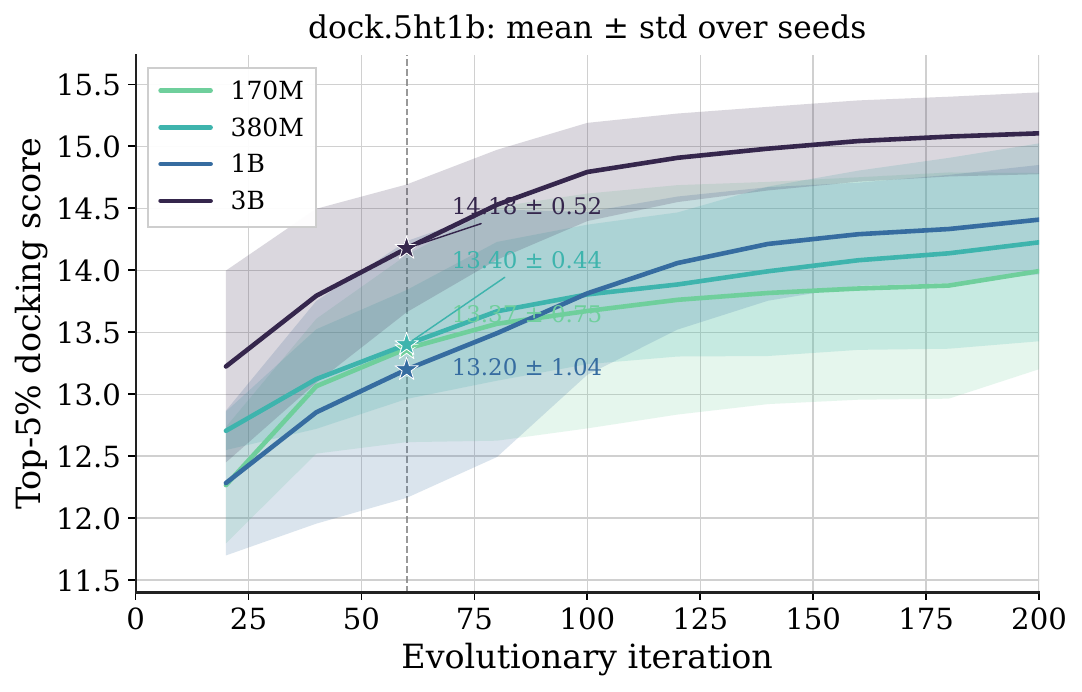}
      \caption{5-HT1B}
      \label{fig:noveldock_budget_5ht1b}
    \end{subfigure}

    \vspace{0.1in}

    \makebox[\textwidth][c]{%
    \begin{subfigure}{0.32\textwidth}
      \includegraphics[width=\textwidth]{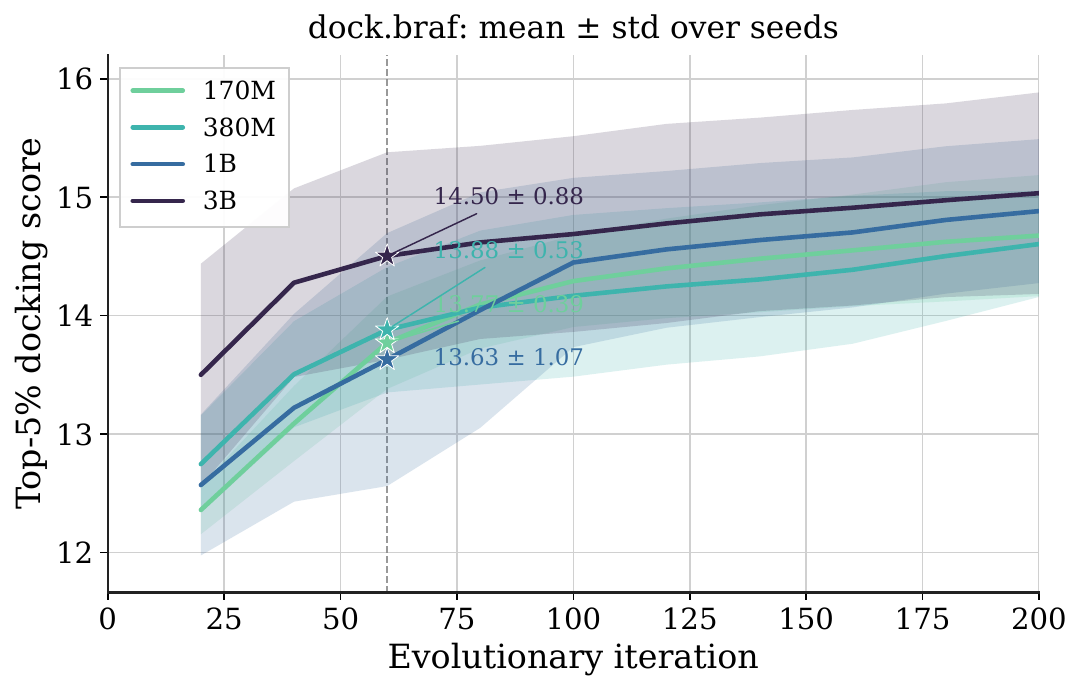}
      \caption{BRAF}
      \label{fig:noveldock_budget_braf}
    \end{subfigure}\hspace{0.02\textwidth}%
    \begin{subfigure}{0.32\textwidth}
      \includegraphics[width=\textwidth]{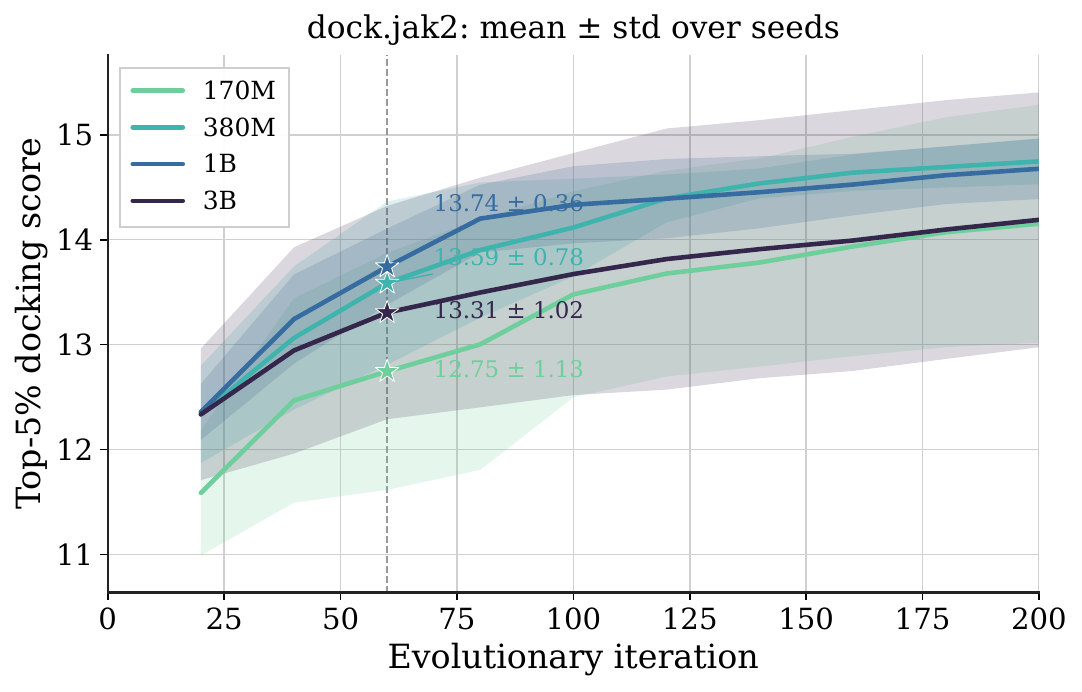}
      \caption{JAK2}
      \label{fig:noveldock_budget_jak2}
    \end{subfigure}%
    }
  \end{center}
  \caption{Per-target novel docking versus evolutionary iteration (50 unique oracle calls per iteration). The y-axis is the negated mean top-$5\%$ QuickVina2 affinity in kcal/mol (higher is better). Stars mark $k=3000$. Bands are the sample standard deviation over seeds 0--4.}
  \label{fig:noveldock_budget_per_target}
\end{figure}

\paragraph{Per-target oracle-budget curves.}
Figure~\ref{fig:noveldock_vs_budget} shows the five-target sum versus evolutionary iteration. Figure~\ref{fig:noveldock_budget_per_target} gives the corresponding curves for each protein.

\begin{table}[H]
\centering
\caption{Mean docking score among accepted hits (negated, kcal/mol; higher is better), averaged over five seeds, against each target's cutoff. Hits cluster just above the cutoff at every model size.}
\label{tab:molopt_dock}
\small
\begin{tabular}{lccccc}
\toprule
\textbf{Target} & \textbf{Cutoff} & \textbf{170M} & \textbf{380M} & \textbf{1B} & \textbf{3B} \\
\midrule
PARP1 & 10.0 & 10.55 & 10.72 & 10.60 & 10.67 \\
FA7 & 8.5 & 8.85 & 8.97 & 8.89 & 8.95 \\
5-HT1B & 8.78 & 9.68 & 9.63 & 9.55 & 9.74 \\
BRAF & 10.3 & 10.75 & 10.85 & 10.78 & 10.86 \\
JAK2 & 9.1 & 9.73 & 9.78 & 9.66 & 9.70 \\
\bottomrule
\end{tabular}
\end{table}

Table~\ref{tab:molopt_dock} compares the mean docking score of accepted hits against each target cutoff, and Tables~\ref{tab:hitgen}--\ref{tab:specbind} report per-task hit, lead-optimization and specificity-binding scores at both budgets. Figure~\ref{fig:hit_per_target} gives the per-target search curves underlying Figure~\ref{fig:hitgen}, plotted on the same conventions.

\begin{table}[H]
\centering
\caption{Hit rate (\%) at the PMO-Dock budget $k=3000$ and at the extended budget $k=10000$, as mean $\pm$ standard deviation over five seeds. Cross is the mean over all 25 target $\times$ seed runs. Higher is better. The best size for each target and budget is in bold.}
\label{tab:hitgen}
\scriptsize
\setlength{\tabcolsep}{3pt}
\begin{tabular}{lcccccccc}
\toprule
& \multicolumn{4}{c}{\textit{$k=3000$ (PMO-Dock budget)}} & \multicolumn{4}{c}{\textit{$k=10000$ (extended)}} \\
\cmidrule(lr){2-5} \cmidrule(lr){6-9}
\textbf{Target} & 170M & 380M & 1B & 3B & 170M & 380M & 1B & 3B \\
\midrule
PARP1 & 33.8 $\pm$ 7.9 & \textbf{54.5} $\pm$ 5.3 & 42.7 $\pm$ 6.3 & 49.1 $\pm$ 5.1 & 26.9 $\pm$ 5.6 & \textbf{40.5} $\pm$ 8.5 & 37.0 $\pm$ 4.8 & 37.9 $\pm$ 7.7 \\
FA7 & 21.1 $\pm$ 2.0 & 38.5 $\pm$ 3.2 & 35.1 $\pm$ 4.1 & \textbf{40.2} $\pm$ 6.5 & 23.1 $\pm$ 5.7 & 32.5 $\pm$ 4.6 & 27.7 $\pm$ 5.1 & \textbf{34.2} $\pm$ 5.1 \\
5-HT1B & 38.6 $\pm$ 5.3 & \textbf{43.7} $\pm$ 3.1 & 38.1 $\pm$ 5.4 & 42.9 $\pm$ 3.2 & 33.8 $\pm$ 6.5 & 33.7 $\pm$ 5.0 & 32.6 $\pm$ 4.1 & \textbf{34.9} $\pm$ 3.5 \\
BRAF & 32.8 $\pm$ 7.2 & 37.9 $\pm$ 4.6 & 37.6 $\pm$ 10.9 & \textbf{39.7} $\pm$ 7.3 & 27.4 $\pm$ 4.6 & \textbf{32.5} $\pm$ 7.6 & 22.6 $\pm$ 7.0 & 28.8 $\pm$ 6.2 \\
JAK2 & 36.1 $\pm$ 7.1 & \textbf{49.3} $\pm$ 4.0 & 48.1 $\pm$ 9.5 & 45.7 $\pm$ 5.2 & 30.3 $\pm$ 7.3 & \textbf{46.5} $\pm$ 5.7 & 36.6 $\pm$ 6.5 & 38.0 $\pm$ 5.8 \\
\midrule
Cross & 32.5 $\pm$ 8.7 & \textbf{44.8} $\pm$ 7.6 & 40.3 $\pm$ 9.0 & 43.5 $\pm$ 6.6 & 28.3 $\pm$ 7.0 & \textbf{37.1} $\pm$ 8.5 & 31.3 $\pm$ 7.8 & 34.7 $\pm$ 6.7 \\
\bottomrule
\end{tabular}
\end{table}

\begin{table}[H]
\centering
\caption{Lead-optimization top-1 docking (negated, higher is better) at the PMO-Dock budget $k=1000$ and at the extended $k=10000$, as mean $\pm$ standard deviation over five random seeds after averaging the three seed molecules. Cross is the mean over proteins. The $k=10000$ cross row is that mean only. Best size per target and budget in bold.}
\label{tab:leadopt}
\scriptsize
\setlength{\tabcolsep}{3pt}
\begin{tabular}{lcccccccc}
\toprule
& \multicolumn{4}{c}{\textit{$k=1000$ (PMO-Dock budget)}} & \multicolumn{4}{c}{\textit{$k=10000$ (extended)}} \\
\cmidrule(lr){2-5} \cmidrule(lr){6-9}
\textbf{Target} & 170M & 380M & 1B & 3B & 170M & 380M & 1B & 3B \\
\midrule
PARP1 & 10.29 $\pm$ 0.34 & 10.92 $\pm$ 0.37 & \textbf{11.23} $\pm$ 0.22 & 10.95 $\pm$ 0.64 & 12.60 $\pm$ 0.17 & \textbf{12.87} $\pm$ 0.37 & 12.51 $\pm$ 0.23 & 12.82 $\pm$ 0.34 \\
FA7 & 7.81 $\pm$ 0.06 & 7.87 $\pm$ 0.08 & 7.89 $\pm$ 0.16 & \textbf{7.91} $\pm$ 0.09 & 7.97 $\pm$ 0.09 & 8.05 $\pm$ 0.12 & \textbf{8.41} $\pm$ 0.14 & 8.15 $\pm$ 0.11 \\
5-HT1B & 10.48 $\pm$ 0.25 & 9.97 $\pm$ 1.19 & \textbf{11.25} $\pm$ 0.30 & 11.13 $\pm$ 0.40 & 12.27 $\pm$ 0.32 & \textbf{12.36} $\pm$ 0.26 & 12.13 $\pm$ 0.13 & 12.10 $\pm$ 0.32 \\
BRAF & 10.25 $\pm$ 0.05 & \textbf{10.52} $\pm$ 0.15 & 10.33 $\pm$ 0.10 & 10.48 $\pm$ 0.04 & 10.78 $\pm$ 0.23 & 11.00 $\pm$ 0.09 & 10.85 $\pm$ 0.16 & \textbf{11.29} $\pm$ 0.08 \\
JAK2 & 9.85 $\pm$ 0.22 & \textbf{10.76} $\pm$ 0.10 & 10.37 $\pm$ 0.27 & 10.41 $\pm$ 0.20 & 11.10 $\pm$ 0.21 & 11.31 $\pm$ 0.21 & \textbf{11.33} $\pm$ 0.15 & 11.19 $\pm$ 0.22 \\
\midrule
Cross & 9.73 $\pm$ 1.01 & 10.01 $\pm$ 1.25 & \textbf{10.21} $\pm$ 1.25 & 10.18 $\pm$ 1.22 & 10.95 & \textbf{11.12} & 11.05 & 11.11 \\
\bottomrule
\end{tabular}
\end{table}

\begin{table}[H]
\centering
\caption{Specificity-binding top-10 mean docking margin (higher is better) at the PMO-Dock budget $k=3000$ and at the extended $k=10000$, as mean $\pm$ standard deviation over five random seeds. The on-target pocket is 6NZP. Cross is the mean over the five off-target pockets. The $k=10000$ cross row is that mean only. Best size per off-target pocket and budget in bold.}
\label{tab:specbind}
\scriptsize
\setlength{\tabcolsep}{3pt}
\begin{tabular}{lcccccccc}
\toprule
& \multicolumn{4}{c}{\textit{$k=3000$ (PMO-Dock budget)}} & \multicolumn{4}{c}{\textit{$k=10000$ (extended)}} \\
\cmidrule(lr){2-5} \cmidrule(lr){6-9}
\textbf{Off-target pocket} & 170M & 380M & 1B & 3B & 170M & 380M & 1B & 3B \\
\midrule
7UYT & 3.35 $\pm$ 0.19 & 3.79 $\pm$ 0.71 & \textbf{4.36} $\pm$ 0.42 & 3.73 $\pm$ 0.31 & 4.14 $\pm$ 0.56 & 4.36 $\pm$ 0.87 & \textbf{5.12} $\pm$ 0.26 & 4.16 $\pm$ 0.20 \\
5UT5 & 4.75 $\pm$ 0.77 & 4.68 $\pm$ 0.82 & \textbf{5.02} $\pm$ 0.95 & 4.84 $\pm$ 0.50 & 5.65 $\pm$ 1.08 & 5.70 $\pm$ 0.78 & 5.62 $\pm$ 0.87 & \textbf{7.19} $\pm$ 2.12 \\
7UYW & 3.90 $\pm$ 0.44 & \textbf{4.21} $\pm$ 0.42 & \textbf{4.21} $\pm$ 0.35 & 4.09 $\pm$ 0.43 & 4.41 $\pm$ 0.75 & 4.62 $\pm$ 0.33 & \textbf{4.86} $\pm$ 0.47 & 4.74 $\pm$ 0.81 \\
4L00 & 4.54 $\pm$ 1.35 & \textbf{5.87} $\pm$ 0.39 & 5.19 $\pm$ 0.57 & 5.56 $\pm$ 0.94 & 5.55 $\pm$ 1.25 & \textbf{6.62} $\pm$ 0.57 & 6.27 $\pm$ 0.98 & 6.31 $\pm$ 0.77 \\
5KHW & 3.48 $\pm$ 0.71 & \textbf{4.35} $\pm$ 0.43 & 3.97 $\pm$ 0.45 & 3.85 $\pm$ 0.33 & 4.53 $\pm$ 0.55 & \textbf{5.03} $\pm$ 0.44 & 4.64 $\pm$ 0.50 & 4.75 $\pm$ 0.26 \\
\midrule
Cross & 4.00 $\pm$ 0.97 & \textbf{4.58} $\pm$ 0.91 & 4.55 $\pm$ 0.75 & 4.41 $\pm$ 0.88 & 4.86 & 5.27 & 5.30 & \textbf{5.43} \\
\bottomrule
\end{tabular}
\end{table}

\begin{figure}[ht]
  \begin{center}
    \begin{subfigure}{0.32\textwidth}
      \includegraphics[width=\textwidth]{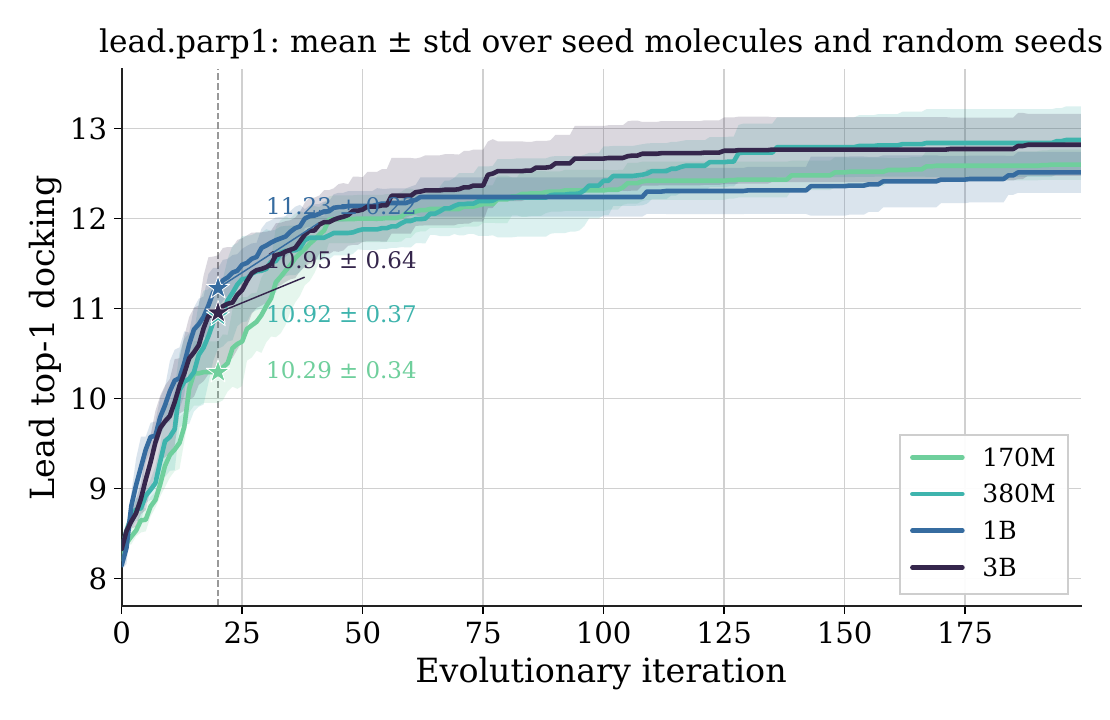}
      \caption{PARP1}
      \label{fig:lead_parp1}
    \end{subfigure}
    \hfill
    \begin{subfigure}{0.32\textwidth}
      \includegraphics[width=\textwidth]{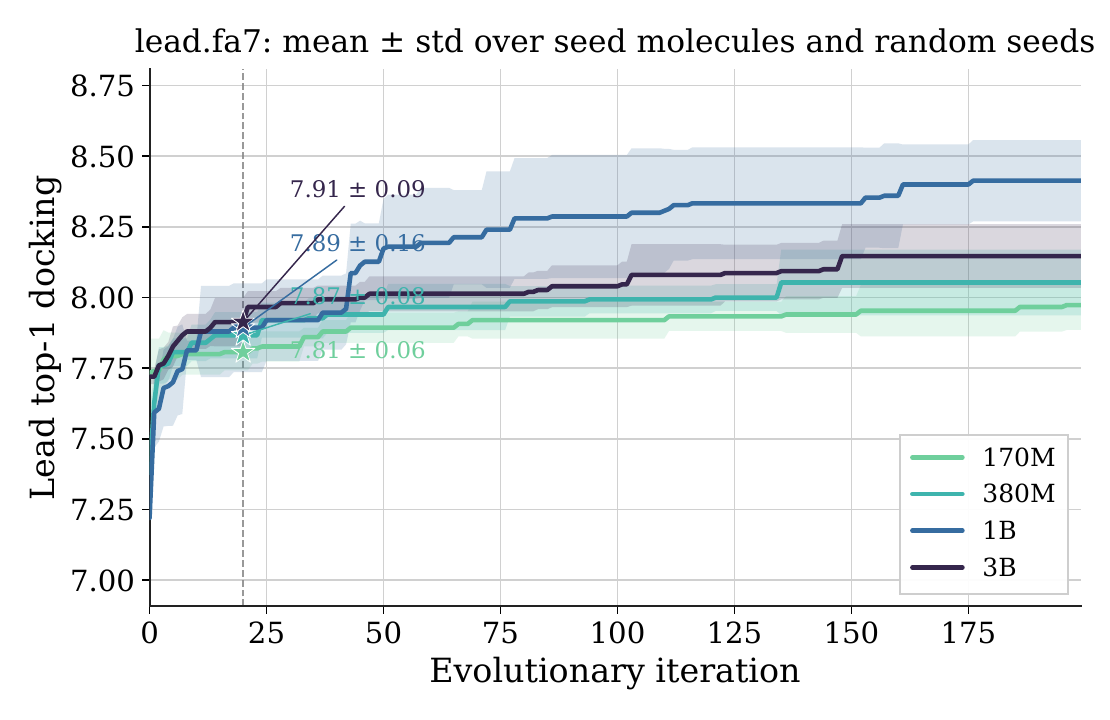}
      \caption{FA7}
      \label{fig:lead_fa7}
    \end{subfigure}
    \hfill
    \begin{subfigure}{0.32\textwidth}
      \includegraphics[width=\textwidth]{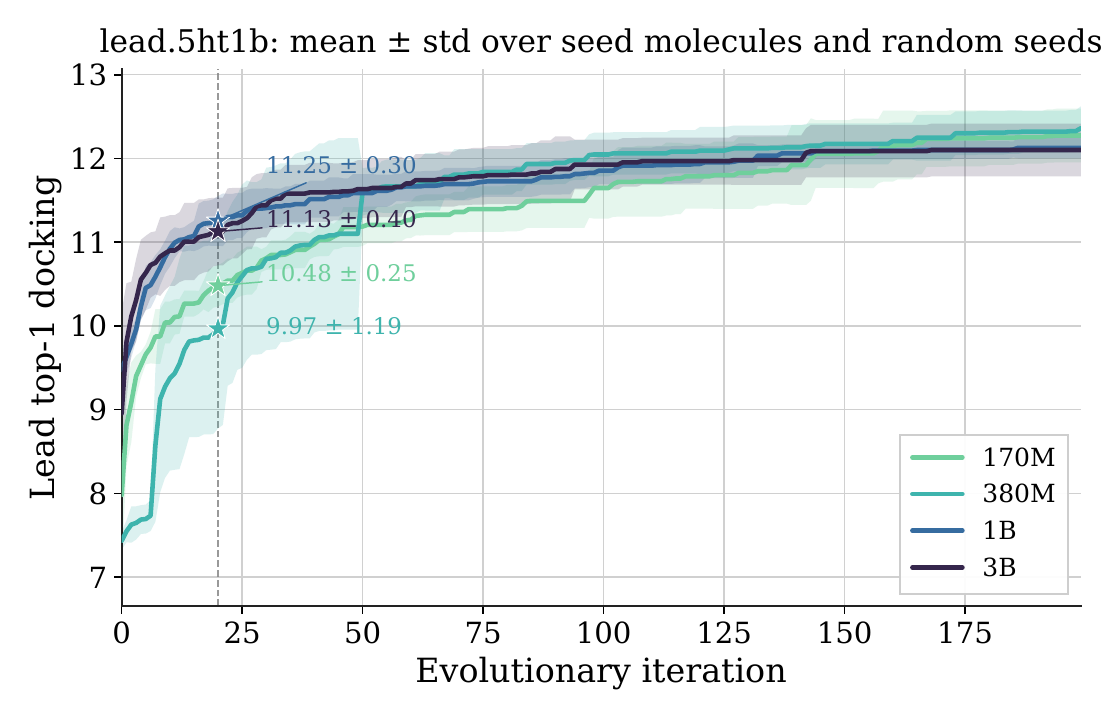}
      \caption{5-HT1B}
      \label{fig:lead_5ht1b}
    \end{subfigure}

    \vspace{0.1in}

    \makebox[\textwidth][c]{%
    \begin{subfigure}{0.32\textwidth}
      \includegraphics[width=\textwidth]{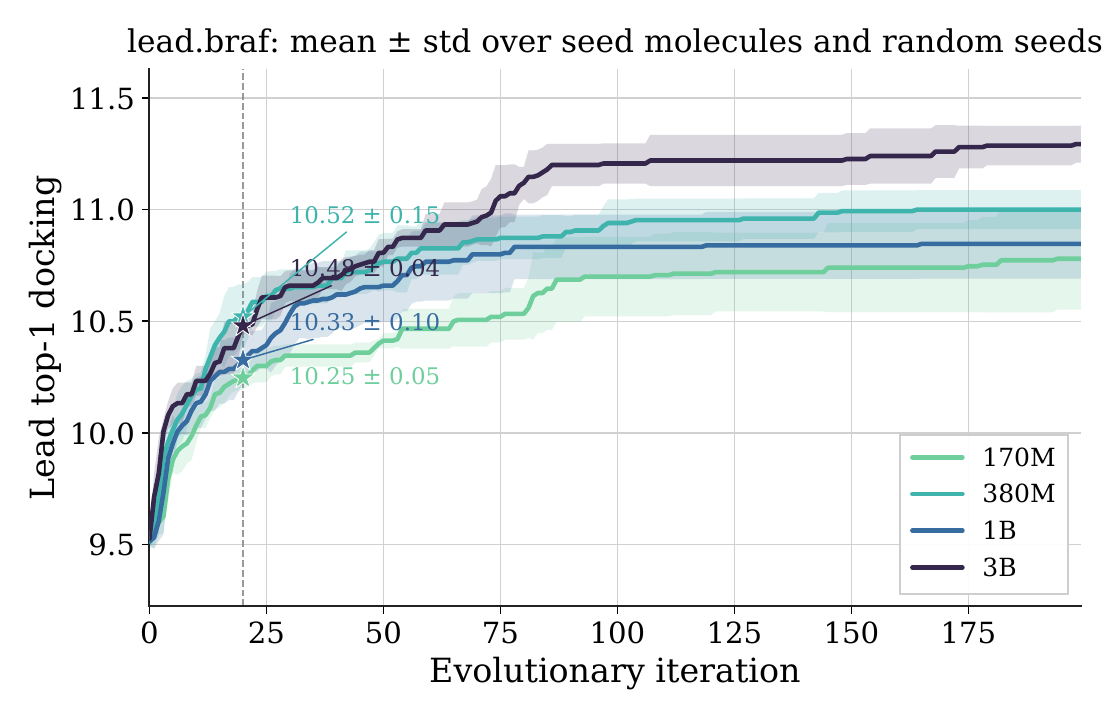}
      \caption{BRAF}
      \label{fig:lead_braf}
    \end{subfigure}\hspace{0.02\textwidth}%
    \begin{subfigure}{0.32\textwidth}
      \includegraphics[width=\textwidth]{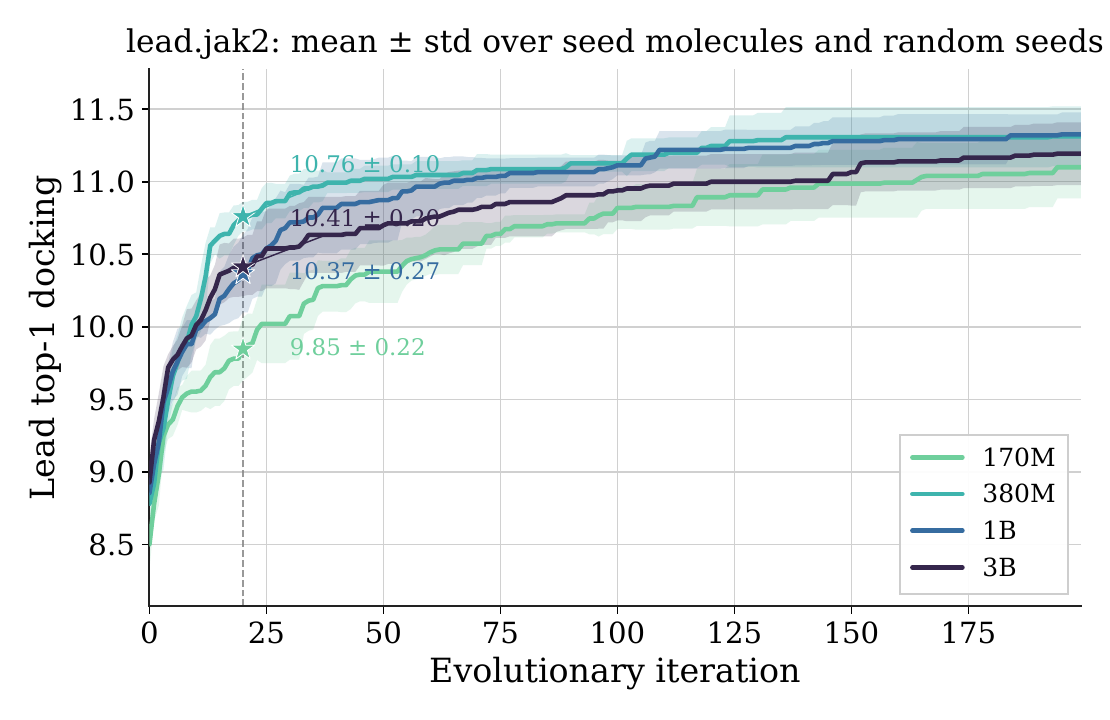}
      \caption{JAK2}
      \label{fig:lead_jak2}
    \end{subfigure}%
    }
  \end{center}
  \caption{Per-target lead-optimization top-1 docking versus Mol-E iteration. Shaded bands are $\pm 1$ standard deviation over random seeds after averaging seed molecules. Stars and the dashed line mark the $k=1000$ budget.}
  \label{fig:lead_per_target}
\end{figure}

\paragraph{Lead optimization.}
The same five proteins and the same Mol-E loop are used (Table~\ref{tab:molopt_config}). Each protein has three seed ligands, yielding 300 runs (four sizes $\times$ five proteins $\times$ three seed molecules $\times$ five random seeds). A generated molecule is \textbf{constraint-satisfying} (admissible) if it satisfies the required Tanimoto similarity to the seed ligand together with $\mathrm{QED} \in [0.6, 1]$ and $\mathrm{SA} \in [1, 4]$. The search reward ranks molecules by negated docking score once those constraints hold, so the objective does not saturate at a docking cutoff. Top-1 at generation $g$ is the best constraint-satisfying docking score (in kcal/mol) among the first $(g+1)\times 50$ unique valid molecules, defaulting to the seed ligand's docking score if no candidate meets the constraints. Iteration 20 corresponds to $k=1000$ (the PMO-Dock lead budget) and the full run reaches $k=10000$. Table~\ref{tab:leadopt} averages the three seed molecules with equal weight and reports mean $\pm$ population standard deviation over the five random seeds. The cross-target curve is shown in Figure~\ref{fig:leadopt}, and Figure~\ref{fig:lead_per_target} gives the per-target curves.

\begin{figure}[ht]
  \begin{center}
    \begin{subfigure}{0.32\textwidth}
      \includegraphics[width=\textwidth]{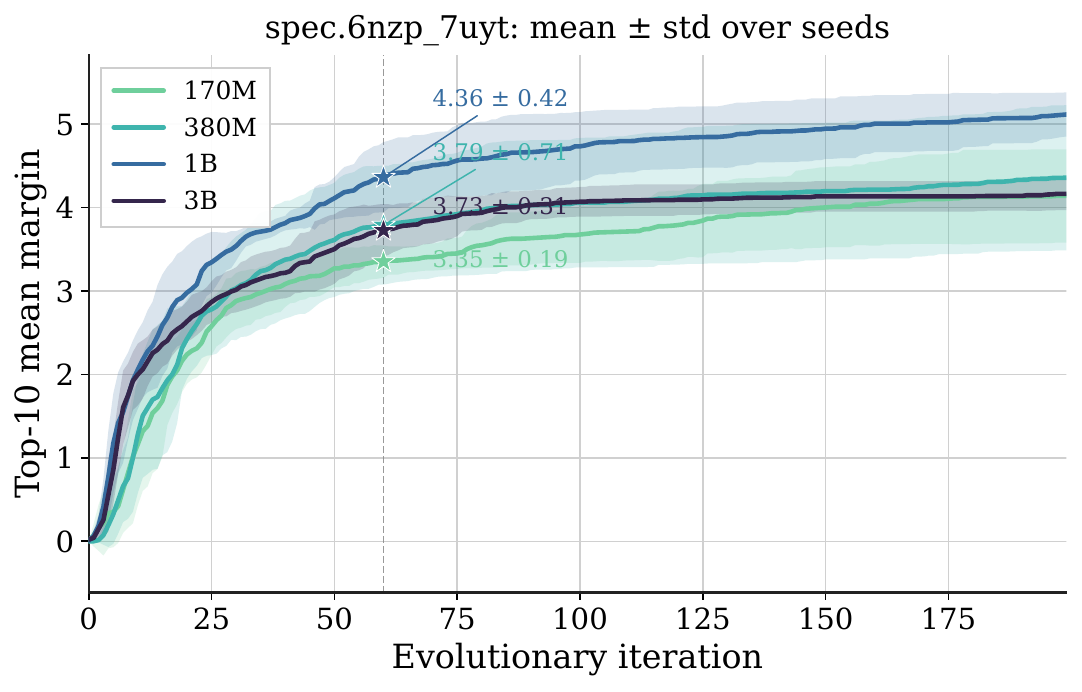}
      \caption{7UYT}
      \label{fig:spec_7uyt}
    \end{subfigure}
    \hfill
    \begin{subfigure}{0.32\textwidth}
      \includegraphics[width=\textwidth]{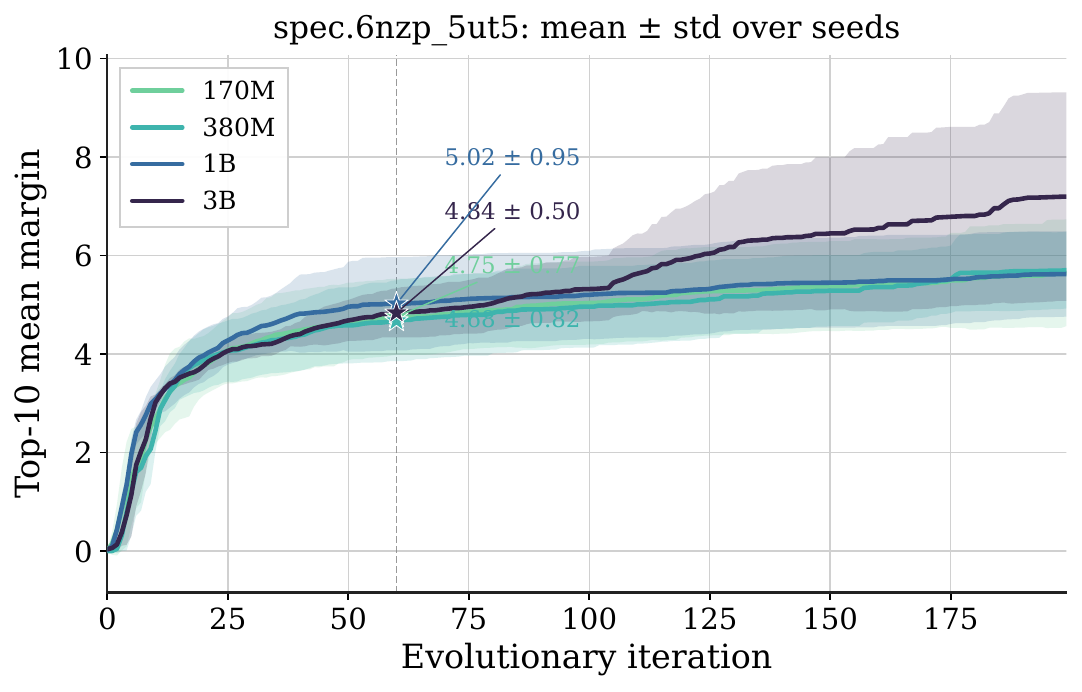}
      \caption{5UT5}
      \label{fig:spec_5ut5}
    \end{subfigure}
    \hfill
    \begin{subfigure}{0.32\textwidth}
      \includegraphics[width=\textwidth]{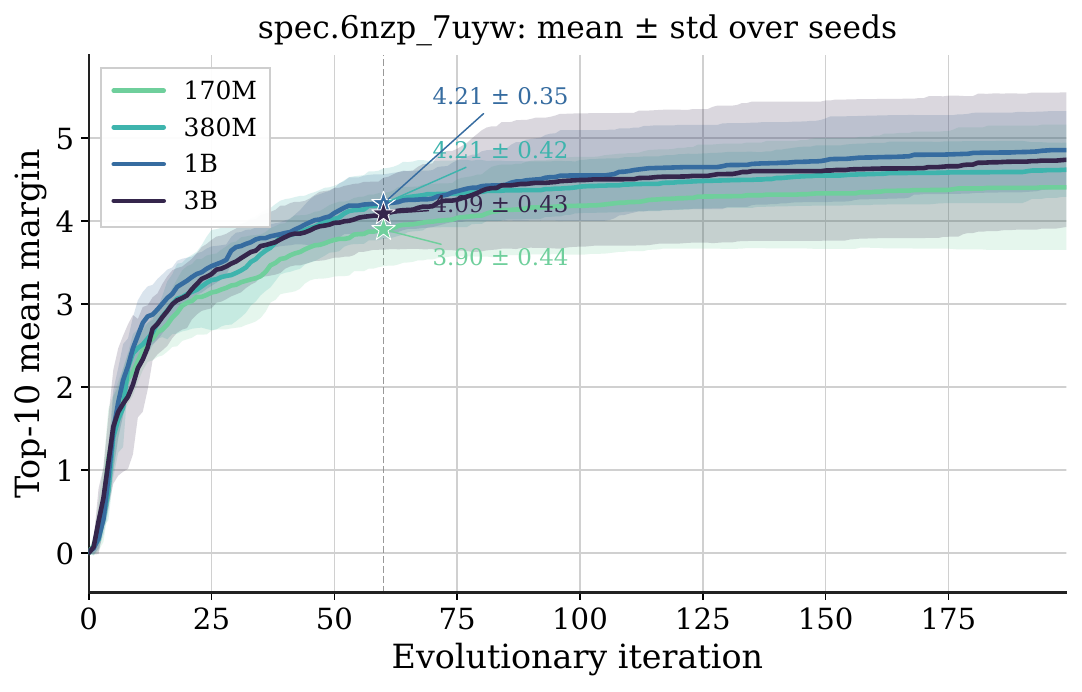}
      \caption{7UYW}
      \label{fig:spec_7uyw}
    \end{subfigure}

    \vspace{0.1in}

    \makebox[\textwidth][c]{%
    \begin{subfigure}{0.32\textwidth}
      \includegraphics[width=\textwidth]{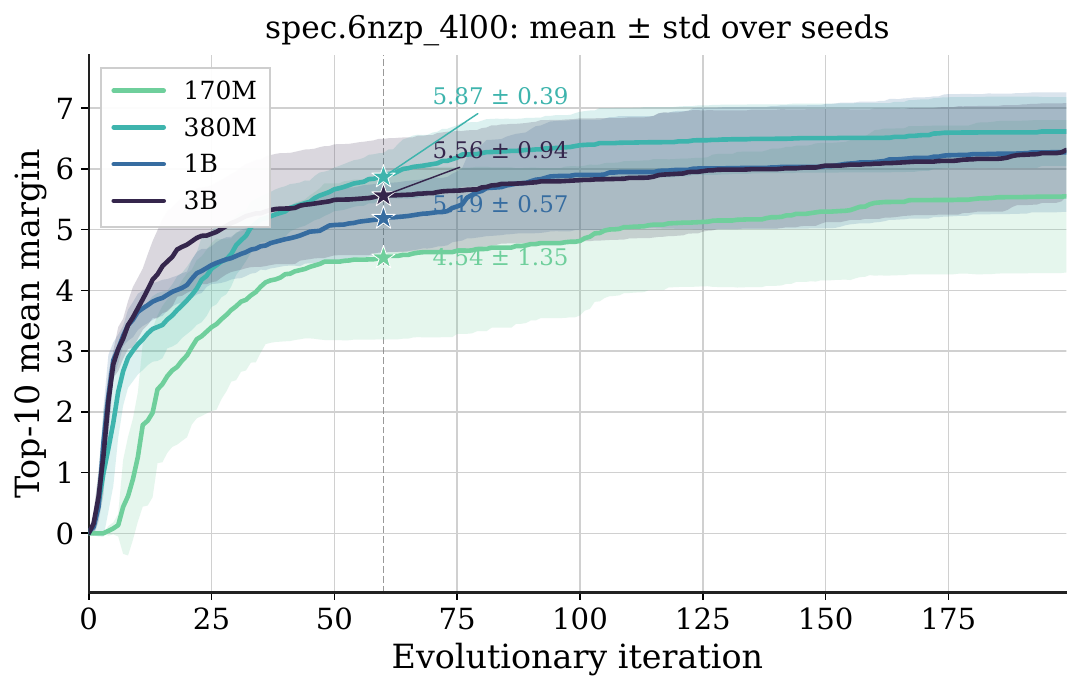}
      \caption{4L00}
      \label{fig:spec_4l00}
    \end{subfigure}\hspace{0.02\textwidth}%
    \begin{subfigure}{0.32\textwidth}
      \includegraphics[width=\textwidth]{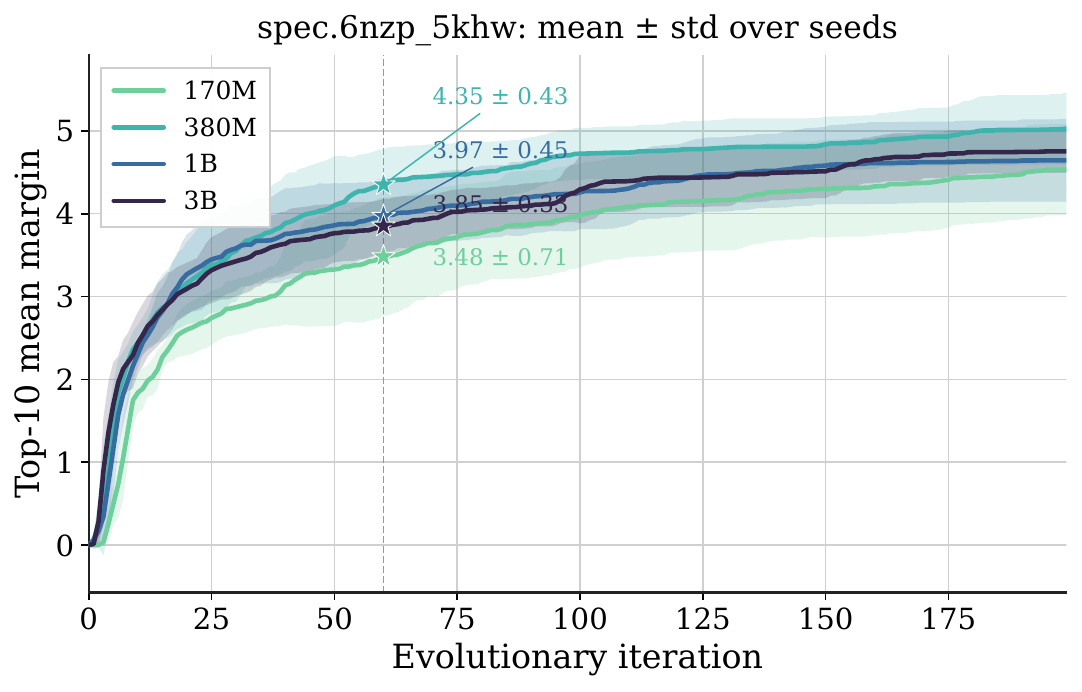}
      \caption{5KHW}
      \label{fig:spec_5khw}
    \end{subfigure}%
    }
  \end{center}
  \caption{Per-pocket specificity-binding top-10 mean docking margin versus Mol-E iteration. The on-target pocket is 6NZP (TYK2 JH2). Shaded bands are $\pm 1$ standard deviation over the five seeds. Stars and the dashed line mark the $k=3000$ budget.}
  \label{fig:spec_per_target}
\end{figure}

\paragraph{Specificity binding.}
The on-target pocket is TYK2 JH2 (PDB 6NZP) in every task. PMO-Dock pairs it with five off-target pockets from the JAK family \citep{pmodock}. 7UYT (TYK2 JH1) is an intra-protein contrast on the same protein. 5UT5 (JAK2 JH2) and 4L00 (JAK1 JH2) are inter-protein contrasts of the pseudokinase pockets. 7UYW (JAK2 JH1) and 5KHW (JAK1 JH1) are cross-domain inter-protein contrasts. The grid is four sizes $\times$ five off-target pockets $\times$ five random seeds (100 runs). A generated molecule is \textbf{constraint-satisfying} (admissible) if its on-target negated docking score is at least the median docking score of known actives for 6NZP ($10.67$~kcal/mol), the off-target dock is valid, and $\mathrm{QED} \in [0.4, 1]$ and $\mathrm{SA} \in [1, 4]$. The search reward is the clipped on-target versus off-target gap multiplied by the constraint-satisfaction product, so once those constraints hold the ranking term is the docking margin. Top-10 margin at generation $g$ is the mean of the ten largest constraint-satisfying margins (in kcal/mol) among the first $(g+1)\times 50$ unique valid molecules, with empty slots padded with 0. Iteration 60 corresponds to $k=3000$ (the PMO-Dock specificity budget) and the full run reaches $k=10000$. Table~\ref{tab:specbind} reports mean $\pm$ population standard deviation over the five random seeds. The Mol-E loop follows Table~\ref{tab:molopt_config}. The mean curve over off-target pockets is shown in Figure~\ref{fig:specbind}, and Figure~\ref{fig:spec_per_target} gives the per-pocket curves.

\paragraph{Elite-pool distance to the pretraining corpus.}
The optimization metrics do not say whether a successful run is retrieving PubChem or walking away from it. We reconstruct the top-20 elite pool after every 50 unique oracle molecules (the same unique-budget grid as the scale plots) and report the mean Tanimoto distance of those 20 SMILES to the nearest pretraining neighbour, using the same Morgan radius-2 2048-bit USearch index as the conditional-generation densities. Exact fingerprint matches among SMILES that ever enter the pool are about 1--2\%.

\begin{figure}[ht]
  \begin{center}
    \begin{subfigure}[t]{0.32\textwidth}
      \centering
      \includegraphics[width=\linewidth]{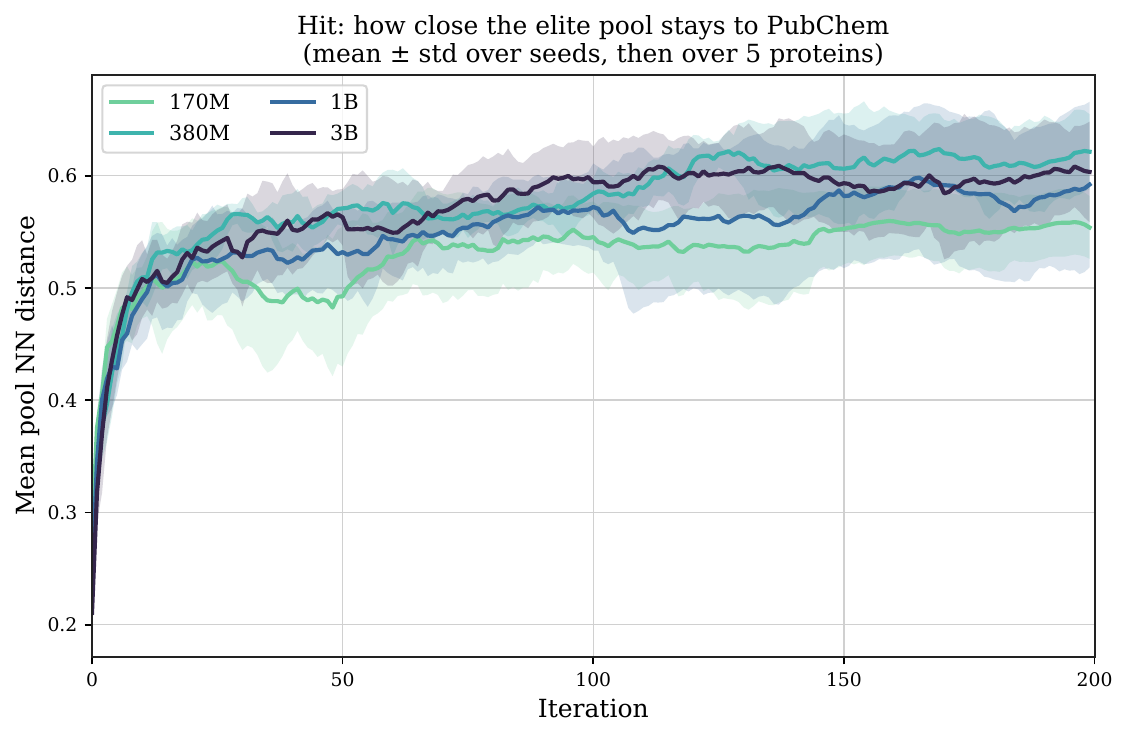}
      \caption{Hit generation}
      \label{fig:pmodock_pool_nn_hit}
    \end{subfigure}
    \hfill
    \begin{subfigure}[t]{0.32\textwidth}
      \centering
      \includegraphics[width=\linewidth]{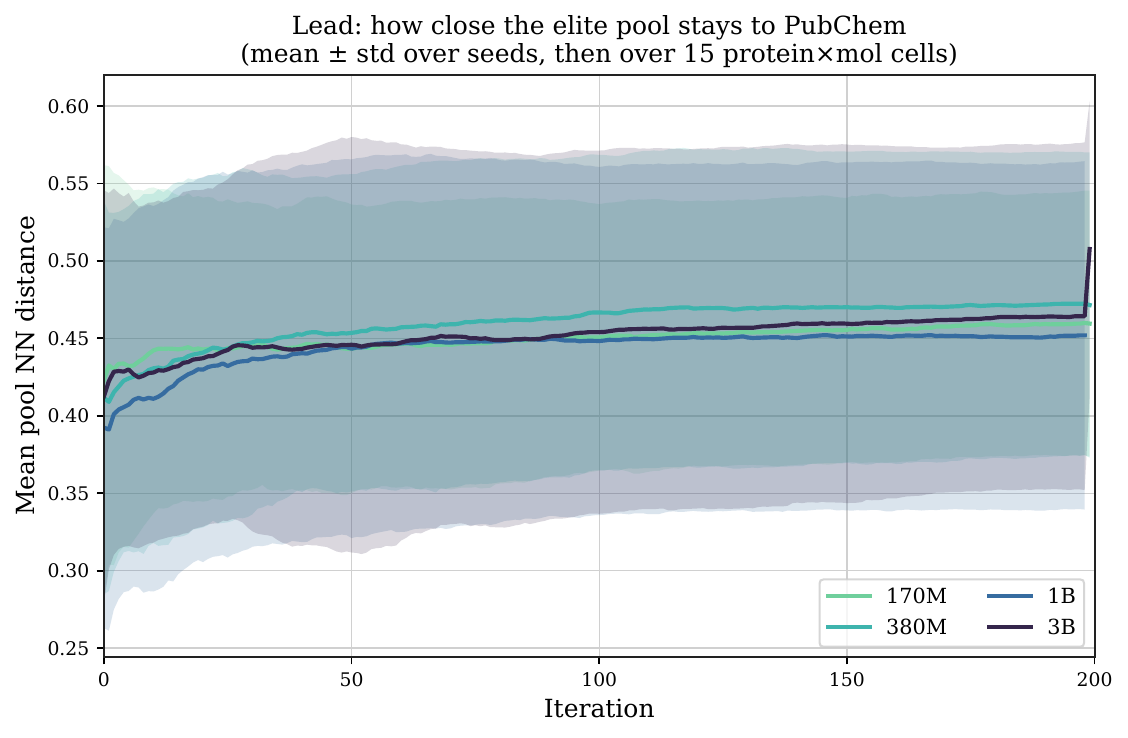}
      \caption{Lead optimization}
      \label{fig:pmodock_pool_nn_lead}
    \end{subfigure}
    \hfill
    \begin{subfigure}[t]{0.32\textwidth}
      \centering
      \includegraphics[width=\linewidth]{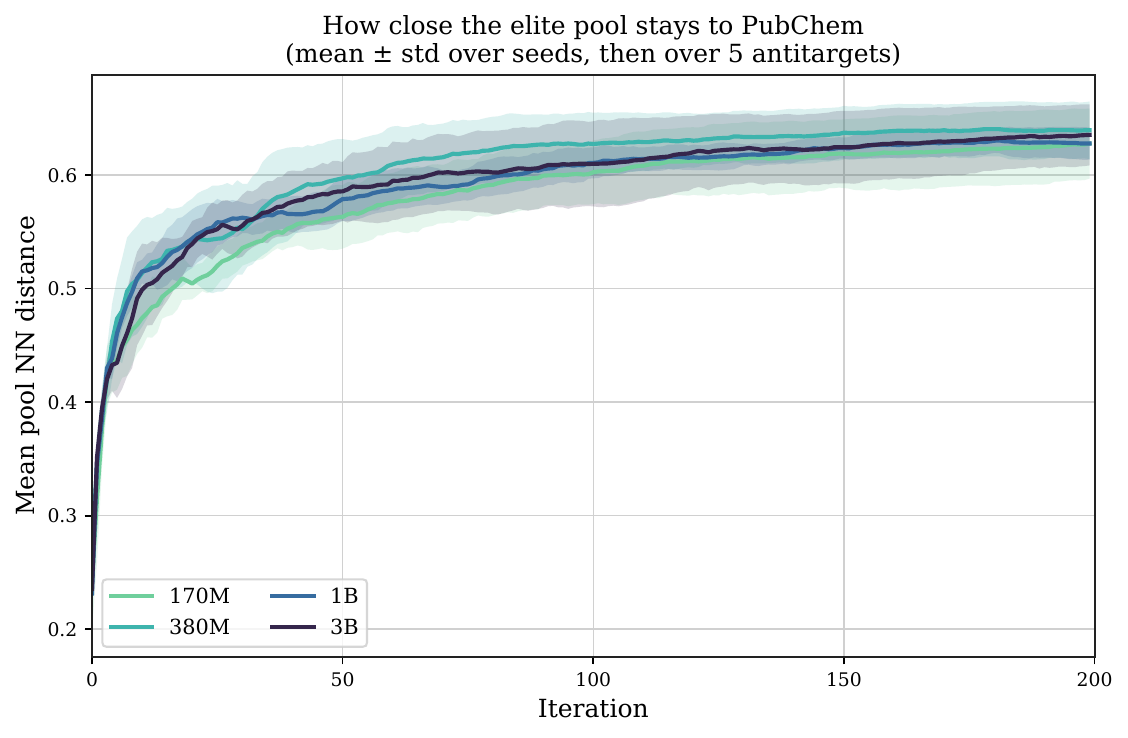}
      \caption{Specificity binding}
      \label{fig:pmodock_pool_nn_spec}
    \end{subfigure}
  \end{center}
  \caption{Mean Tanimoto distance of the current top-20 elite pool to the nearest PubChem pretraining neighbour versus Mol-E iteration (50 unique oracle molecules per step). (a)~Hit generation. (b)~Lead optimization. (c)~Specificity binding. Curves are seed-averaged and then averaged over tasks. Shaded bands are the population standard deviation across tasks. Higher is farther from the corpus.}
  \label{fig:pmodock_pool_nn}
\end{figure}

Figure~\ref{fig:pmodock_pool_nn} shows the seed-averaged mean over tasks. Hit generation and specificity binding start close to the corpus ($\bar d \approx 0.21$--$0.28$). By $k=1000$ they sit near $0.51$--$0.55$ and then only creep upward, to about $0.55$--$0.64$ at $k=10000$. Lead stays nearer the whole way ($\bar d \approx 0.39$--$0.47$). That family is the only one whose constraint region includes Tanimoto similarity to a known ligand, so the elite pool is repeatedly prompted in the seed neighbourhood. Hit generation and specificity binding have no such tether. Variance across lead protein $\times$ mol cells is large. Size bands overlap. On hit generation, 170M remains slightly closer at the end. Specificity-binding trajectories of the four sizes are almost superimposed by $k=3000$.

Across the 100 hit runs, mean pool distance at $k=3000$ does not track hit rate (Spearman $r=0.08$). Pool turnover does ($r=0.51$): runs that replace the elite set more often find more hits. Corpus distance therefore reflects task constraints rather than model size or docking success.

\begin{figure}[ht]
\centering
\includegraphics[width=0.82\textwidth]{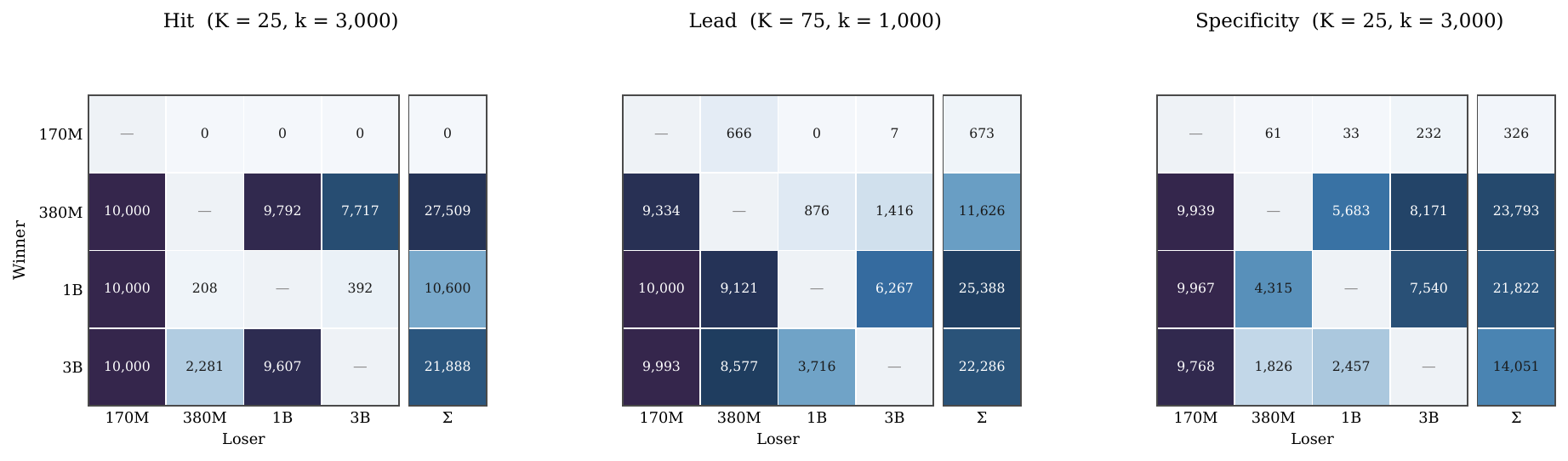}
\caption{Cross-task bootstrap win counts at the original PMO-Dock budgets. Each panel is one family (hit $K=25$, $k=3000$; lead $K=75$, $k=1000$; specificity $K=25$, $k=3000$). Entry $(i,j)$ is the number of $10{,}000$ replicates in which size $i$ (row) has a higher mean than size $j$ (column) after resampling task instances and seeds with replacement. The diagonal is excluded. $\Sigma$ is the row total (at most $30{,}000$).}
\label{fig:bootstrap_orig}
\end{figure}

\begin{figure}[ht]
\centering
\includegraphics[width=0.82\textwidth]{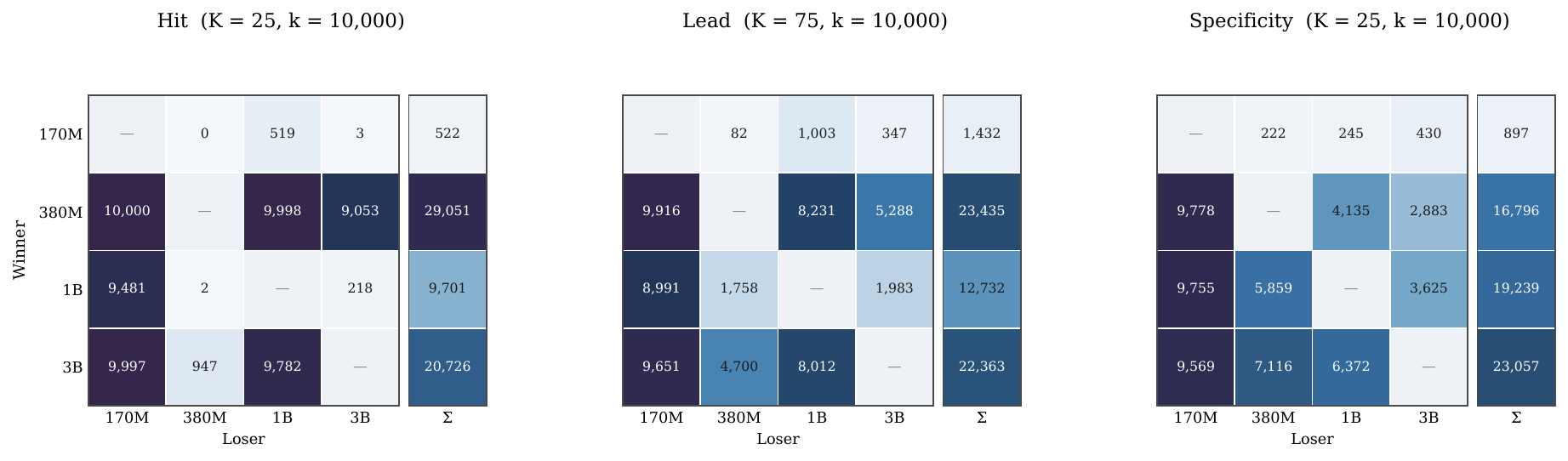}
\caption{Same cross-task bootstrap at $k=10000$ unique molecules for every family. Same cells and replicate count as Figure~\ref{fig:bootstrap_orig}.}
\label{fig:bootstrap_10k}
\end{figure}

\paragraph{Cross-task bootstrap of size rankings.}
Pairwise size comparisons use a cross-task bootstrap, not a paired $t$-test. Within each family we resample with replacement from the same cells as the scale curves: 25 hit-generation (target $\times$ seed), 75 lead-optimization (protein $\times$ seed ligand $\times$ seed) and 25 specificity-binding (off-target pocket $\times$ seed). We score two budgets on those cells: the original PMO-Dock slices (hit rate at $k=3000$, lead top-1 at $k=1000$, specificity top-10 margin at $k=3000$) and the extended budget where all three metrics are taken at $k=10000$. Each of $10{,}000$ replicates averages the four sizes on the draw and records which size has the higher mean. A size is treated as ahead of another in that family if it wins at least 9500 replicates. Families are not pooled. Both budgets are evaluated from the same optimization runs. Figures~\ref{fig:bootstrap_orig} and~\ref{fig:bootstrap_10k} show the win-count matrices.

No size outperforms every other size in any family at either budget. At the original budgets, hit generation finds 380M ahead of 170M and 1B (100\% and 97.9\% of replicates) and 3B ahead of 170M and 1B; 380M leads 3B in 77.2\% of replicates, below the 95\% threshold. On lead optimization, only 1B and 3B exceed 170M, and no pairwise difference among 380M, 1B and 3B reaches the 95\% threshold. On specificity binding, 380M, 1B and 3B all exceed 170M (99.4\%, 99.7\% and 97.7\% of replicates), whereas 380M versus 1B (56.8\%) and 380M versus 3B (81.7\%) fall below the 95\% threshold. 170M ranks last in every family.

At $k=10000$, hit still finds 380M ahead of 170M and of 1B, still not of 3B (90.5\% of replicates). On lead, 380M and 3B are ahead of 170M. 380M versus 3B is 52.9\% of replicates, and 1B is no longer ahead of 170M. On specificity binding, 380M, 1B and 3B remain ahead of 170M (97.8\%, 97.5\% and 95.7\%). 3B has the highest mean, but 3B versus 1B is 63.7\% and 3B versus 380M is 71.2\%.

\clearpage
\section{Polaris ADME Endpoint Scaling}\label{app:plots}

\begin{figure}[H]
\begin{center}
    \includegraphics[width=0.82\textwidth]{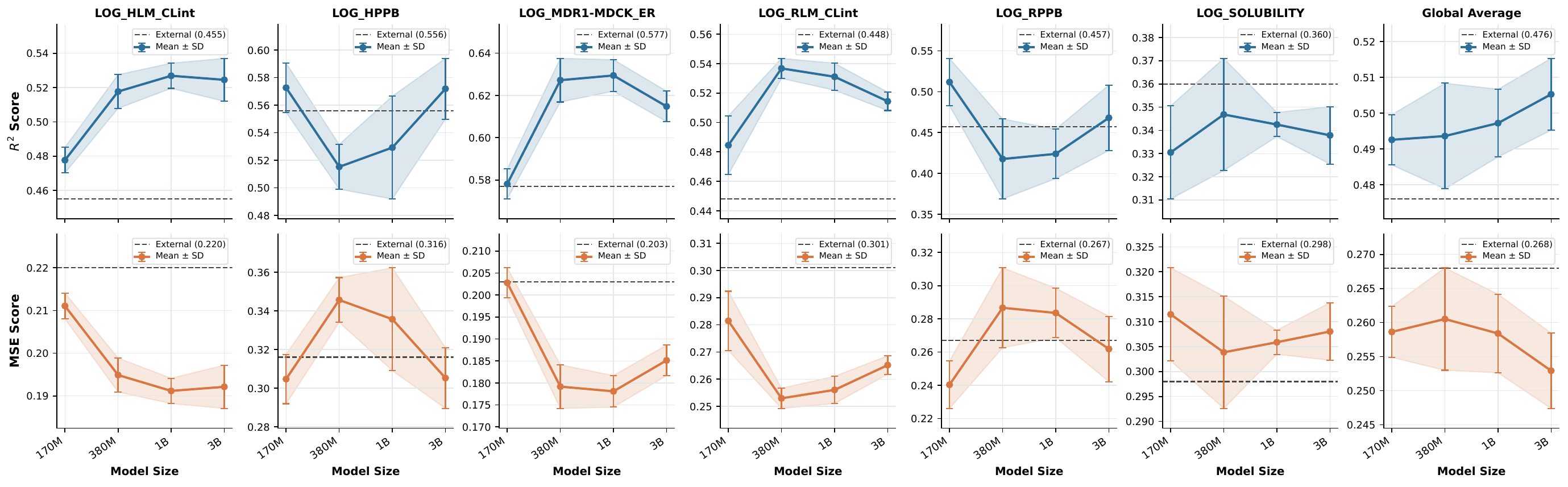}
    \caption{Endpoint-specific scaling on the Polaris multi-task benchmark ($R^2$ top, MSE bottom; rightmost column: global average). Shaded bands and error bars denote $\pm 1$ standard deviation across five seeds; dashed lines show the external reference. On $R^2$, HLM rises then plateaus, MDR1-MDCK and RLM rise then drop, hPPB is U-shaped, rPPB peaks at 170M and solubility is nearly flat.}
    \label{fig:pol_adme}
  \end{center}
\end{figure}

Figure~\ref{fig:pol_adme} shows per-endpoint scaling behavior across all six Polaris ADME tasks.

\paragraph{Cross-task bootstrap of size rankings.}
Pairwise size comparisons on Polaris ADME use the same cross-task bootstrap as PMO-Dock. The pool is the 30 endpoint $\times$ seed cells (six properties $\times$ five seeds). Cells are scored by test $R^2$. Each of $10{,}000$ replicates draws 30 cells with replacement, averages the four sizes on the draw and records which size has the higher mean. A size is treated as statistically ahead of another if it wins at least 9500 replicates.

\begin{figure}[H]
\centering
\includegraphics[width=0.50\textwidth]{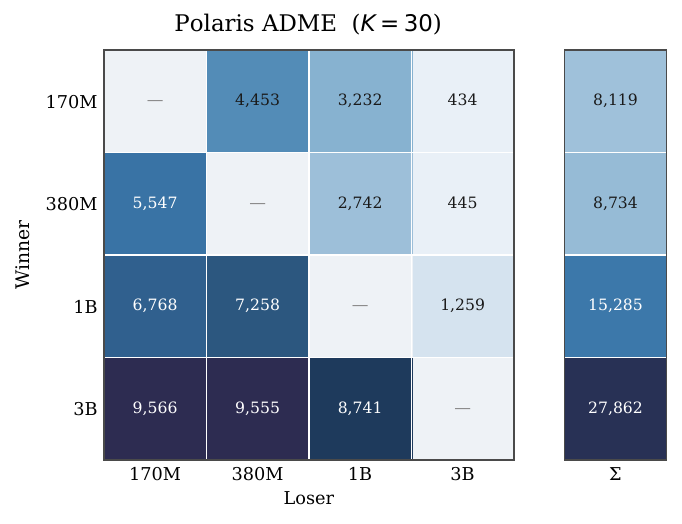}
\caption{Cross-task bootstrap win counts on Polaris ADME test $R^2$. Cells are the 30 endpoint $\times$ seed pairs. Entry $(i,j)$ is the number of $10{,}000$ replicates in which size $i$ (row) has a higher mean than size $j$ (column) after resampling endpoints and seeds with replacement. The diagonal is excluded. $\Sigma$ is the row total (at most $30{,}000$).}
\label{fig:bootstrap_polaris}
\end{figure}

Observed means are 0.493, 0.494, 0.497 and 0.505 at 170M, 380M, 1B and 3B, respectively. 3B is ahead of 170M and of 380M (95.7\% and 95.6\% of replicates). 3B versus 1B is 87.4\%, which does not pass the 95\% threshold. No other pair reaches 9500 wins. Figure~\ref{fig:bootstrap_polaris} shows the win-count matrix.

\end{document}